\pdfoutput=1
\documentclass[10pt,twocolumn,letterpaper]{article}
\usepackage{placeins}
\usepackage[T1]{fontenc}
\usepackage{newtxtext}
\usepackage[margin=0.75in,columnsep=0.25in]{geometry}
\usepackage[numbers,sort&compress]{natbib}
\usepackage{hyperref}
\hypersetup{colorlinks=true,linkcolor=black,citecolor=black,urlcolor=black}
\usepackage{titlesec}

\usepackage{caption}
\usepackage{tabularx}
\usepackage{multirow}   % pandoc emits \multirow for HTML rowspan (two-row) table headers
\usepackage{array}
\usepackage{longtable}
\usepackage{booktabs}

\usepackage{float}
\usepackage{placeins}

\usepackage{graphicx}
\usepackage{xcolor}

\usepackage{fvextra}

\usepackage{amsmath}
\usepackage{amssymb}
\makeatletter
\@ifundefined{XeTeXrevision}{\@ifundefined{directlua}{%
\usepackage{newunicodechar}%
\let\hhtx@nuc\newunicodechar
\def\newunicodechar#1#2{\ifcsname u8:\detokenize{#1}\endcsname\else\hhtx@nuc{#1}{#2}\fi}%
\newunicodechar{∈}{\ensuremath{\in}}\newunicodechar{∉}{\ensuremath{\notin}}%
\newunicodechar{≤}{\ensuremath{\leq}}\newunicodechar{≥}{\ensuremath{\geq}}%
\newunicodechar{≠}{\ensuremath{\neq}}\newunicodechar{≈}{\ensuremath{\approx}}%
\newunicodechar{×}{\ensuremath{\times}}\newunicodechar{±}{\ensuremath{\pm}}%
\newunicodechar{−}{\ensuremath{-}}\newunicodechar{∼}{\ensuremath{\sim}}%
\newunicodechar{∝}{\ensuremath{\propto}}\newunicodechar{∞}{\ensuremath{\infty}}%
\newunicodechar{∑}{\ensuremath{\sum}}\newunicodechar{√}{\ensuremath{\surd}}%
\newunicodechar{→}{\ensuremath{\rightarrow}}\newunicodechar{·}{\ensuremath{\cdot}}%
\newunicodechar{α}{\ensuremath{\alpha}}\newunicodechar{β}{\ensuremath{\beta}}%
\newunicodechar{γ}{\ensuremath{\gamma}}\newunicodechar{δ}{\ensuremath{\delta}}%
\newunicodechar{ε}{\ensuremath{\epsilon}}\newunicodechar{θ}{\ensuremath{\theta}}%
\newunicodechar{κ}{\ensuremath{\kappa}}\newunicodechar{λ}{\ensuremath{\lambda}}%
\newunicodechar{μ}{\ensuremath{\mu}}\newunicodechar{π}{\ensuremath{\pi}}%
\newunicodechar{ρ}{\ensuremath{\rho}}\newunicodechar{σ}{\ensuremath{\sigma}}%
\newunicodechar{τ}{\ensuremath{\tau}}\newunicodechar{φ}{\ensuremath{\phi}}%
\newunicodechar{ω}{\ensuremath{\omega}}\newunicodechar{Δ}{\ensuremath{\Delta}}%
\newunicodechar{Σ}{\ensuremath{\Sigma}}\newunicodechar{Φ}{\ensuremath{\Phi}}%
\newunicodechar{Ω}{\ensuremath{\Omega}}\newunicodechar{…}{\ldots}%
\newunicodechar{▼}{\ensuremath{\blacktriangledown}}\newunicodechar{▲}{\ensuremath{\blacktriangle}}%
\newunicodechar{⊗}{\ensuremath{\otimes}}\newunicodechar{²}{\ensuremath{^{2}}}%
\let\newunicodechar\hhtx@nuc
}{}}{}
\makeatother

\usepackage{microtype}
\makeatletter
\@ifpackageloaded{hyperref}{%
  \hypersetup{%
    colorlinks=true,%
    linkcolor={black!75!blue},%
    citecolor={black!70!green},%
    urlcolor={black!60!blue},%
    breaklinks=true%
  }%
}{}
\makeatother

\providecommand{\tightlist}{\setlength{\itemsep}{0pt}\setlength{\parskip}{0pt}}

\providecommand{\htmlcenterskip}{4pt}

\providecommand{\Description}[2][]{}
\usepackage{xurl}

\usepackage{newtxmath}

\titleformat{\section}{\normalfont\large\bfseries\raggedright}{\thesection}{0.6em}{}
\titleformat{\subsection}{\normalfont\normalsize\bfseries\raggedright}{\thesubsection}{0.5em}{}
\titlespacing*{\section}{0pt}{12pt plus 4pt minus 4pt}{6pt plus 2pt minus 2pt}
\titlespacing*{\subsection}{0pt}{8pt plus 4pt minus 4pt}{2pt plus 2pt minus 1pt}

\title{\Large\bfseries Forecasting Attacks Without Attacking: Faint Noise Ranks Face Photos by Adversarial Fragility}
\author{Alexander Apartsin$^{1}$ \quad Yehudit Aperstein$^{2}$\\[2pt]\normalsize $^{1}$Holon Institute of Technology, Holon, Israel \quad $^{2}$Afeka Tel Aviv Academic College of Engineering, Tel Aviv, Israel}
\date{}

\begin{document}
% Full-width title, author block and abstract above the two columns. \@maketitle
% (not \maketitle, which itself calls \twocolumn) inside the optional argument.
\makeatletter
\twocolumn[{%
\vspace*{-1.5\baselineskip}
\@maketitle
\vspace{-1.2\baselineskip}
\noindent\begin{minipage}{\textwidth}
\small\noindent\textbf{Abstract.} Pixel changes too small to notice can make a face recognizer accept one person as another or reject the right person. Some photographs are much easier to attack than others, so choosing a safer one would help. Finding it is the challenge: running attacks is slow, gradients need full access to the recognizer, and quality scores serve another purpose. We show that a simple score, noise stability, is enough. It adds faint noise to a photograph and measures how far its embedding moves, without attacks, gradients, training or access to the attacked recognizer. Computed on another recognizer, it predicts how far white-box attacks move a photograph (median partial Spearman correlation \ensuremath{-}0.68 for impersonation and \ensuremath{-}0.69 for dodging on LFW and VGGFace2). It outperforms nine published quality scores and matches the gradient-based Jacobian norm. The forecast extends to transferred attacks, pose, age and synthetic faces; adversarially trained recognizers need an adversarially trained scorer. Against changes of at most two gray levels (of 255), keeping each person's most stable photograph over a random one lowers white-box impersonation of random other people from 85\% to 76\% (LFW) and 82\% to 71\% (VGGFace2). We release facefrag, an open-source tool that ranks photographs this way with the user's recognizer.

\end{minipage}
\vspace{1.2\baselineskip}
}]
\makeatother
\thispagestyle{plain}

\section{Introduction}\label{1-introduction}

A face recognizer turns a photograph into a vector, its embedding, and accepts two photographs as the same person when their embeddings are similar. Pixel changes too small to notice can move the embedding enough for the recognizer to accept an impostor (impersonation) or to reject the right person (dodging) \cite{ref1, ref2, ref3, ref4, ref5}. The same small change moves some photographs much further than others. Organizations that issue, store or publish face photographs often choose among several captures of one person. An attacker may, for example, alter the photograph on another person's document so that a recognizer matches it to the attacker's own face. If the easily moved photographs could be recognized in advance, that choice could favor a safer one.

Existing ways to find these photographs have a cost or answer a different question. Running an attack on every photograph is expensive, and computing gradients needs full access to the recognizer. Face image quality assessment (FIQA) needs no attack, but it predicts how reliably a photograph supports recognition \cite{ref6, ref7, ref8, ref9, ref10, ref11}. FaceQAN is the closest method: it probes the photograph with an attack, and scores computed on one recognizer were shown to predict the recognition error of others \cite{ref12}. In image classification, sensitivity to noise has been linked to adversarial examples that transfer between models \cite{ref13}. For face photographs, two questions remain open: does a score computed on one recognizer predict how far an attack moves the photograph on another, and does it say more than image quality already does?

We show that a simple black-box score answers both. Noise stability adds faint random noise to a photograph and records how much its embedding changes (Figure 1). It takes nine forward passes through one recognizer and uses only its embeddings, with no gradients, no training and no access to the attacked recognizer. In image classification, robustness to random noise is linked to robustness to adversarial noise \cite{ref14, ref15, ref16}. A relation with the effect of an attack is therefore expected on the recognizer that computes the score. We find that it also holds on other recognizers.

\begin{figure*}[t]
\centering
\includegraphics[width=\textwidth]{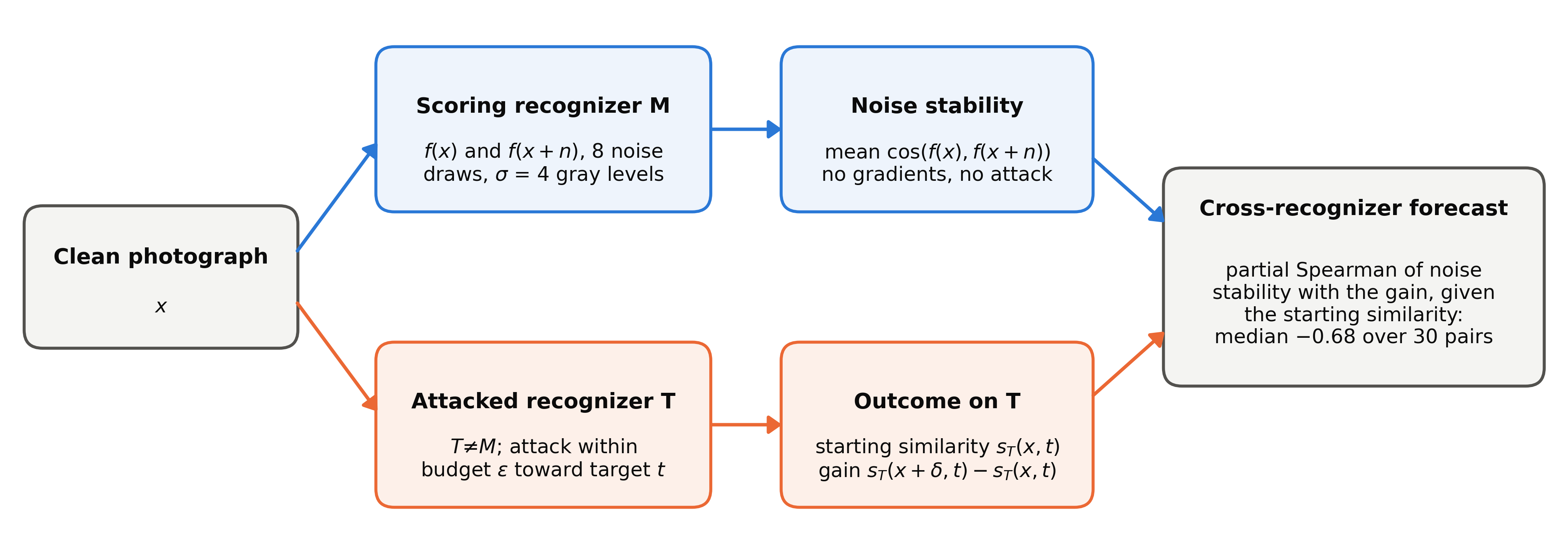}
\Description{Measurement protocol}
\caption{\textbf{Figure 1.} The measurement. Noise stability is computed on the clean photograph with a scoring recognizer M, without gradients or attacks. A different recognizer T is attacked; it provides the outcome, the gain in similarity to the target, and the starting similarity used as a control. The forecast is the partial Spearman correlation, across photographs, between noise stability and the gain. No perturbation is carried from M to T.}
\end{figure*}

How far an attack gets also depends on how similar the photograph already is to the target, its starting similarity. We call a photograph fragile when an attack of a fixed strength moves it far after adjustment for that starting similarity (Section 3.1).

The contributions are:

\begin{enumerate}
\tightlist
\item
  \textbf{A simple black-box score predicts fragility across recognizers.} Noise stability computed on one of six conventionally trained recognizers predicts how far an attack moves a photograph on each of the others, for impersonation and for dodging. The main measurements use a budget of half a gray level; the prediction holds up to two gray levels for impersonation and up to eight for dodging. The link extends to transferred attacks and across pose, age and synthetic faces (Sections 4.1 and 4.3).
\item
  \textbf{It says more than image quality.} On LFW and VGGFace2 it predicts better than nine published quality scores. These include FaceQAN, which runs a gradient attack and costs twelve to fourteen times as much. It also outperforms seven quality scores and sharpness fitted together to the attacked recognizer, and it matches the input-Jacobian norm, which needs gradients (Sections 4.1 and 4.2).
\item
  \textbf{It helps choose a photograph.} At a budget of two gray levels, keeping the most stable of a person's ten to twenty photographs lowers the success of white-box impersonation of random other people from 85\% to 76\% on LFW and from 82\% to 71\% on VGGFace2. The price is more false rejections than with a quality score. A light blend of the two scores keeps this reduction and removes most of the extra false rejections; on 350 new people no difference in false rejections from the quality score was detected (Section 4.4). The score also reduces the number of white-box attacks needed to measure how far they move a set of photographs on average (Section 4.5).
\end{enumerate}

Section 4.3 states where the forecast weakens, and Section 4.4 where the benefit ends.

Noise stability is a known measure of local sensitivity, and a first-order expansion links it to attacks on the recognizer that computes it (Section 3.2). The new findings are that its ranking of face photographs carries over to other recognizers, that it predicts the effect of attacks better than quality scores do, and that it holds information beyond image quality.

We release facefrag, a standalone open-source tool (MIT license) that ranks face photographs by noise stability with a user-supplied ONNX face recognizer. It takes aligned crops or aligns ordinary photographs itself, and it can combine the score with a face quality score (\href{https://github.com/ApartsinProjects/facefrag}{github.com/ApartsinProjects/facefrag}). The per-image scores and the attack outcomes are released as well \cite{ref17}.

\section{Related work}\label{2-related-work}

\subsection{Face image quality assessment and utility}\label{21-face-image-quality-assessment-and-utility}

FIQA predicts how useful a face image is for recognition \cite{ref6}. Methods are evaluated with error-versus-discard characteristics (EDC) \cite{ref7, ref8, ref18}, and ISO/IEC 29794-5 with its open reference implementation OFIQ standardizes quality components \cite{ref19}. One family learns quality from recognition statistics or feature norms: CR-FIQA \cite{ref9}, MagFace \cite{ref10}, ViT-FIQA and TransFIRA \cite{ref20, ref21}, and quality-aware recognition \cite{ref22, ref23}. A second family derives quality from stability: SER-FIQ from dropout passes \cite{ref24}, FaceQAN from adversarial noise \cite{ref12}, FROQ from intermediate layers \cite{ref25}, GraFIQs from gradient magnitudes \cite{ref26} and DifFIQA from diffusion-based perturbation, distilled into eDifFIQA \cite{ref27, ref11}, and ViTNT-FIQA from the change of patch embeddings between transformer blocks \cite{ref28}. Others use text prompts, learned degradations, pixel-level explanations or the measured effect of pose \cite{ref29, ref30, ref31, ref32}, or attach a learned variance to each embedding \cite{ref33, ref34}; outside face recognition, the spread of predictions under input noise serves as an uncertainty estimate \cite{ref35}. The operation closest to noise stability on faces is in FROQ, whose calibration labels include the similarity between a face image and a copy with added Gaussian noise. There this similarity is a label of recognition quality; here it is tested as a predictor of attack outcomes. Nine FIQA methods enter the benchmark as predictors of adversarial fragility, and GraFIQs is tested in Appendix C.

\subsection{Adversarial vulnerability of individual images}\label{22-adversarial-vulnerability-of-individual-images}

Attacks on face recognizers range from physical accessories \cite{ref1} and decision-based queries \cite{ref2} to identity masks, master faces and transfer attacks \cite{ref36, ref37, ref38, ref39, ref40, ref41, ref42}. Impersonation and dodging behave differently \cite{ref4}, and resolution and preprocessing change the outcome \cite{ref43, ref44}. Defenses detect or remove perturbations \cite{ref45, ref46, ref47, ref48}, detectors are in turn evaded by attackers who know them \cite{ref49}, and quality cues also serve presentation-attack detection \cite{ref50}. Tools that protect published photographs, such as Fawkes \cite{ref51} and LowKey \cite{ref52}, add small perturbations so that unauthorized recognizers fail to link them to the person; photograph selection chooses among unaltered captures. For identity documents, a known image-based threat is face morphing, in which one document photograph matches two people \cite{ref53}.

The closest precedent is the study of source images by Ozbulak et al. \cite{ref13}. They add uniform noise, Gaussian noise or a contrast change to ImageNet images and call an image fragile when its predicted class changes on at least one model. Adversarial examples made from the fragile images transfer between models far more often than those made from the rest, and random draws of source images change measured transfer success by up to 12.5 percentage points. The present study carries the link between noise and fragility to face embeddings, where there is no predicted class to change. It replaces the yes-or-no label by a continuous score, controls for the starting similarity, forecasts the outcome per photograph on a recognizer that took no part in the score, and compares the score with face image quality.

The vulnerability of single samples has been predicted through margins in robust classifiers \cite{ref54}, learned attackability detectors \cite{ref55}, and average-case robustness \cite{ref56}. The learned detectors also work on a target model not seen in training, but they are trained on attack outcomes; noise stability needs no training and no attacks. Two further predictors are the share of zero input gradients, which transfers across classifier architectures \cite{ref57}, and the texture of the main object, measured without the attacked model \cite{ref58}. Appendix C tests a texture score on faces. For attacks that hide persons from an object detector, a recent score estimates the difficulty of each image before the attack and assigns the attack iterations by it \cite{ref59}. It needs gradients of the attacked detector; noise stability needs none and forecasts the outcome on other recognizers. A first-order analysis ties adversarial vulnerability to the size of a network's input gradients \cite{ref60}. Distance to the decision boundary alone does not explain this vulnerability \cite{ref61}. In face recognition the distance to the nearest other identity reflects the biometric menagerie, in which some identities are easily matched by others \cite{ref62, ref63}; the control for the starting similarity accounts for it here. The minimal adversarial perturbation is a widely used per-sample robustness measure \cite{ref64}. Local sensitivity itself is well studied: penalizing the input-Jacobian norm makes a classifier more robust \cite{ref65}, the norm tracks where a network generalizes \cite{ref66}, sampling-based estimates underlie CLEVER scores \cite{ref67} and randomized smoothing \cite{ref68}, and certified Lipschitz bounds have been developed for feedforward networks \cite{ref69}.

\subsection{Cross-model transfer and the question addressed here}\label{23-cross-model-transfer-and-the-question-addressed-here}

Adversarial examples transfer because models share non-robust features and adversarial subspaces \cite{ref70, ref71}; transfer grows with the alignment of the models' input gradients and with the vulnerability of the target \cite{ref72}, and targeted errors transfer less reliably than untargeted ones \cite{ref73}. How hard a transfer is varies strongly with the input image \cite{ref74}. A set of surrogate models can rank adversarial examples by how likely they are to transfer \cite{ref75}, while predicting whether one given example transfers to a specific model has been argued to be practically impossible \cite{ref76}. As a baseline, the same study ranks clean images by how much random noise changes the confidence of a surrogate classifier, and uses this rank to choose the images whose attacks transfer to another classifier; it performs below their main method \cite{ref75}. Noise stability shares this idea. New here are its use on face embeddings, the control for the starting similarity, the forecast of white-box as well as transferred attacks, the comparison with face image quality, and the choice of a photograph to keep. The response of the logits to random noise has been used to detect adversarial examples after an attack \cite{ref16}. FACESEC, RobFR, OODFace and the test suite RobFace measure the robustness of face recognizers \cite{ref3, ref77, ref78, ref79}; those benchmarks rank recognizers, while this study ranks photographs. Active testing evaluates a model on few labeled samples with the help of a cheaper predictor \cite{ref80, ref81}; Section 4.5 applies the same principle to attacks, with noise stability as the predictor.

\section{Materials and Methods}\label{3-materials-and-methods}

\subsection{Measuring adversarial fragility}\label{31-measuring-adversarial-fragility}

A \emph{probe} is the photograph under attack, the \emph{victim} is the attacked recognizer, and the \emph{scorer} is the recognizer that computes the noise stability. Let \(s_T(x, t)\) be the cosine similarity that the attacked recognizer \(T\) assigns between probe \(x\) and a target embedding \(t\). An attack adds a perturbation \(\delta\) within an \(L_\infty\) budget \(\epsilon\), the largest change to any pixel, in gray levels on the 0 to 255 scale. The center of an identity is the mean unit embedding of that person's images. The impersonation gain is \(G_T = s_T(x+\delta, t) - s_T(x, t)\), with \(t\) the center of another identity; the dodging drop is the fall in similarity to the probe's own identity center. The starting position is a similarity of the clean probe: for impersonation, its similarity to the target, \(s_T(x, t)\) (the starting similarity); for dodging, its similarity to its own center (the genuine similarity). Gain and drop are bounded by the remaining headroom (the gain is at most one minus the starting similarity), so a probe that starts close to its target cannot gain much (Appendix B). Fragility denotes the gain or drop after adjustment for the starting position.

\subsection{Noise stability}\label{32-noise-stability}

The noise stability of probe \(x\) on a scoring recognizer \(M\) with unit embedding \(f\) is

\[q_M(x) = \frac{1}{8}\sum_{k=1}^{8} \cos\big(f(x), f(x + n_k)\big),\]
with \(n_k\) drawn independently per pixel and channel from Gaussian noise of standard deviation \(\sigma = 4\) gray levels on the 0 to 255 scale; the noisy image is clipped to that range. With the clean pass it takes nine forward passes and no gradients; a higher value means a more stable probe. For the Jacobian \(J = \partial f / \partial x\), a first-order expansion gives \(1 - \cos(f(x), f(x+n)) \approx \tfrac{1}{2}\lVert J n \rVert^2\), and \(\mathbb{E}_n \lVert J n \rVert^2 = \sigma^2 \lVert J \rVert_F^2\), so

\[\mathbb{E}\big[1 - q_M(x)\big] \approx \tfrac{\sigma^2}{2}\lVert J \rVert_F^2 .\]

One minus the noise stability thus estimates, from forward passes alone and up to a constant factor, how strongly the embedding reacts to small pixel changes, the quantity the Hutchinson estimator \cite{ref82} measures with gradients. A targeted attack depends on a projection of the same Jacobian: to first order, the largest similarity gain toward a unit target embedding \(t\) under an \(L_\infty\) budget \(\epsilon\) is \(\epsilon \lVert J^\top t \rVert_1\). Noise stability averages over all directions, while an attack follows one. How well the first predicts the second is therefore an empirical question, and Section 4 tests it across recognizers, targets, norms and attacks.

\subsection{Datasets and recognizers}\label{33-datasets-and-recognizers}

The two main datasets are LFW and VGGFace2. From LFW \cite{ref83} we use every identity with at least ten images and the first twenty images of each (2,537 faces, 158 identities). From VGGFace2 \cite{ref84} we use the first 150 test identities in sorted order and their first twenty images (2,980 faces after detection). The other 350 test identities (6,955 faces, 18 to 20 per person) are used only to test the blend of Section 4.4 on new people.

XQLFW \cite{ref85} is a version of LFW in which part of the photographs are synthetically degraded. We cut the same 2,537 faces from XQLFW with the landmarks detected on the original LFW image, so identity, image and geometry match LFW and only quality differs. Of these faces, 1,298 are degraded and 1,239 are practically unchanged (Appendix E). Results on degraded photographs use the 1,298.

Faces are detected with RetinaFace \cite{ref86}, photographs without a detected face are left out, and the faces are aligned to 112 \ensuremath{\times} 112 pixels with the five-point ArcFace template; one detection and alignment pipeline serves every recognizer, which removes preprocessing as a source of difference between recognizers \cite{ref44}.

Four further sets serve as replications with larger galleries. The first is held out from LFW: every identity with three to nine images (3,276 faces of 743 identities after detection, center face, same alignment). The second is CPLFW \cite{ref87}, LFW identities across pose (gallery 11,560 faces of 3,907 identities, 4,000 random probes). The third is CALFW \cite{ref88}, LFW identities across age (gallery 12,172 faces of 4,024 identities, 4,000 random probes). CPLFW and CALFW can include people of the main LFW set. The fourth, DigiFace-1M \cite{ref89}, shows no real person, only rendered faces of synthetic identities: a seeded sample of 700 identities with eight images each from its first part (5,561 faces after detection, 4,000 random probes), passed through the same detection and alignment.

The benchmark uses fourteen public recognizers in four groups (Table 1); Appendix A gives the released model of each and its training set where documented. The six main recognizers, A to F, are run on every dataset and span three architecture families. Recognizer D is the only one trained on VGGFace2; the evaluation uses the disjoint VGGFace2 test identities, and the result does not depend on it (Table B3, Appendix B).

The twelve conventionally trained recognizers are called standard below, and the two adversarially trained ones, J and K, robust. Adversarial training fits a recognizer on attacked images, so that small perturbations move its embedding less; TRADES and PGD (projected gradient descent, the attack used during training) in Table 1 name two such training procedures \cite{ref77}.

\begin{table*}[t]
\centering
\caption{\textbf{Table 1.} The fourteen recognizers. The twelve standard recognizers are conventionally trained; J and K are adversarially trained. Appendix A names the released models and their documented training sets.}
\small\setlength{\tabcolsep}{4pt}%
\footnotesize
\setlength{\tabcolsep}{3pt}
\begin{tabularx}{\textwidth}{>{\hsize=0.764\hsize\raggedright\arraybackslash}X >{\hsize=1.456\hsize\raggedright\arraybackslash}X >{\hsize=1.041\hsize\raggedright\arraybackslash}X >{\hsize=0.739\hsize\raggedright\arraybackslash}X}
\toprule
Group & Recognizers & Architecture & Datasets attacked \\
\midrule
Main & A ArcFace IR-SE-50 \cite{ref90}, B iResNet-50 (CR-FIQA) \cite{ref9}, C MagFace iResNet-100 \cite{ref10}, D FaceNet \cite{ref91}, E AdaFace IR-101, F AdaFace ViT-Base \cite{ref22, ref92} & ResNet; D Inception-ResNet; F Vision Transformer & All \\
Further standard & G ArcFace IR-101, H AdaFace IR-50, I AdaFace IR-18 & ResNet & CPLFW, LFW, VGGFace2 \\
Recent standard & ArcFace iResNet-100 (Glint360K), ArcFace iResNet-50 (WebFace600K \cite{ref93}), TransFace-B (Glint360K) \cite{ref94}, called TransFace below & ResNet, Vision Transformer & LFW, VGGFace2 (TransFace also CPLFW) \\
Adversarially trained & J RobFR IR-50 (TRADES), K RobFR IR-50 (PGD) \cite{ref77} & ResNet & LFW, VGGFace2, CPLFW \\
\bottomrule
\end{tabularx}
\end{table*}

\subsection{Attacks and outcomes}\label{34-attacks-and-outcomes}

The attacker perturbs a probe within an \(L_\infty\) budget before it reaches the recognizer. Impersonation targets acceptance as another enrolled identity. Dodging aims to make the recognizer reject the probe's true identity. This matters when a system searches for people on a watchlist or checks that a person is not already enrolled.

\textbf{Targets.} The impersonation target of a probe is the other identity whose mean unit embedding is most similar to the probe's embedding in the space of the attacked recognizer (the victim). The target of a probe therefore usually differs between two victims (it is the same for 13\% to 38\% of probes). Section 4.1 reports the cross-recognizer statistic restricted to probes with a shared target. The dodging reference is the center of the probe's own identity computed without the probe itself (the leave-one-out center).

\textbf{White-box attacks.} The white-box attack is the basic iterative method (BIM) \cite{ref95}, that is, projected gradient descent (PGD) without random start \cite{ref96}. It maximizes the similarity to the target center for impersonation and minimizes the similarity to the probe's own center for dodging. It takes ten sign-gradient steps of size \(\epsilon/5\), projected to the \(\epsilon\)-ball and the valid pixel range, with budgets in gray levels on the 0 to 255 scale. The main budgets are \(\epsilon \in \{0.25, 0.5, 1, 2\}\); 4 and 8 are added for the budget to success and for tests at larger budgets. The gain differs most between probes at budgets of 0.25 to 2 and saturates from \(\epsilon = 4\) (Appendix B). Perturbations are applied to the aligned floating-point crop that the recognizer receives; Appendix B repeats the attack with the attacked crop rounded to 8 bits.

\textbf{Black-box attacks.} Transfer attacks, run on LFW and VGGFace2, use the momentum iterative fast gradient sign method (MI-FGSM) \cite{ref97}, crafted on a surrogate \(S\) with the same objectives and evaluated on a victim \(T \neq S\): momentum 1, gradient normalized by its mean absolute value, ten steps of size \(2.5\epsilon/10\), at \(\epsilon = 2\) and 8 among recognizers A to F and at \(\epsilon = 4\) among A to D, with the target identity chosen in the surrogate's space. Square Attack \cite{ref98} is a query-based attack: it sees only the victim's similarity score and has at most 1,000 queries per photograph (Appendix F).

\textbf{Outcomes.} Three outcomes are measured per probe on the attacked recognizer. The central one is the change in similarity at a fixed budget: the impersonation gain or the dodging drop. The second is the budget to success, the budget at which the attacked similarity first crosses the operating threshold. It is interpolated linearly on the budgets 0, 0.25, 0.5, 1, 2, 4 and 8, called the budget ladder below. The third is attack success at that threshold.

The threshold gives each victim a false match rate (FMR) of \(10^{-3}\) when images are compared with the centers of other identities. This is a rate per pairwise comparison, not a gallery-level false identification rate. The benchmark sets the threshold on the evaluated identities; Table 5 sets it on other identities (Section 3.7). A probe is eligible when the attack still has to succeed on it: the victim rejects the clean probe (impersonation) or accepts it (dodging). The 11\% to 14\% of probes already accepted as the nearest other identity are therefore not eligible for impersonation (Appendix F). In the benchmark, eligibility applies to the budget to success and to attack success; the correlations with the gain and the drop use all probes.

\subsection{Competing estimators}\label{35-competing-estimators}

Every estimator is oriented so that a higher value means a probe that is harder to move. FaceQAN, a FIQA method that runs a gradient attack, counts as a perturbation estimator. From here on, ``FIQA methods'' means the eight other published quality scores, without FaceQAN.

\emph{Perturbation estimators}, computed on a scoring recognizer \(M\), besides noise stability (Section 3.2):

\begin{itemize}
\tightlist
\item
  \textbf{FGSM stability} (fast gradient sign method \cite{ref99} from a random start \cite{ref100}): the cosine between \(f(x)\) and the embedding after a random sign perturbation of 0.25 gray levels and then one sign-gradient step of 0.25 gray levels that decreases this cosine. The gradient is taken at the perturbed image, since at \(x\) itself it is zero.
\item
  \textbf{FaceQAN} \cite{ref12}, following the official implementation: ten random starts with five sign-gradient steps each; the score combines the mean and the spread of the similarities along the way (formula in Appendix A).
\item
  \textbf{Input-Jacobian norm}: the Frobenius norm of \(\partial f/\partial x\) estimated with four Hutchinson samples \cite{ref82} (negated).
\item
  \textbf{PGD on \(M\)}: the impersonation gain that the white-box attack of Section 3.4 (BIM, that is, PGD without random start) reaches on \(M\) itself (negated), a reference that uses a full targeted attack.
\end{itemize}

\emph{FIQA and image statistics}, computed once per probe:

\begin{itemize}
\tightlist
\item
  \textbf{CR-FIQA} (small) \cite{ref9}, \textbf{MagFace} \cite{ref10}, \textbf{eDifFIQA} (large) \cite{ref11}, \textbf{CLIB-FIQA} \cite{ref29}, \textbf{SER-FIQ} \cite{ref24}, \textbf{FROQ} \cite{ref25} and \textbf{PFE} (probabilistic face embeddings) \cite{ref33}.
\item
  \textbf{OFIQ} (Open Source Face Image Quality) \cite{ref19}, the ISO/IEC 29794-5 reference implementation.
\item
  \textbf{Sharpness}: the variance of the Laplacian.
\end{itemize}

Appendix A gives the settings of each FIQA method and verifies all implementations but PFE on the standard EDC protocol. Appendix C tests GraFIQs \cite{ref26}, which computes quality from gradients.

\subsection{Statistical evaluation}\label{36-statistical-evaluation}

\textbf{Forecasting statistic.} The forecasting statistic is the partial Spearman correlation between an estimator and an attack outcome given the starting position: starting similarity for impersonation gain and genuine similarity for dodging drop. All variables are rank-transformed and the controls are regressed out of both. A more negative value means a stronger forecaster: \ensuremath{-}1 is an exactly inverse ranking and 0 no remaining association. Below, ``forecasts the gain at \ensuremath{-}0.56'' means that this correlation is \ensuremath{-}0.56.

The control separates fragility from position. A probe that starts close to another identity is impersonated with a small gain, so raw success rates reward any score that tracks the starting position. The statistic therefore describes how far a photograph moves under a fixed budget; whether an attack succeeds depends mainly on the starting similarity (Section 4.1). Rank transforms make it insensitive to the different similarity scales of the recognizers, and medians over scorer and victim pairs limit the influence of any single pair.

\textbf{Effect size in fifths.} To express a forecast without a correlation coefficient, the probes are divided into fifths of starting similarity and, within each, into fifths of the score. For each recognizer pair, the mean gains of the least stable and of the most stable fifth are averaged over the five fifths of starting similarity with equal weight, and their ratio is taken. Section 4.1 reports the median ratio over the thirty pairs; a random score gives 1.00.

Two values written as ``x and y'' or ``x / y'' refer to LFW and VGGFace2, in that order, unless other sets are named.

\textbf{Reported settings.} The main setting, called \emph{cross}, uses a scorer that differs from the victim and reports the median over the thirty ordered pairs of the six main recognizers, with a 95\% identity-bootstrap interval from 1,000 resamples. FIQA methods and sharpness do not depend on the scoring recognizer and take the median over the six victims. The benchmark repeats this setting on further axes: with image statistics (sharpness, yaw, pitch and brightness) added to the controls, among photographs of one person, for dodging, for the budget to success and for transferred attacks. The stricter \emph{quality controls} are the image statistics plus detector confidence and the MagFace norm. Yaw, pitch and detector confidence come from the InsightFace buffalo\_l models, and brightness is the mean gray level of the aligned crop. Appendix B defines each setting.

\textbf{Budgets.} Unless stated otherwise, white-box outcomes use \(\epsilon = 0.5\), where the gain is far from its ceiling on every recognizer. This budget lies below one 8-bit level and is a measurement setting, applied to the floating-point input. Attacks saved as 8-bit images and as JPEG files are tested in Section 4.3. The budget to success (Section 3.4) extends the result beyond \(\epsilon = 0.5\). On recognizers A to F every eligible probe succeeds by \(\epsilon = 8\), so every value lies within the tested range.

\textbf{Tests.} Differences between estimators are tested with paired identity-bootstrap intervals that use the same resamples for both estimators (numbers of resamples in Appendix A). The bootstrap resamples persons. It holds the recognizers, attack targets and thresholds fixed, so its intervals describe the tested recognizers; Section 4.1 and Appendices B and D examine the choice of recognizers.

Three comparisons are primary (chosen during the analysis): the cross-recognizer forecast, its lead over the strongest FIQA method, and the benefit of photograph selection over a random choice (random-target protocol, Section 3.7). On both datasets the 95\% interval of each excludes zero (tests in Appendix A). The held-out LFW identities, CPLFW, CALFW and DigiFace-1M serve as replications of the first two (Table 3). The lead over FaceQAN is reported with its own intervals (Table B2, Appendix B). All other comparisons are descriptive and carry unadjusted intervals.

\subsection{Photograph selection protocol}\label{37-photograph-selection-protocol}

A deployment that holds several images of a person often chooses which one is used downstream, such as a document photograph or a published profile image. An attacker may later obtain the kept photograph and alter it so that a recognizer accepts it as another person. That other person can be the attacker: online identity checks compare a submitted image of a document with a live image of the person who presents it. The source photograph is then fixed by the document, and the alteration is digital. The choice of capture is a measure the issuer can take beforehand. It is evaluated mainly toward random target identities, that is, against an attacker who does not resemble the holder; Section 4.4 also reports the target most similar to the photograph. Small budgets matter here because a faint alteration is hard to see. The realistic case without access to the recognizer is a transferred attack, made on a public recognizer; Section 4.4 tests it at budgets of up to eight gray levels. An attacker free to choose any source image is outside this setting, and choosing an enrolled reference is a different one (Section 5.3).

One image is kept per identity from its up to twenty images, by a rule computed on a recognizer M other than the attacked victim. The rules are:

\begin{itemize}
\tightlist
\item
  a random photograph: the expected outcome of a uniformly random choice, computed as the mean over all of a person's images with every person weighted equally;
\item
  eDifFIQA, the strongest of the quality rules that run no attack;
\item
  FaceQAN on M, a quality score built from attacks;
\item
  the input-Jacobian norm on M, which needs gradients;
\item
  noise stability on M;
\item
  a blend that ranks each person's images by 0.4 times their within-person rank under noise stability plus 0.6 times their rank under eDifFIQA. The weight was selected on the two evaluated datasets (rule in Appendix G). Ties go to the more stable photograph. A second blend, the light blend, uses an eDifFIQA weight of 0.2. This weight was chosen from the curve in Table G1, where it lowers impersonation success as much as noise stability alone. Both weights were fixed before the 350 new people were attacked.
\end{itemize}

Two protocols are used. The \emph{random-target protocol} serves the primary test: each photograph has one random target identity of its own, drawn once and used for every victim, and the thresholds are set on all identities (Appendix G). The \emph{common-target protocol} serves the comparison of rules in Table 5. Success rates therefore differ slightly between the two.

In the common-target protocol, every photograph of a person is attacked toward the same three random target identities, shared by all victims, so that the rules differ only in the photograph they keep (BIM, \(\epsilon = 2\), victims A to F). The identities are split into two halves, and each half is evaluated with the threshold (FMR \(10^{-3}\)) set on the other, so every identity counts. Rates are averaged over the three targets and the thirty scorer and victim pairs, on 158 and 150 identities. In both protocols success is counted on every kept photograph, including the few that the victim already accepts as the target before the attack (at most 0.1\%). Clean false rejection compares the kept photograph with its leave-one-out identity center, and the realized false match rate compares it with every other identity center.

\section{Results}\label{4-results}

\subsection{Noise stability predicts fragility across recognizers}\label{41-noise-stability-predicts-fragility-across-recognizers}

Noise stability from one recognizer predicts the attack gain on another (Figure 2). The median partial Spearman correlation over the thirty recognizer pairs is \ensuremath{-}0.68 on both datasets ({[}\ensuremath{-}0.71, \ensuremath{-}0.65{]} on LFW and {[}\ensuremath{-}0.71, \ensuremath{-}0.66{]} on VGGFace2), and every pair is negative (\ensuremath{-}0.55 to \ensuremath{-}0.80 on LFW, \ensuremath{-}0.49 to \ensuremath{-}0.80 on VGGFace2). Without any control for the starting position the median is almost the same, \ensuremath{-}0.67 on LFW and \ensuremath{-}0.68 on VGGFace2. The size of the effect is easiest to see in fifths. Among photographs that start similarly close to the target, the least stable fifth gains 1.43 times (LFW, {[}1.39, 1.46{]}) and 1.50 times (VGGFace2, {[}1.45, 1.55{]}) as much as the most stable fifth. For FaceQAN the ratios are 1.37 and 1.43, lower by 0.05 {[}0.04, 0.08{]} and 0.07 {[}0.05, 0.10{]} (computed before rounding); for eDifFIQA and OFIQ they are 1.23 to 1.32.

When the scoring recognizer is itself attacked, the median is \ensuremath{-}0.78 and \ensuremath{-}0.81, so most of the strength carries over to other recognizers. The cross-recognizer forecast is as strong across architecture families as within one: \ensuremath{-}0.67 on both datasets over the eighteen pairs that cross families, \ensuremath{-}0.69 on both over the twelve pairs among the ResNet variants. It also holds among photographs of one person and for the budget an attack needs (Table 2). Restricted to probes whose target identity is the same on both recognizers, it is \ensuremath{-}0.72 on both datasets. The forecast carries over because the recognizers largely agree on which photographs are fragile: the first principal component of their six fragility rankings carries 69\% to 74\% of the variance, against 16.7\% if they shared nothing (Appendix D).

\begin{figure*}[t]
\centering
\includegraphics[width=\textwidth]{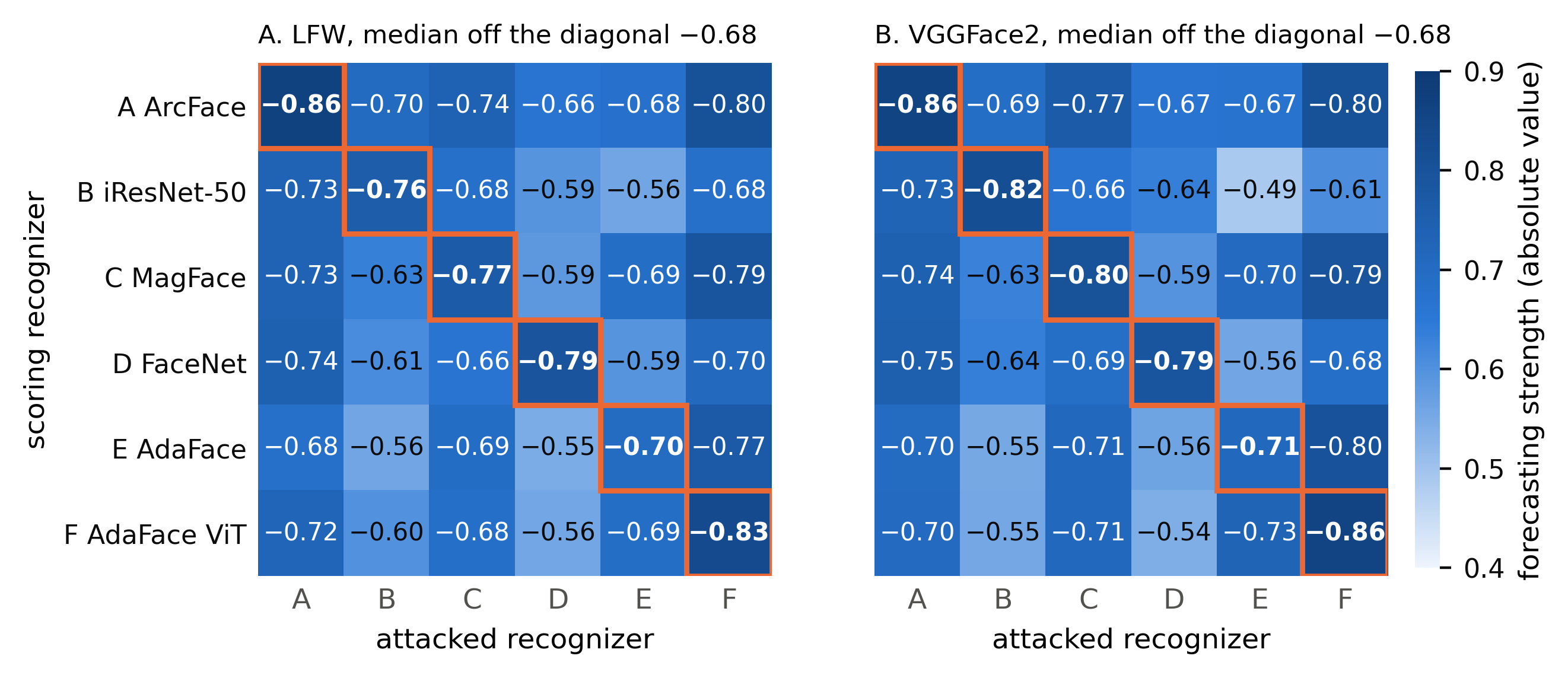}
\Description{Noise stability across recognizers}
\caption{\textbf{Figure 2.} Partial Spearman correlation between noise stability computed on recognizer M (rows) and the white-box (BIM) impersonation gain on recognizer T (columns), given starting similarity, \ensuremath{\epsilon} = 0.5. A: ArcFace IR-SE-50; B: iResNet-50 (CR-FIQA); C: MagFace iResNet-100; D: FaceNet (Inception-ResNet); E: AdaFace IR-101; F: AdaFace ViT-Base. Outlined cells on the diagonal: scorer = victim.}
\end{figure*}

\textbf{The estimator benchmark.} Table 2 and Figure 3 compare the fourteen estimators. On LFW and VGGFace2 the five perturbation estimators of Section 3.5 rank above sharpness and all other quality scores. Noise stability is the strongest estimator, or within 0.02 of the strongest, in every column of Table 2. It is level with the input Jacobian on LFW and slightly ahead on VGGFace2. It leads FaceQAN by 0.08 {[}0.06, 0.10{]} on LFW and 0.12 {[}0.08, 0.14{]} on VGGFace2, and the strongest FIQA method by 0.28 {[}0.24, 0.32{]} and 0.25 {[}0.20, 0.30{]} (Table B2, Appendix B).

The lead holds for dodging: noise stability is ahead of every quality score, and of FaceQAN by 0.12 {[}0.10, 0.14{]} and 0.15 {[}0.11, 0.17{]}. The Jacobian is slightly stronger when the scoring recognizer is itself attacked (Table B1) and, on LFW, with image statistics controlled. CR-FIQA and SER-FIQ come last. SER-FIQ measures stability under dropout in the final layers, not the input sensitivity an attack exploits.

\begin{table*}[t]
\centering
\caption{\textbf{Table 2.} Fragility-estimator benchmark under white-box attack, LFW / VGGFace2. Partial Spearman correlation between the estimator and the attack outcome given the starting position; more negative is stronger. Settings as in Section 3.6. Budget to success is negated, so that a higher value means more fragile. n/a: sharpness is itself a control; the budget was not computed for PGD on M. Cost: forward (F) and backward (B) passes per probe and scoring recognizer; own: the method runs its own network. Bold: best per column and dataset, ties included. Same-recognizer and transfer results: Table B1 (Appendix B).}
\small\setlength{\tabcolsep}{4pt}%
\footnotesize
\setlength{\tabcolsep}{2.5pt}
\begin{tabularx}{\textwidth}{>{\hsize=1.319\hsize\raggedright\arraybackslash}X >{\hsize=0.924\hsize\raggedright\arraybackslash}X >{\hsize=0.776\hsize\raggedright\arraybackslash}X >{\hsize=1.129\hsize\raggedright\arraybackslash}X >{\hsize=0.966\hsize\raggedright\arraybackslash}X >{\hsize=0.903\hsize\raggedright\arraybackslash}X >{\hsize=0.983\hsize\raggedright\arraybackslash}X}
\toprule
Estimator & Cost & Cross & + image statistics & Within identity & Dodging & Imp. budget to success \\
\midrule
Noise stability & 9F & \textbf{\ensuremath{-}0.68}/\textbf{\ensuremath{-}0.68} & \ensuremath{-}0.63/\textbf{\ensuremath{-}0.63} & \textbf{\ensuremath{-}0.63}/\textbf{\ensuremath{-}0.61} & \textbf{\ensuremath{-}0.69}/\textbf{\ensuremath{-}0.69} & \ensuremath{-}0.63/\textbf{\ensuremath{-}0.63} \\
Input Jacobian & 1F+4B & \textbf{\ensuremath{-}0.68}/\ensuremath{-}0.65 & \textbf{\ensuremath{-}0.65}/\ensuremath{-}0.62 & \textbf{\ensuremath{-}0.63}/\ensuremath{-}0.59 & \ensuremath{-}0.68/\ensuremath{-}0.65 & \textbf{\ensuremath{-}0.64}/\ensuremath{-}0.61 \\
PGD on M & 10F+10B & \ensuremath{-}0.65/\ensuremath{-}0.61 & \ensuremath{-}0.60/\ensuremath{-}0.57 & \ensuremath{-}0.58/\ensuremath{-}0.56 & \ensuremath{-}0.60/\ensuremath{-}0.59 & n/a \\
FGSM stability & 3F+1B & \ensuremath{-}0.62/\ensuremath{-}0.62 & \ensuremath{-}0.59/\ensuremath{-}0.58 & \ensuremath{-}0.57/\ensuremath{-}0.55 & \ensuremath{-}0.60/\ensuremath{-}0.63 & \ensuremath{-}0.59/\ensuremath{-}0.56 \\
FaceQAN & 50F+50B & \ensuremath{-}0.60/\ensuremath{-}0.56 & \ensuremath{-}0.56/\ensuremath{-}0.51 & \ensuremath{-}0.54/\ensuremath{-}0.50 & \ensuremath{-}0.57/\ensuremath{-}0.55 & \ensuremath{-}0.57/\ensuremath{-}0.51 \\
OFIQ & own & \ensuremath{-}0.40/\ensuremath{-}0.43 & \ensuremath{-}0.36/\ensuremath{-}0.30 & \ensuremath{-}0.35/\ensuremath{-}0.35 & \ensuremath{-}0.30/\ensuremath{-}0.34 & \ensuremath{-}0.38/\ensuremath{-}0.39 \\
PFE & 1F own & \ensuremath{-}0.38/\ensuremath{-}0.38 & \ensuremath{-}0.36/\ensuremath{-}0.27 & \ensuremath{-}0.31/\ensuremath{-}0.31 & \ensuremath{-}0.27/\ensuremath{-}0.26 & \ensuremath{-}0.36/\ensuremath{-}0.34 \\
eDifFIQA & 1F own & \ensuremath{-}0.38/\ensuremath{-}0.44 & \ensuremath{-}0.31/\ensuremath{-}0.24 & \ensuremath{-}0.39/\ensuremath{-}0.46 & \ensuremath{-}0.30/\ensuremath{-}0.38 & \ensuremath{-}0.35/\ensuremath{-}0.41 \\
CLIB-FIQA & 1F own & \ensuremath{-}0.35/\ensuremath{-}0.43 & \ensuremath{-}0.27/\ensuremath{-}0.19 & \ensuremath{-}0.37/\ensuremath{-}0.46 & \ensuremath{-}0.31/\ensuremath{-}0.38 & \ensuremath{-}0.34/\ensuremath{-}0.40 \\
MagFace & 1F & \ensuremath{-}0.35/\ensuremath{-}0.35 & \ensuremath{-}0.31/\ensuremath{-}0.24 & \ensuremath{-}0.30/\ensuremath{-}0.32 & \ensuremath{-}0.22/\ensuremath{-}0.24 & \ensuremath{-}0.33/\ensuremath{-}0.31 \\
Sharpness & none & \ensuremath{-}0.33/\ensuremath{-}0.40 & n/a & \ensuremath{-}0.41/\ensuremath{-}0.46 & \ensuremath{-}0.37/\ensuremath{-}0.37 & \ensuremath{-}0.32/\ensuremath{-}0.38 \\
FROQ & 1F & \ensuremath{-}0.31/\ensuremath{-}0.32 & \ensuremath{-}0.21/\ensuremath{-}0.20 & \ensuremath{-}0.39/\ensuremath{-}0.34 & \ensuremath{-}0.28/\ensuremath{-}0.25 & \ensuremath{-}0.29/\ensuremath{-}0.27 \\
CR-FIQA & 1F & \ensuremath{-}0.11/\ensuremath{-}0.16 & \ensuremath{-}0.11/\ensuremath{-}0.08 & \ensuremath{-}0.12/\ensuremath{-}0.16 & \ensuremath{-}0.02/\ensuremath{-}0.02 & \ensuremath{-}0.12/\ensuremath{-}0.14 \\
SER-FIQ & 30F & \ensuremath{-}0.05/\ensuremath{-}0.03 & \ensuremath{-}0.09/\ensuremath{-}0.07 & \ensuremath{-}0.02/+0.02 & +0.05/+0.01 & \ensuremath{-}0.06/\ensuremath{-}0.01 \\
\bottomrule
\end{tabularx}
\end{table*}

\begin{figure*}[t]
\centering
\includegraphics[width=\textwidth]{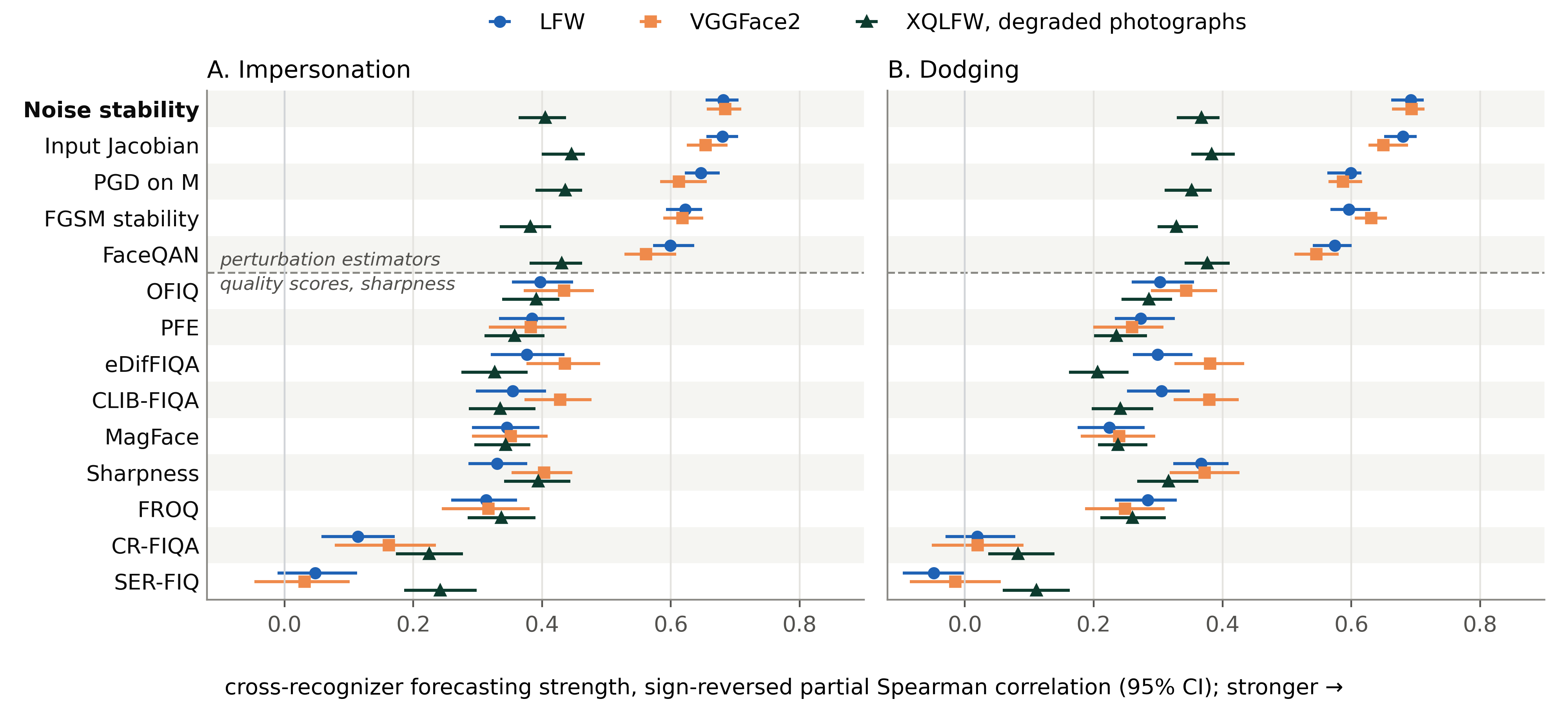}
\Description{Benchmark of fragility estimators}
\caption{\textbf{Figure 3.} Cross-recognizer forecasting strength of fourteen fragility estimators for impersonation (A) and dodging (B) on LFW, VGGFace2 and the 1,298 degraded photographs of XQLFW: the sign-reversed median partial Spearman correlation between the estimator computed on recognizer M and the effect of the white-box attack (BIM, \ensuremath{\epsilon} = 0.5) on recognizer T \ensuremath{\neq} M, given the starting position, with 95\% identity-bootstrap intervals. Estimators above the dashed line are the perturbation estimators of Section 3.5; those below are the other quality scores and sharpness. The forecast is weaker on degraded photographs (Appendix E).}
\end{figure*}

\textbf{Cost.} On one RTX 4090 at batch 32, noise stability costs 2.9 to 12.2 ms per image across the six recognizers, against 3.3 to 14.8 ms for the input Jacobian and 35 to 171 ms for FaceQAN.

\textbf{What decides attack success.} Whether an attack succeeds depends mainly on the starting position. The starting similarity alone predicts impersonation success at \(\epsilon = 0.25\) with an area under the ROC curve (AUROC) of at least 0.949, and noise stability adds 0.003 to 0.029. For dodging it adds 0.013 to 0.093 to the AUROC of the genuine similarity (Table F1, Appendix F). Among photographs with a similar starting position, noise stability shows which ones the attack defeats: its AUROC within fifths of starting similarity is 0.82 and 0.84, against 0.70 and 0.74 for the better of eDifFIQA and OFIQ.

\subsection{Fragility contains information beyond face image quality}\label{42-fragility-contains-information-beyond-face-image-quality}

\textbf{Same person, same quality, different fragility.} Two photographs of one person can have nearly the same quality score and differ in fragility (Figure 4). For each person we take, among the pairs of photographs with nearly equal eDifFIQA quality and starting similarity, the pair that differs most in noise stability. Averaged over the other five recognizers, the attack moves the less stable photograph of the pair further for 86\% to 95\% of the people on LFW and 87\% to 98\% on VGGFace2, depending on the scorer. With a shuffled score in place of that of recognizer A, the share is 48\% and 52\%. The median increase in gain is 15\% to 23\%. The more stable photograph is often also the sharper one. With sharpness matched as well, the less stable photograph still moves further for 71\% to 88\% and 76\% to 90\% of the people (Appendix C).

\begin{figure*}[t]
\centering
\includegraphics[width=\textwidth]{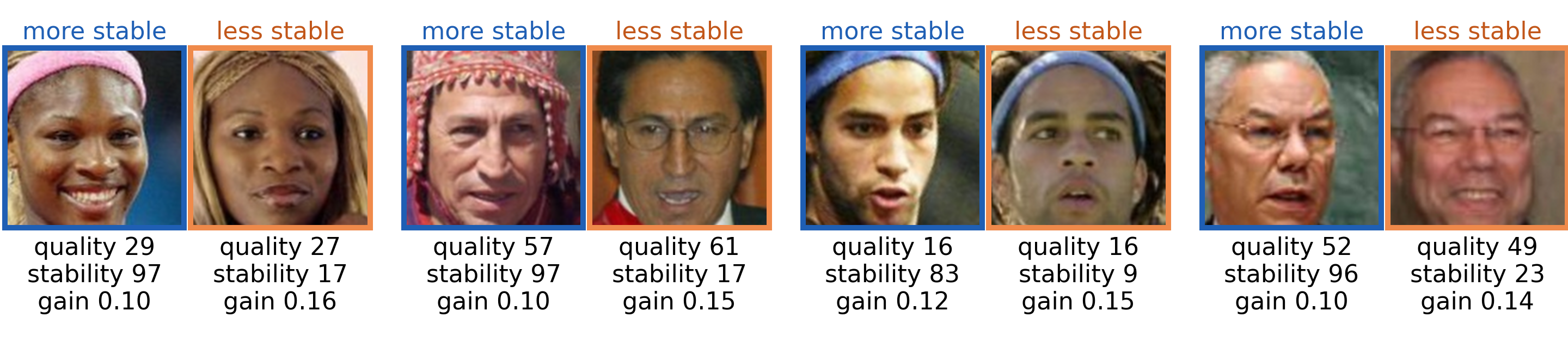}
\Description{Matched pairs of photographs}
\caption{\textbf{Figure 4.} Two photographs of the same person with nearly equal quality scores can differ in how far an attack moves them. In each pair the less stable photograph has the larger gain, so it is easier to attack. Each pair shows one person, from LFW \cite{ref83}; the pairs are matched in quality and starting similarity, not in sharpness. Quality (eDifFIQA) and stability (noise stability on recognizer A) are percentiles over LFW. Gain: impersonation gain at \ensuremath{\epsilon} = 0.5, averaged over the attacked recognizers B to F. Shown are the four people with the largest gap in stability among the 155 with a matched pair, so their differences in gain are larger than typical; over all 155, the less stable photograph moves further for 95\%, and its gain is 21\% larger in the median. The photographs are shown unattacked. They belong to their owners and are not covered by the license of this article.}
\end{figure*}

\textbf{Individual scores.} The strongest FIQA method reaches 58\% and 64\% of the strength of noise stability (Table 2). Much of that strength is shared with image statistics. With sharpness, pose and brightness controlled, noise stability keeps \ensuremath{-}0.63 on both datasets, and every FIQA method is at \ensuremath{-}0.36 or weaker. With the stricter quality controls, the FIQA methods fall to \ensuremath{-}0.20 or weaker, and the five perturbation estimators keep 83\% to 91\% of their strength (Table C1, Appendix C).

\textbf{Combined scores.} Seven FIQA scores (OFIQ, eDifFIQA, CLIB-FIQA, MagFace, FROQ, CR-FIQA and SER-FIQ) and sharpness, called the quality set below, are fitted together to each victim's impersonation gain, by least squares on ranks with identity-grouped five-fold cross-fitting. The combination reaches \ensuremath{-}0.50 and \ensuremath{-}0.51, against \ensuremath{-}0.68 for noise stability on another recognizer, although it is fitted to the victim itself. With the starting position and the combination both controlled, noise stability still forecasts the gain at \ensuremath{-}0.56 and \ensuremath{-}0.58. The same holds for dodging. A nonlinear model that adds PFE and FaceQAN comes closer, at \ensuremath{-}0.63 and \ensuremath{-}0.66, and noise stability still strengthens it (Appendix C).

Two stronger baselines come close to noise stability. The first is a variant of FaceQAN that uses only the last attack step and a softer flip factor, tested on recognizers A to D. It costs as much as FaceQAN and stays slightly behind noise stability (the interval of the difference on VGGFace2 includes zero). The second is the quality set and the median FaceQAN rank of five recognizers, fitted together to the victim. It reaches \ensuremath{-}0.72 and \ensuremath{-}0.71, against \ensuremath{-}0.73 on both datasets for the median noise-stability rank of the same five recognizers. Noise stability still adds information beyond this combination (\ensuremath{-}0.36 and \ensuremath{-}0.40; Appendix C).

Noise stability needs a face recognizer as scorer. Computed on an ImageNet classifier instead, it falls to \ensuremath{-}0.37 on both datasets, near the level of the FIQA methods (Appendix C).

\subsection{Generalization across people, attacks and recognizers}\label{43-generalization-across-people-attacks-and-recognizers}

\textbf{New people, pose, age and synthetic faces.} The forecast keeps its strength and its lead over eDifFIQA and CLIB-FIQA on four further sets (Table 3): the held-out LFW identities, CPLFW (mean absolute yaw 38 degrees), CALFW (age gaps within each identity) and the synthetic faces of DigiFace-1M \cite{ref89}. The cross-recognizer medians are \ensuremath{-}0.63 to \ensuremath{-}0.73. On DigiFace-1M the input Jacobian is stronger (\ensuremath{-}0.79 against \ensuremath{-}0.73). Pose weakens the forecast somewhat: on CPLFW it is \ensuremath{-}0.66 for the third of the probes with the smallest yaw and \ensuremath{-}0.61 for the third with the largest.

\begin{table*}[t]
\centering
\caption{\textbf{Table 3.} Replications with larger galleries. Median over ordered recognizer pairs (scorer different from victim) of the partial Spearman correlation of the estimator with the impersonation gain at \ensuremath{\epsilon} = 0.5 given starting similarity (dodging: with the drop of the genuine similarity given the genuine similarity); parentheses give the range over the pairs. Forecasts with quality controls: Table C2 (Appendix C). 95\% identity-bootstrap interval of the noise-stability median: {[}\ensuremath{-}0.68, \ensuremath{-}0.65{]} on LFW held-out, {[}\ensuremath{-}0.65, \ensuremath{-}0.62{]} on CPLFW (A to F), {[}\ensuremath{-}0.66, \ensuremath{-}0.63{]} (A to I), {[}\ensuremath{-}0.69, \ensuremath{-}0.66{]} on CALFW and {[}\ensuremath{-}0.75, \ensuremath{-}0.72{]} on DigiFace-1M, where eDifFIQA's interval is {[}\ensuremath{-}0.38, \ensuremath{-}0.32{]}. CLIB-FIQA is within 0.05 of eDifFIQA in every cell.}
\small\setlength{\tabcolsep}{4pt}%
\footnotesize
\setlength{\tabcolsep}{2.5pt}
\begin{tabularx}{\textwidth}{>{\hsize=2.078\hsize\raggedright\arraybackslash}X >{\hsize=0.735\hsize\raggedright\arraybackslash}X >{\hsize=0.735\hsize\raggedright\arraybackslash}X >{\hsize=1.502\hsize\raggedright\arraybackslash}X >{\hsize=0.735\hsize\raggedright\arraybackslash}X >{\hsize=0.607\hsize\raggedright\arraybackslash}X >{\hsize=0.607\hsize\raggedright\arraybackslash}X}
\toprule
Set & Gallery identities & Recognizer pairs & Noise stability & Noise stability, dodging & Input Jacobian & eDifFIQA \\
\midrule
LFW held-out & 743 & 30 & \ensuremath{-}0.66 (\ensuremath{-}0.54 to \ensuremath{-}0.79) & \ensuremath{-}0.67 & \ensuremath{-}0.66 & \ensuremath{-}0.37 \\
CPLFW, A to F & 3,907 & 30 & \ensuremath{-}0.63 (\ensuremath{-}0.47 to \ensuremath{-}0.75) & \ensuremath{-}0.63 & \ensuremath{-}0.61 & \ensuremath{-}0.37 \\
CPLFW, A to I & 3,907 & 72 & \ensuremath{-}0.65 (\ensuremath{-}0.47 to \ensuremath{-}0.76) & \ensuremath{-}0.65 & \ensuremath{-}0.64 & \ensuremath{-}0.39 \\
CALFW, A to F & 4,024 & 30 & \ensuremath{-}0.68 (\ensuremath{-}0.48 to \ensuremath{-}0.82) & \ensuremath{-}0.67 & \ensuremath{-}0.67 & \ensuremath{-}0.35 \\
DigiFace-1M (synthetic), A to F & 700 & 30 & \ensuremath{-}0.73 (\ensuremath{-}0.57 to \ensuremath{-}0.86) & \ensuremath{-}0.70 & \ensuremath{-}0.79 & \ensuremath{-}0.35 \\
\bottomrule
\end{tabularx}
\end{table*}

\textbf{Attack configurations.} For white-box \(L_\infty\) budgets up to 2, the forecast holds across attack algorithms such as Auto-PGD \cite{ref101} and across targets; it also holds under an \(L_2\) attack (Table B3, Appendix B). Neither sharpness nor any FIQA method goes beyond \ensuremath{-}0.49 in these settings. At larger budgets the impersonation gain nears its ceiling and separates photographs less well: \ensuremath{-}0.36 on both datasets at \(\epsilon = 4\), and \ensuremath{-}0.04 and \ensuremath{-}0.09 at \(\epsilon = 8\), where the coarse steps of the ten-step attack also contribute (Appendix B). The budget to success and the dodging drop have no such ceiling and stay predictable.

\textbf{Transferred attacks.} For transfer among the six main recognizers, noise stability is rank-averaged over the four that are neither surrogate nor victim. It forecasts the dodging drop at \ensuremath{-}0.71 to \ensuremath{-}0.76 at two and eight gray levels. It forecasts the impersonation gain at \ensuremath{-}0.56 at two gray levels and less well at eight (\ensuremath{-}0.34 on both datasets; Table 4). It is close to the Jacobian and ahead of FaceQAN and the quality scores at every budget (Table B3). For impersonation at two gray levels, PGD on M, which runs a full attack, reaches \ensuremath{-}0.58 (Table B1). Transfer with diverse inputs \cite{ref102} changes these values by at most 0.01 (Table B3).

\begin{table*}[t]
\centering
\caption{\textbf{Table 4.} Forecast of noise stability by attack: cross-recognizer median partial Spearman correlation given the starting position. White-box and Square Attack rows use one scorer other than the victim; transfer rows average the ranks of the four recognizers that are neither surrogate nor victim (one scorer: \ensuremath{-}0.51 and \ensuremath{-}0.52 for impersonation at \ensuremath{\epsilon} = 2, \ensuremath{-}0.64 and \ensuremath{-}0.66 for dodging at \ensuremath{\epsilon} = 8). Budgets to success and numbers of queries enter negated, so that more negative is stronger in every row. Further settings: Table B3 (Appendix B).}
\small\setlength{\tabcolsep}{4pt}%
\footnotesize
\setlength{\tabcolsep}{3pt}
\begin{tabularx}{\textwidth}{>{\hsize=1.812\hsize\raggedright\arraybackslash}X >{\hsize=1.044\hsize\raggedright\arraybackslash}X >{\hsize=0.524\hsize\raggedright\arraybackslash}X >{\hsize=0.621\hsize\raggedright\arraybackslash}X}
\toprule
Attack on the victim & Outcome & LFW & VGGFace2 \\
\midrule
White-box, \(\epsilon = 0.5\) (benchmark) & Impersonation gain & \ensuremath{-}0.68 & \ensuremath{-}0.68 \\
White-box, \(\epsilon = 2\) & Impersonation gain & \ensuremath{-}0.60 & \ensuremath{-}0.61 \\
White-box, \(\epsilon = 4\) & Impersonation gain & \ensuremath{-}0.36 & \ensuremath{-}0.36 \\
White-box, \(\epsilon = 8\) & Impersonation gain & \ensuremath{-}0.04 & \ensuremath{-}0.09 \\
White-box, ladder up to 8 & Budget to success & \ensuremath{-}0.63 & \ensuremath{-}0.63 \\
White-box, \(\epsilon = 4\) & Dodging drop & \ensuremath{-}0.70 & \ensuremath{-}0.70 \\
White-box, \(\epsilon = 8\) & Dodging drop & \ensuremath{-}0.57 & \ensuremath{-}0.57 \\
White-box, crop rounded to 8 bits, \(\epsilon = 1\) & Impersonation gain & \ensuremath{-}0.66 & \ensuremath{-}0.68 \\
White-box on the photograph, JPEG and re-detection, \(\epsilon = 1\) & Impersonation gain & \ensuremath{-}0.69 & \ensuremath{-}0.69 \\
Transfer (MI-FGSM), \(\epsilon = 2\) & Impersonation gain & \ensuremath{-}0.56 & \ensuremath{-}0.56 \\
Transfer (MI-FGSM), \(\epsilon = 8\) & Impersonation gain & \ensuremath{-}0.34 & \ensuremath{-}0.34 \\
Transfer (MI-FGSM), \(\epsilon = 2\) & Dodging drop & \ensuremath{-}0.73 & \ensuremath{-}0.76 \\
Transfer (MI-FGSM), \(\epsilon = 8\) & Dodging drop & \ensuremath{-}0.71 & \ensuremath{-}0.72 \\
Square Attack, \(\epsilon = 8\) & Queries to impersonation & \ensuremath{-}0.15 & \ensuremath{-}0.19 \\
Square Attack, \(\epsilon = 8\) & Queries to dodging & \ensuremath{-}0.03 & \ensuremath{-}0.04 \\
\bottomrule
\end{tabularx}
\end{table*}

\textbf{A scorer fixed in advance.} A deployment uses one scoring recognizer. Choosing it on LFW alone gives recognizer A, which forecasts the five other victims most strongly there (median \ensuremath{-}0.70). On VGGFace2, the held-out LFW identities, CPLFW, CALFW and DigiFace-1M its medians are \ensuremath{-}0.67 to \ensuremath{-}0.79, and the weakest single victim reaches \ensuremath{-}0.60. On each of these five sets it is ahead of eDifFIQA for all five victims, by a median of 0.28 to 0.43 (the interval of every median excludes zero).

\textbf{Image encoding, recent recognizers and enrollment.} The forecast also holds when the attacked crop is rounded to 8 bits, and when the original photograph is attacked and then passes through JPEG compression, re-detection and re-alignment (Table 4). On the three recent recognizers (Table 1), scores from A to F forecast the impersonation gain at \ensuremath{-}0.60 and \ensuremath{-}0.67. With each identity enrolled by one photograph, the forecast stays at \ensuremath{-}0.68 and \ensuremath{-}0.70 (Appendix B).

\textbf{Demographic groups.} Within groups of predicted gender and age, noise stability forecasts the gain at \ensuremath{-}0.62 to \ensuremath{-}0.71, against \ensuremath{-}0.23 to \ensuremath{-}0.46 for eDifFIQA. Fragility itself differs between groups: it is higher for faces predicted female, by 10 and 15 percentile points, and for younger faces (Appendix E).

\textbf{Where the forecast weakens.} The forecast is weaker in five cases: impersonation at large budgets, from four gray levels in white-box attack and at eight in transfer, where most attacks succeed (Table 4); query-based attacks; degraded photographs; adversarially trained recognizers; and one weak scorer, TransFace.

\textbf{Query-based attacks.} Query counts are forecast weakly. Under Square Attack, noise stability on another recognizer forecasts the number of queries to impersonation at \ensuremath{-}0.15 and \ensuremath{-}0.19, still ahead of every FIQA method; FaceQAN reaches \ensuremath{-}0.14 on both datasets. For dodging, few probes are defeated on four of the six victims, and the median over all victims is \ensuremath{-}0.03 and \ensuremath{-}0.04 (Appendix F).

\textbf{Degraded photographs.} On the 1,298 degraded photographs of XQLFW the forecast weakens to \ensuremath{-}0.40 {[}\ensuremath{-}0.44, \ensuremath{-}0.36{]}, against \ensuremath{-}0.66 on the LFW originals of the same photographs. FaceQAN (\ensuremath{-}0.43), sharpness (\ensuremath{-}0.39) and OFIQ, the strongest FIQA method (\ensuremath{-}0.39), are level with it there. With quality controls noise stability keeps \ensuremath{-}0.17 on these photographs, and the FIQA methods fall to between \ensuremath{-}0.06 and +0.07 (Appendix E). When degradation makes a photograph more fragile, its noise stability usually falls. Between the LFW photographs and their degraded XQLFW copies, a larger drop in noise stability on one recognizer goes with a larger rise in attack gain on another (Spearman \ensuremath{-}0.42 {[}\ensuremath{-}0.46, \ensuremath{-}0.37{]}). Appendix E tests eight single degradations.

\textbf{Adversarially trained recognizers.} Adversarial training changes which photographs are fragile, so a robust victim needs a robust scorer. From a standard recognizer to a robust one, noise stability forecasts the gain at \ensuremath{-}0.20 on LFW and \ensuremath{-}0.10 on VGGFace2. Between the robust recognizers J and K it reaches \ensuremath{-}0.45 on LFW and \ensuremath{-}0.46 on VGGFace2. When the attacked robust recognizer is also the scorer, it reaches \ensuremath{-}0.66 on LFW and \ensuremath{-}0.70 on VGGFace2 (Table B4, Appendix B). On CPLFW the forecast between J and K is weaker (\ensuremath{-}0.34; Appendix B). Both recognizers are IR-50 models from one release, so the result describes these two.

\textbf{A weak scorer: TransFace.} One standard recognizer, the Vision Transformer TransFace, is a weak scorer at the default noise level. It forecasts recognizers A to F at \ensuremath{-}0.18 on LFW, \ensuremath{-}0.29 on VGGFace2 and \ensuremath{-}0.30 on CPLFW, and attacks on itself at \ensuremath{-}0.22 and \ensuremath{-}0.31. A score from two noise levels closes only part of the gap (Appendix B).

\subsection{Selecting photographs less vulnerable to impersonation}\label{44-selecting-photographs-less-vulnerable-to-impersonation}

The success of an attack falls steadily from the least to the most stable photographs (Figure 5A and B). Table 5 and Figure 5C compare the selection rules in the common-target protocol of Section 3.7. The targets are random identities, which start farther away than the nearest identity of Section 3.4, so success at \(\epsilon = 2\) stays below 100\%. Among the single scores, keeping the most stable photograph gives the lowest impersonation success, 9.5 and 11.1 points below a random photograph. It is also below the eDifFIQA and FaceQAN choices on both datasets. The input-Jacobian norm, which needs gradients, is level on LFW and 1.1 points behind on VGGFace2, where its clean false rejection is lower by 1.0 {[}0.1, 2.0{]} points (Appendix G). In the protocol of Table 5 the reduction is present on every attacked recognizer, from 3.2 to 14.7 points on LFW and from 4.0 to 16.3 on VGGFace2. In the primary test (random-target protocol) it is 9.3 {[}7.2, 11.6{]} and 11.8 {[}9.3, 14.6{]} points (Appendix G).

\begin{figure*}[t]
\centering
\includegraphics[width=\textwidth]{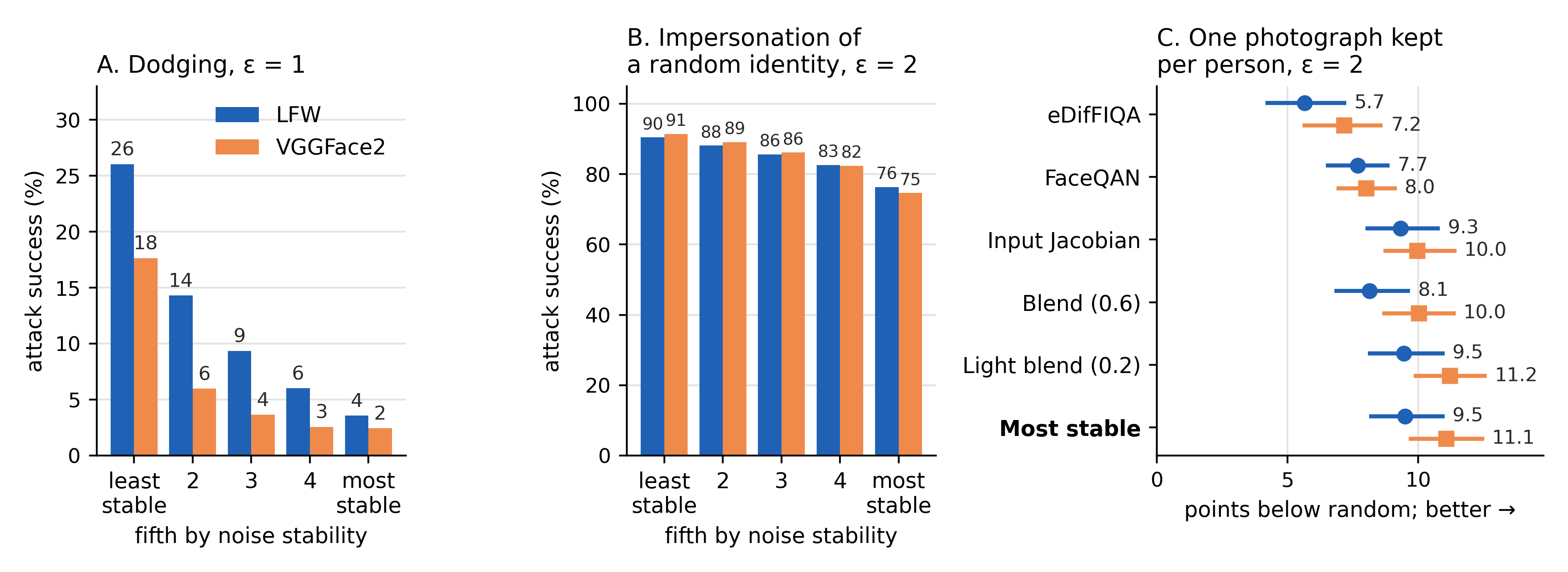}
\Description{Attack success by noise stability}
\caption{\textbf{Figure 5.} Noise stability computed on one recognizer separates the photographs an attack defeats on another (A to F, mean over the thirty scorer and victim pairs). (A) Dodging success at \ensuremath{\epsilon} = 1 among probes accepted when clean, by fifth of noise stability. (B) Impersonation success toward a random identity at \ensuremath{\epsilon} = 2, by fifth of noise stability. Neither panel controls for the starting position, and the vertical scales differ. (C) Reduction in impersonation success at \ensuremath{\epsilon} = 2, in percentage points below a random photograph, when one photograph is kept per person by each rule of Table 5, with 95\% paired identity-bootstrap intervals.}
\end{figure*}

The most stable photographs start as close to the target as random ones, but the attack moves them less. The gain toward the target is 0.065 and 0.068 lower than that of a random photograph (Appendix G). Realized false match rates stay close to the nominal operating point under every rule (Table 5).

\textbf{The cost, and a blend that reduces it.} The most stable photograph is falsely rejected more often than the eDifFIQA choice: 0.70\% and 3.87\% against 0.11\% and 1.33\%. A random photograph is at 0.27\% and 2.81\%. On VGGFace2 the difference from a random photograph is +1.1 {[}\ensuremath{-}0.6, +3.0{]} points, so a cost of up to 3 points is compatible with the data.

The blend with an eDifFIQA weight of 0.6 avoids most of this cost. Its impersonation success is 2.5 and 2.9 points below that of the eDifFIQA choice. No increase in clean false rejection is detected (0.11\% and 1.07\%; on VGGFace2 the upper 95\% bound of the difference from the eDifFIQA choice is +0.91 points). The result also holds when the weight is selected on one dataset and tested on the other. The light blend keeps the full reduction in impersonation success (75.8\% and 71.3\%) and removes most of the extra false rejections, which fall to 0.21\% and 2.24\% (Table 5; Table G1, Appendix G).

\textbf{The light blend on new people.} On 350 further VGGFace2 identities, the light blend again keeps the full reduction. Impersonation succeeds on 72.0\% of the photographs it keeps, against 72.0\% for the most stable, 76.3\% for the eDifFIQA choice and 82.5\% for a random photograph. Clean false rejection falls from 1.81\% for the most stable photograph to 0.79\%, a difference of \ensuremath{-}1.02 {[}\ensuremath{-}1.68, \ensuremath{-}0.39{]} points. No difference from the eDifFIQA choice (0.81\%) is detected (\ensuremath{-}0.02 {[}\ensuremath{-}0.57, +0.67{]} points); a random photograph is at 2.19\%. Dodging success is 2.9\% for both, again with no difference detected (+0.03 {[}\ensuremath{-}1.10, +1.19{]} points). The weight of 0.6 lowers impersonation success by 2.8 {[}2.0, 3.6{]} points against the eDifFIQA choice (Table G5, Appendix G).

\begin{table*}[t]
\centering
\caption{\textbf{Table 5.} Choosing which photograph to keep, one configuration, LFW / VGGFace2 (158 and 150 identities, with 10 to 20 and 17 to 20 photographs each). Common-target protocol of Section 3.7: the kept photograph is the attack source and is attacked toward the same three random target identities (BIM, \ensuremath{\epsilon} = 2, victims A to F). The primary test, in which each photograph has a random target of its own, is in Appendix G. Thresholds at FMR 10\textsuperscript{\ensuremath{-}3} from the disjoint identity half. M is a recognizer other than the victim (mean over the thirty pairs). Weight: share of the eDifFIQA rank in the blend. Clean false rejection: the kept photograph against its leave-one-out identity center. Realized FMR: the kept photograph against every other identity center. Differences (vs random, vs eDifFIQA) are in percentage points and use unrounded rates; each one has a 95\% paired identity-bootstrap interval excluding zero, except FaceQAN against eDifFIQA on VGGFace2.}
\small\setlength{\tabcolsep}{4pt}%
\footnotesize
\setlength{\tabcolsep}{3pt}
\begin{tabularx}{\textwidth}{>{\hsize=1.097\hsize\raggedright\arraybackslash}X >{\hsize=1.174\hsize\raggedright\arraybackslash}X >{\hsize=0.722\hsize\raggedright\arraybackslash}X >{\hsize=0.962\hsize\raggedright\arraybackslash}X >{\hsize=1.094\hsize\raggedright\arraybackslash}X >{\hsize=0.951\hsize\raggedright\arraybackslash}X}
\toprule
Rule & Impersonation success (\%) & vs random & vs eDifFIQA & Clean false rejection (\%) & Realized FMR (10\textsuperscript{\ensuremath{-}3}) \\
\midrule
Random photograph & 85.2\,/\,82.5 & n/a & n/a & 0.27\,/\,2.81 & 1.10\,/\,0.90 \\
eDifFIQA & 79.6\,/\,75.3 & \ensuremath{-}5.7\,/\,\ensuremath{-}7.2 & n/a & 0.11\,/\,1.33 & 1.07\,/\,0.85 \\
FaceQAN on M & 77.5\,/\,74.5 & \ensuremath{-}7.7\,/\,\ensuremath{-}8.0 & \ensuremath{-}2.0\,/\,\ensuremath{-}0.8 & 0.21\,/\,2.38 & 1.11\,/\,0.89 \\
Input Jacobian on M & 75.9\,/\,72.5 & \ensuremath{-}9.3\,/\,\ensuremath{-}10.0 & \ensuremath{-}3.7\,/\,\ensuremath{-}2.8 & 0.51\,/\,2.89 & 1.08\,/\,0.85 \\
Noise stability on M & 75.7\,/\,71.4 & \ensuremath{-}9.5\,/\,\ensuremath{-}11.1 & \ensuremath{-}3.8\,/\,\ensuremath{-}3.9 & 0.70\,/\,3.87 & 1.10\,/\,0.82 \\
Blend (weight 0.6) & 77.1\,/\,72.4 & \ensuremath{-}8.1\,/\,\ensuremath{-}10.0 & \ensuremath{-}2.5\,/\,\ensuremath{-}2.9 & 0.11\,/\,1.07 & 1.10\,/\,0.92 \\
Light blend (weight 0.2) & 75.8\,/\,71.3 & \ensuremath{-}9.5\,/\,\ensuremath{-}11.2 & \ensuremath{-}3.8\,/\,\ensuremath{-}4.0 & 0.21\,/\,2.24 & 1.08\,/\,0.83 \\
\bottomrule
\end{tabularx}
\end{table*}

\textbf{Dodging.} The lead over a quality rule is specific to impersonation. Against dodging at \(\epsilon = 1\) the most stable photograph is rejected in 6.5\% and 6.6\% of cases, against 11.2\% and 9.7\% for a random photograph and 4.5\% and 2.2\% for the eDifFIQA choice; the 0.6 blend gives 4.1\% and 2.3\% (Table G1, Appendix G). At \(\epsilon = 2\) the most stable photograph is level with the learned quality rules (Appendix G). The genuine similarity mainly decides dodging success, and quality scores track it (Appendices F and H). Where dodging or clean false rejection matters, the results favor either blend over the most stable photograph.

\textbf{Number of candidate photographs.} The benefit grows with the choice. With two or three photographs per person, drawn at random, the most stable one lowers attack success against a random choice by 3 to 4 points, and with ten by 8 to 9 (Table G4, Appendix G). The eDifFIQA choice lowers it less at every number.

\textbf{Where the benefit ends.} The benefit depends on the budget. At \(\epsilon = 1\) the most stable photograph lowers success from 28.7\% and 25.9\% for a random photograph to 16.6\% and 13.8\%. At \(\epsilon = 4\) the attack succeeds on 97\% to 99\% of the kept photographs under every rule. The lead over a random photograph is then 1.7 and 1.9 points on average, nearly all of it from recognizer D (Table G2, Appendix G). The lead over the eDifFIQA choice also needs a strict threshold: at a false match rate of \(10^{-2}\) the two are level, while the most stable photograph still lowers success by 4.2 and 4.8 points against a random one (Appendix G).

The benefit also depends on how much the target resembles the person. Toward the identity most similar to the photograph, the most stable photograph lowers success by 7.6 {[}5.4, 9.8{]} and 6.0 {[}4.4, 7.7{]} points at \(\epsilon = 0.5\). At \(\epsilon = 1\) the attack succeeds on at least 97\% of the photographs under every rule, and the reduction is about one point (1.1 and 0.6); at \(\epsilon = 2\) it succeeds on at least 99.9\%. The white-box reduction at two gray levels in Table 5 therefore applies to an attacker who does not resemble the person. Appendix G gives the results at a stricter false match rate, with a fixed scorer and on galleries of about 4,000 identities.

\textbf{Stronger and transferred attacks.} The benefit also holds against an attacker who puts more effort into each photograph. This attacker first runs the ten-step attack of Table 5 and then Auto-PGD \cite{ref101} on every photograph and target pair that resisted it. Success is then 80.1\% and 75.8\% on the most stable photograph, against 88.5\% and 86.1\% on a random one, a reduction of 8.4 {[}7.2, 9.6{]} and 10.3 {[}9.0, 11.8{]} points (Table G2, Appendix G). The light blend does as well (80.2\% and 75.9\%).

The benefit also holds for a transferred attack, which needs no access to the victim (an exploratory test). The attack is made on a third recognizer, toward the identity nearest to the photograph there. At \(\epsilon = 2\) it succeeds on 42.1\% and 37.0\% of the most stable photographs, against 49.8\% and 45.8\% for a random photograph. At \(\epsilon = 8\), where it succeeds on 84.1\% and 81.6\% of random photographs, the most stable photograph still lowers success by 4.8 {[}3.6, 5.9{]} and 4.2 {[}2.8, 5.7{]} points. The light blend lowers success by 6.8 and 8.4 points at \(\epsilon = 2\) and by 3.8 and 4.0 at \(\epsilon = 8\) (Table G3, Appendix G).

\subsection{Measuring attack strength with fewer attacks}\label{45-measuring-attack-strength-with-fewer-attacks}

A robustness test can attack a random sample of a photograph set and estimate the mean gain over the whole set. Scoring the set once with a public recognizer makes this estimate more precise, through a regression of the sampled gains on the starting similarity and the score \cite{ref103} (Appendix I). With the score, 300 attacked photographs give the precision of 468 to 507 without it on the five photographic sets, that is, 36\% to 41\% fewer attacks at half a gray level; eDifFIQA saves less on all of them (Table I1). At two gray levels the saving is 34\% on LFW and 37\% on VGGFace2 (Appendix I). The fifty-step Auto-PGD attack gives the same saving as the ten-step attack on LFW and VGGFace2. The scoring pays off when the attacks, summed over the tested recognizers, take more than about 120 to 210 forward passes per photograph. The saving concerns the mean gain under white-box attack. For the share of photographs that an attack moves past a threshold it is smaller, about 11\% to 15\% fewer attacks (Table I1).

\section{Discussion}\label{5-discussion}

\subsection{What noise stability measures}\label{51-what-noise-stability-measures}

Noise stability measures how sensitive the embedding is around one photograph. This sensitivity predicts how far an attack moves the similarity on other conventionally trained recognizers. This fits earlier findings that separately trained models are sensitive to similar small pixel changes \cite{ref70, ref71, ref72}. Two recognizers that are most sensitive to similar pixel changes also rank the photographs similarly (Table D2, Appendix D).

\subsection{Implications for face image assessment}\label{52-implications-for-face-image-assessment}

Face image assessment can cover two properties of a photograph: its recognition utility, how reliably it supports genuine recognition, and its adversarial fragility, how far an attack moves it. The two can point to different photographs (Table 5), so both are worth measuring.

With access to embeddings but not gradients, noise stability is the estimator of choice on photographs of ordinary quality. With gradient access, the input-Jacobian norm is comparable: slightly stronger on the attacked recognizer itself and on the degraded photographs of XQLFW, and stronger on DigiFace-1M (Table 3). FaceQAN trails both estimators on LFW and VGGFace2 at a higher cost. Quality scores that a pipeline already computes remain useful as safeguards, and the strongest of them stop more dodging than noise stability when used to reject incoming photographs (Table H1).

Image degradation lowers the agreement and the forecast together (Appendix E), so a score from another recognizer is most useful on photographs of ordinary quality.

\subsection{Practical use and scope}\label{53-practical-use-and-scope}

The results lead to six pieces of advice for a pipeline that issues, publishes or checks face photographs. They rest on web-collected and synthetic faces; a pipeline with controlled document captures should first repeat the comparison on its own photographs.

\begin{enumerate}
\tightlist
\item
  \textbf{Score with a recognizer you control.} The forecast carries over, so an open-source model of another architecture family can serve. First compare its ranking of a sample of photographs with that of a recognizer known to work as a scorer, such as A to F. The scores of A to F agree at Spearman 0.67 to 0.90 with one another; those of the one weak standard scorer in this study agreed with A at only 0.22 and 0.35 (Appendix B).
\item
  \textbf{Keep the most stable capture when impersonation is the main risk.} With two to five captures this lowers white-box attack success by 3 to 6 points at two gray levels (Table G4, Appendix G). The white-box benefit is mainly against an attacker who does not resemble the person. Under white-box attack toward a target who resembles the person it is limited to budgets below one gray level, and little of it remains for any white-box target at four gray levels. Against transferred attacks, 4 to 5 points remain at eight gray levels (Section 4.4).
\item
  \textbf{With many captures, use a blend with a quality score.} With about twenty photographs per person, an eDifFIQA weight of 0.2 keeps the reduction under white-box attack and removes most of the extra false rejections (Section 4.4). If false rejections or dodging matter more, a weight of 0.6 lowers them further. With five or fewer, the weight of 0.2 returns the most stable photograph, so only the weight of 0.6 has an effect. The advantage of the 0.6 blend over the eDifFIQA choice grows with the number of captures: none with two, 0.5 points lower attack success with three, and 2.0 to 2.4 points with ten (Appendix G).
\item
  \textbf{Match the scorer to an adversarially trained recognizer.} The two such recognizers tested needed an adversarially trained scorer (Section 4.3).
\item
  \textbf{Average the enrolled references.} When attackers alter other people's images to match an enrolled reference, the protective choice is to average the embeddings of the enrollment photographs into one template (Appendix G). Advice 2 concerns the other side of the comparison, the photograph that an attacker may alter. Averaging several submitted captures that the attacker has altered is a different case, to which this advice does not apply.
\item
  \textbf{Combine photograph selection with a defense of the recognizer.} At \(\epsilon = 2\) the white-box attack still succeeds on 71\% to 76\% of the kept photographs (76\% to 80\% with the stronger attack).
\end{enumerate}

Since fragility differs between demographic groups (Section 4.3), attack success and false rejection after selection are best tracked per group. Rejecting incoming photographs with a low score, a form of selective prediction \cite{ref104}, reduces dodging as long as the attacker does not target this filter \cite{ref105, ref106} (Appendix H).

\textbf{Testing recognizers.} Developers and evaluators who compare recognizers can score a common photograph set once and attack a smaller sample of it on each recognizer (Section 4.5). The scoring uses no access to the tested recognizers and serves all of them. The approach pays off for white-box attacks with many steps or restarts and for comparisons of many recognizers; for a single short attack, attacking more photographs is cheaper.

\textbf{Misuse.} A fragility score can also tell an attacker which photograph of a person to alter. Anyone with a public recognizer can compute this ranking. The released tool contains no attack and is intended for operators who screen or choose their own photographs.

\textbf{Scope.} The attacks are digital, under \(L_\infty\) and \(L_2\) budgets, in 1:1 comparison with identity centers or single enrolled photographs. The forecast was tested on the aligned crop and on the photograph after JPEG compression, re-detection and re-alignment. Photograph selection was tested on the aligned crop, with recognizers A to F as victims.

The two main datasets hold 158 and 150 identities; CPLFW and CALFW, with targets among about 4,000 identities, serve as larger replications. All faces are web-collected or synthetic; controlled document captures, which vary less, were not tested. The recognizers are public releases with partly overlapping training data, which were not deduplicated against the celebrity test sets. Printed and worn attacks \cite{ref107}, translation-invariant transfer attacks \cite{ref108}, surveillance imagery, million-scale galleries and demographic groups labeled by people were not tested.

\section{Conclusions}\label{6-conclusions}

Adding faint noise to a face photograph and measuring how far its embedding moves shows how far an attack will move that photograph, even on another recognizer. On LFW and VGGFace2 this score, noise stability, outperforms nine published face image quality scores, including FaceQAN, and matches a gradient-based measure, for impersonation (median partial Spearman correlation \ensuremath{-}0.68) and for dodging (\ensuremath{-}0.69). It needs only embeddings from a recognizer other than the attacked one. The six main recognizers largely agree on which photographs are fragile.

The score also helps choose which photograph to issue or publish. At two gray levels, keeping a person's most stable photograph lowers white-box impersonation of random other people by about ten percentage points. The price is more false rejections than with a quality rule. A light blend of the two keeps the reduction and removes most of the extra false rejections; on 350 new people no difference in false rejections from the quality rule was detected. In robustness tests, the score reduces the number of white-box attacks needed to measure the mean attack gain at half a gray level by 36\% to 41\% on five photographic sets. These findings support including adversarial fragility among the properties assessed in face images. The open-source tool facefrag measures it with a user-supplied recognizer.

% The column that ends the body text usually breaks early because the references heading
% does not fit below it; under \flushbottom that slack becomes one tall blank band between
% two paragraphs. Let it sit at the column bottom instead.
\raggedbottom

\FloatBarrier
\appendix
\ifdefined\titleformat\titleformat{\section}{\normalfont\large\bfseries\raggedright}{Appendix \thesection.}{0.5em}{}\fi
\section{Implementation and reproducibility}\label{appendix-a-implementation-and-reproducibility}

Appendix A gives models, settings and the noise level (Sections 3.3 to 3.6). Appendix B tests the forecast under other attacks, controls, photographs and recognizers (Sections 4.1 and 4.3), Appendix C under quality controls and against other predictors (Section 4.2). Appendix D shows why the ranking is shared (Sections 4.1 and 5.1). Appendix E covers degraded photographs and demographic groups (Section 4.3), Appendix F attack success and query-based attacks (Sections 4.1 and 4.3), Appendix G photograph selection (Section 4.4), Appendix H the rejection of incoming photographs (Section 5.3) and Appendix I testing with fewer attacks (Section 4.5).

\textbf{Recognizers.} The main recognizers are the following. \textbf{A}: the ArcFace IR-SE-50 released with facexlib \cite{ref90}, whose training set is not documented with the release and which expects its color channels in the order blue, green, red (color channel order below). \textbf{B}: the iResNet-50 released with CR-FIQA, trained on CASIA-WebFace \cite{ref9}. \textbf{C}: MagFace iResNet-100, trained on MS1MV2 \cite{ref10}. \textbf{D}: FaceNet Inception-ResNet-V1 trained on VGGFace2 \cite{ref91}, fed 160 \ensuremath{\times} 160 bilinear upsamples. \textbf{E}: AdaFace IR-101 trained on WebFace12M \cite{ref22}. \textbf{F}: AdaFace Vision Transformer (ViT-Base) trained on WebFace4M \cite{ref22, ref92}.

The further standard recognizers are \textbf{G} ArcFace IR-101 trained on WebFace4M, \textbf{H} AdaFace IR-50 trained on MS1MV2 and \textbf{I} AdaFace IR-18 trained on CASIA-WebFace \cite{ref90, ref22}. The recent ones are an ArcFace iResNet-100 trained on Glint360K \cite{ref90, ref109}, an ArcFace iResNet-50 trained on WebFace600K, a subset of WebFace260M \cite{ref93}, and TransFace-B, a Vision Transformer trained on Glint360K \cite{ref94}. The robust recognizers are the RobFR IR-50 models trained on CASIA-WebFace with TRADES (\textbf{J}) and with PGD (\textbf{K}) \cite{ref77}.

\textbf{Settings of the FIQA methods.} CR-FIQA (the authors' small model, CR-FIQA(S), an iResNet-50 trained on CASIA-WebFace), MagFace (the feature norm of recognizer C), eDifFIQA (large) and CLIB-FIQA run with their authors' released code, released weights where the method has its own network, and the published preprocessing. SER-FIQ is implemented as thirty dropout passes on recognizer A. FROQ uses its official observer calibrated on the authors' calibration set and the AdaFace IR-101 recognizer it observes. OFIQ (version 1.2.1, unified quality score) is run on the original photographs because it performs its own detection and alignment; 28 of the 2,537 XQLFW images, all of them degraded, are not assessable and receive the lowest score. PFE is the negated harmonic mean of the per-dimension variance predicted by the authors' released model (64-layer SphereNet trained on MS-ArcFace), on the crop mapped to its 96 \ensuremath{\times} 112 alignment template.

\textbf{Primary comparisons.} In each of the six tests of the primary comparisons (Section 3.6), no resample of 2,000 falls on the null side, so the one-sided identity-bootstrap p is at the resolution of the resampling (p = 0.0005, Holm-adjusted p = 0.003). The selection test uses the random-target protocol of Appendix G; the paired intervals of the common-target protocol (Table 5) also exclude zero. The strongest FIQA method is the one with the correlation largest in magnitude on the full data.

\textbf{Range of the ladder.} For impersonation, 15\% to 62\% of eligible probes already succeed at the smallest budget and are interpolated between the clean image and \(\epsilon = 0.25\); for dodging that share is at most 2\% and the median budget is 1.2 to 2.7. Appendix B repeats the impersonation statistic without the probes that succeed at the smallest budget.

\textbf{Budget ladder.} A finer ladder confirms the interpolation. A seeded subset of 1,000 faces per dataset was attacked at fourteen budgets from 0.0625 to 8. The budget to success agrees with the coarse-ladder value at Spearman 0.9999 or higher on every victim (mean absolute difference 0.2\% to 0.8\% of the mean budget), because the attacked similarity grows almost linearly with the budget. The noise-stability forecast on these probes is \ensuremath{-}0.64 on both datasets under either ladder.

\textbf{Bootstrap resamples.} Intervals use 200 to 400 identity resamples for the fifths of starting similarity, the CPLFW and CALFW replications, the scorer fixed in advance, the learned predictors of Appendix C and some further analyses in the appendices, 2,000 for the tests of the primary comparisons and 1,000 elsewhere.

\textbf{Noise draws.} Few noise draws suffice. On VGGFace2, one noisy pass next to the clean pass already gives a cross-recognizer strength of \ensuremath{-}0.631 at 0.94 ms per image, above every FIQA method in Table 2, eight draws give \ensuremath{-}0.685 and thirty-two \ensuremath{-}0.696. The score is reproducible: with eight draws, two independent noise seeds rank the images at Spearman 0.97 on LFW and 0.98 on VGGFace2 (median over the six recognizers; lowest recognizer 0.95), and the forecasts of the two seeds differ by at most 0.003. With eight draws on VGGFace2, a further test with three seeds gives forecasts within 0.010 of one another.

\textbf{Noise level.} On recognizers A to F the noise level matters little on LFW and VGGFace2, as the first-order relation to the Jacobian norm predicts: with standard deviations of 1, 2, 4 and 8 gray levels the median cross-recognizer correlation is \ensuremath{-}0.694, \ensuremath{-}0.696, \ensuremath{-}0.681 and \ensuremath{-}0.670 on LFW, \ensuremath{-}0.682, \ensuremath{-}0.683, \ensuremath{-}0.685 and \ensuremath{-}0.667 on VGGFace2. On the degraded photographs of XQLFW the two higher levels forecast better (\ensuremath{-}0.32, \ensuremath{-}0.32, \ensuremath{-}0.40 and \ensuremath{-}0.41). The study uses the level of 4 for every recognizer.

\textbf{FaceQAN.} The ten starts are uniform within \ensuremath{\pm}0.255 gray levels and the five steps have the same size. The score is \(q = \big(\tfrac{1+\bar s}{2}\,\max(0, 1-\sigma_s)\,\cos(f(x), f(\bar x))\big)^5\), with \(\bar s\) and \(\sigma_s\) the mean and standard deviation of the recorded similarities and \(\bar x\) the horizontally flipped probe.

\textbf{Cost of the FIQA methods.} On the hardware of Section 4.1, CR-FIQA, MagFace, eDifFIQA and CLIB-FIQA together take 4.8 ms per image.

\textbf{Scores tied to a recognizer.} MagFace, CR-FIQA and SER-FIQ are read from recognizers C, B and A, and FROQ observes recognizer E; excluding that recognizer as victim changes their cross-recognizer values by at most 0.02 (MagFace \ensuremath{-}0.35 to \ensuremath{-}0.33 and FROQ \ensuremath{-}0.31 to \ensuremath{-}0.32 on LFW) and leaves all four below every perturbation estimator.

\textbf{Implementation checks.} Each FIQA implementation except PFE, which was not tested, reproduces its expected behavior on the standard EDC protocol (false non-match rate at a false match rate of \(10^{-3}\), partial area over 0 to 20\% discard of mated pairs). On VGGFace2 every FIQA method checked lies below random discard on all four recognizers tested (0.0437 to 0.0685 against 0.0625 to 0.0852), with CR-FIQA lowest; on LFW each of them lies below random discard for recognizers A, B and D, while recognizer C starts from a false non-match rate of 0.3\%, where all curves coincide.

\textbf{Color channel order.} The wrong channel order lowers accuracy without any error message, so the order of all fourteen recognizers was checked by verification error. The order used here is better for every recognizer on XQLFW, for thirteen on LFW and for eleven on VGGFace2; the exceptions differ by less than 0.07 points. The tool facefrag runs the same check on photographs of several people.

\section{Robustness across attacks and recognizers}\label{appendix-b-robustness-across-attacks-and-recognizers}

\subsection{Benchmark and paired differences}\label{b1-benchmark-and-paired-differences}

\textbf{Benchmark settings.} Tables 2 and B1 report seven settings:

\begin{itemize}
\tightlist
\item
  \textbf{Same}: scorer equals victim (perturbation estimators only), median over victims.
\item
  \textbf{Cross}: scorer differs from victim, the main setting of Section 3.6.
\item
  \textbf{+ image statistics}: cross with sharpness, yaw and pitch (signed angles) and brightness added to the controls.
\item
  \textbf{Within identity}: cross with ranks demeaned per identity.
\item
  \textbf{Dodging}: cross on the dodging drop given genuine similarity.
\item
  \textbf{Budget to success}: cross on the negated impersonation budget given starting similarity (not computed for PGD on \(M\)); a negative value means that more stable images need larger budgets.
\item
  \textbf{Transfer}: black-box MI-FGSM among all six recognizers on LFW and VGGFace2, impersonation at \(\epsilon = 2\) and dodging at \(\epsilon = 8\), with the estimator the rank average over the four recognizers that are neither surrogate nor victim (median over thirty pairs; single-recognizer values are given in Table 4).
\end{itemize}

\begin{table*}[!htbp]
\centering
\caption{\textbf{Table B1.} Benchmark columns not shown in Table 2, LFW / VGGFace2. Same: scorer equals victim, white-box attack. Transfer: MI-FGSM, impersonation at \ensuremath{\epsilon} = 2 and dodging at \ensuremath{\epsilon} = 8, with the estimator averaged over the four recognizers that are neither surrogate nor victim, at four times the cost in Table 2. n/a: scores that do not depend on the scorer, and PGD on M. Bold: best per column and dataset.}
\small\setlength{\tabcolsep}{4pt}%
\footnotesize
\setlength{\tabcolsep}{3pt}
\begin{tabularx}{\textwidth}{>{\hsize=1.033\hsize\raggedright\arraybackslash}X >{\hsize=0.945\hsize\raggedright\arraybackslash}X >{\hsize=0.989\hsize\raggedright\arraybackslash}X >{\hsize=1.033\hsize\raggedright\arraybackslash}X}
\toprule
Estimator & Same & Transfer: imp. & Transfer: dodge \\
\midrule
Noise stability & \ensuremath{-}0.78\,/\,\ensuremath{-}0.81 & \ensuremath{-}0.56\,/\,\ensuremath{-}0.56 & \textbf{\ensuremath{-}0.71}\,/\,\textbf{\ensuremath{-}0.72} \\
Input Jacobian & \textbf{\ensuremath{-}0.79}\,/\,\textbf{\ensuremath{-}0.82} & \ensuremath{-}0.55\,/\,\ensuremath{-}0.57 & \ensuremath{-}0.70\,/\,\textbf{\ensuremath{-}0.72} \\
PGD on M & n/a & \textbf{\ensuremath{-}0.58}\,/\,\textbf{\ensuremath{-}0.58} & \ensuremath{-}0.66\,/\,\ensuremath{-}0.69 \\
FGSM stability & \ensuremath{-}0.73\,/\,\ensuremath{-}0.78 & \ensuremath{-}0.50\,/\,\ensuremath{-}0.52 & \ensuremath{-}0.63\,/\,\ensuremath{-}0.67 \\
FaceQAN & \ensuremath{-}0.70\,/\,\ensuremath{-}0.71 & \ensuremath{-}0.39\,/\,\ensuremath{-}0.40 & \ensuremath{-}0.51\,/\,\ensuremath{-}0.53 \\
OFIQ & n/a & \ensuremath{-}0.14\,/\,\ensuremath{-}0.18 & \ensuremath{-}0.13\,/\,\ensuremath{-}0.21 \\
PFE & n/a & \ensuremath{-}0.12\,/\,\ensuremath{-}0.14 & \ensuremath{-}0.10\,/\,\ensuremath{-}0.12 \\
eDifFIQA & n/a & \ensuremath{-}0.15\,/\,\ensuremath{-}0.19 & \ensuremath{-}0.13\,/\,\ensuremath{-}0.23 \\
CLIB-FIQA & n/a & \ensuremath{-}0.11\,/\,\ensuremath{-}0.18 & \ensuremath{-}0.09\,/\,\ensuremath{-}0.20 \\
MagFace & n/a & \ensuremath{-}0.12\,/\,\ensuremath{-}0.14 & \ensuremath{-}0.09\,/\,\ensuremath{-}0.15 \\
Sharpness & n/a & \ensuremath{-}0.26\,/\,\ensuremath{-}0.23 & \ensuremath{-}0.37\,/\,\ensuremath{-}0.32 \\
FROQ & n/a & \ensuremath{-}0.12\,/\,\ensuremath{-}0.13 & \ensuremath{-}0.11\,/\,\ensuremath{-}0.15 \\
CR-FIQA & n/a & +0.05\,/\,+0.01 & +0.16\,/\,+0.13 \\
SER-FIQ & n/a & +0.10\,/\,+0.11 & +0.19\,/\,+0.16 \\
\bottomrule
\end{tabularx}
\end{table*}

On the cross-recognizer axis of Table 2, the Jacobian leads PGD (\ensuremath{-}0.034 {[}\ensuremath{-}0.048, \ensuremath{-}0.015{]} and \ensuremath{-}0.041 {[}\ensuremath{-}0.061, \ensuremath{-}0.013{]}). PGD leads FaceQAN (\ensuremath{-}0.048 {[}\ensuremath{-}0.071, \ensuremath{-}0.022{]} and \ensuremath{-}0.051 {[}\ensuremath{-}0.090, \ensuremath{-}0.018{]}). FaceQAN leads the strongest FIQA method by 0.20 and 0.13.

\textbf{Paired differences.} Table B2 gives the paired comparisons behind the order of the leading estimators in Section 4.1. For dodging, noise stability minus FaceQAN is \ensuremath{-}0.117 {[}\ensuremath{-}0.139, \ensuremath{-}0.095{]} on LFW and \ensuremath{-}0.148 {[}\ensuremath{-}0.173, \ensuremath{-}0.114{]} on VGGFace2, and noise stability minus the strongest FIQA method is \ensuremath{-}0.387 {[}\ensuremath{-}0.437, \ensuremath{-}0.336{]} (CLIB-FIQA) and \ensuremath{-}0.313 {[}\ensuremath{-}0.364, \ensuremath{-}0.252{]} (eDifFIQA). For dodging on the degraded photographs of XQLFW, noise stability is level with FaceQAN (difference +0.009 {[}\ensuremath{-}0.017, +0.043{]}) and ahead of the strongest FIQA method, OFIQ, by 0.082 {[}0.033, 0.124{]}. On the same recognizer, noise stability and the Jacobian rank probes alike (Spearman 0.85 to 0.95 on LFW and VGGFace2).

\begin{table}[tbp]
\centering
\caption{\textbf{Table B2.} Paired differences on the cross-recognizer axis of Table 2 (impersonation gain at \ensuremath{\epsilon} = 0.5): the median partial Spearman correlation of noise stability minus that of the other estimator, with 95\% identity-bootstrap intervals (1,000 resamples). Negative values favor noise stability. The strongest FIQA method is OFIQ on LFW and eDifFIQA on VGGFace2.}
\small\setlength{\tabcolsep}{4pt}%
\footnotesize
\setlength{\tabcolsep}{3pt}
\begin{tabularx}{\linewidth}{>{\hsize=1.098\hsize\raggedright\arraybackslash}X >{\hsize=0.951\hsize\raggedright\arraybackslash}X >{\hsize=0.951\hsize\raggedright\arraybackslash}X}
\toprule
Noise stability compared with & LFW & VGGFace2 \\
\midrule
Input Jacobian & \ensuremath{-}0.001\newline{\scriptsize {[}\ensuremath{-}0.014, +0.013{]}} & \ensuremath{-}0.031\newline{\scriptsize {[}\ensuremath{-}0.039, \ensuremath{-}0.008{]}} \\
PGD on M & \ensuremath{-}0.035\newline{\scriptsize {[}\ensuremath{-}0.049, \ensuremath{-}0.012{]}} & \ensuremath{-}0.072\newline{\scriptsize {[}\ensuremath{-}0.088, \ensuremath{-}0.032{]}} \\
FaceQAN & \ensuremath{-}0.082\newline{\scriptsize {[}\ensuremath{-}0.100, \ensuremath{-}0.056{]}} & \ensuremath{-}0.123\newline{\scriptsize {[}\ensuremath{-}0.142, \ensuremath{-}0.083{]}} \\
Strongest FIQA method & \ensuremath{-}0.284\newline{\scriptsize {[}\ensuremath{-}0.324, \ensuremath{-}0.240{]}} & \ensuremath{-}0.249\newline{\scriptsize {[}\ensuremath{-}0.302, \ensuremath{-}0.195{]}} \\
\bottomrule
\end{tabularx}
\end{table}

\subsection{Attacks and budgets}\label{b2-attacks-and-budgets}

\textbf{Attack variations.} Table B3 repeats the forecast under variations of the attack and of the outcome. In its white-box rows, outside the saturated budget of 4 for impersonation, noise stability stays between \ensuremath{-}0.60 and \ensuremath{-}0.72 for impersonation and between \ensuremath{-}0.69 and \ensuremath{-}0.72 for dodging.

Auto-PGD \cite{ref101} uses a random start, momentum, an adaptive step size and fifty steps. The \(L_2\) attack takes ten normalized-gradient steps of a quarter of the budget each. The random target is one other identity per probe, shared by all six recognizers, and starts far from the probe (mean similarity 0.02 and 0.01).

\begin{table*}[!htbp]
\centering
\caption{\textbf{Table B3.} Robustness of noise stability, the input Jacobian and FaceQAN, LFW / VGGFace2: cross-recognizer median partial Spearman correlation given the starting position (more negative is stronger) under variations of the attack. Budgets in gray levels on the 0 to 255 scale; \(L_2\) budgets of 15 and 60 change noise stability by at most 0.02; budget to success is the interpolated budget at which the attack first succeeds (Section 3.4). The row ``Without recognizer D'' excludes the only recognizer trained on VGGFace2, both as scorer and as victim. The transfer rows average the ranks of the recognizers that are neither surrogate nor victim: four, or two in the rows for A to D. In every row, the FIQA methods and sharpness stay at \ensuremath{-}0.49 or weaker for impersonation and \ensuremath{-}0.44 or weaker for dodging.}
\small\setlength{\tabcolsep}{4pt}%
\footnotesize
\setlength{\tabcolsep}{3pt}
\begin{tabularx}{\textwidth}{>{\hsize=1.589\hsize\raggedright\arraybackslash}X >{\hsize=0.839\hsize\raggedright\arraybackslash}X >{\hsize=0.804\hsize\raggedright\arraybackslash}X >{\hsize=0.768\hsize\raggedright\arraybackslash}X}
\toprule
Setting & Noise stability & Input Jacobian & FaceQAN \\
\midrule
\emph{Impersonation gain} & & & \\
Benchmark attack, \(\epsilon = 0.5\) (Table 2) & \ensuremath{-}0.68\,/\,\ensuremath{-}0.68 & \ensuremath{-}0.68\,/\,\ensuremath{-}0.65 & \ensuremath{-}0.60\,/\,\ensuremath{-}0.56 \\
Budget \(\epsilon = 0.25\) & \ensuremath{-}0.69\,/\,\ensuremath{-}0.68 & \ensuremath{-}0.69\,/\,\ensuremath{-}0.66 & \ensuremath{-}0.60\,/\,\ensuremath{-}0.56 \\
Budget \(\epsilon = 1\) & \ensuremath{-}0.66\,/\,\ensuremath{-}0.68 & \ensuremath{-}0.66\,/\,\ensuremath{-}0.65 & \ensuremath{-}0.59\,/\,\ensuremath{-}0.56 \\
Budget \(\epsilon = 2\) & \ensuremath{-}0.60\,/\,\ensuremath{-}0.61 & \ensuremath{-}0.60\,/\,\ensuremath{-}0.60 & \ensuremath{-}0.52\,/\,\ensuremath{-}0.53 \\
Budget \(\epsilon = 4\) & \ensuremath{-}0.36\,/\,\ensuremath{-}0.36 & \ensuremath{-}0.36\,/\,\ensuremath{-}0.36 & \ensuremath{-}0.28\,/\,\ensuremath{-}0.25 \\
Auto-PGD, \(\epsilon = 0.5\) & \ensuremath{-}0.68\,/\,\ensuremath{-}0.69 & \ensuremath{-}0.68\,/\,\ensuremath{-}0.66 & \ensuremath{-}0.60\,/\,\ensuremath{-}0.57 \\
\(L_2\) attack, budget 30 & \ensuremath{-}0.71\,/\,\ensuremath{-}0.72 & \ensuremath{-}0.72\,/\,\ensuremath{-}0.72 & \ensuremath{-}0.62\,/\,\ensuremath{-}0.62 \\
Random target, \(\epsilon = 0.5\) & \ensuremath{-}0.68\,/\,\ensuremath{-}0.68 & \ensuremath{-}0.67\,/\,\ensuremath{-}0.67 & \ensuremath{-}0.60\,/\,\ensuremath{-}0.57 \\
Random target, \(\epsilon = 2\) & \ensuremath{-}0.64\,/\,\ensuremath{-}0.67 & \ensuremath{-}0.63\,/\,\ensuremath{-}0.64 & \ensuremath{-}0.54\,/\,\ensuremath{-}0.55 \\
Budget to success & \ensuremath{-}0.63\,/\,\ensuremath{-}0.63 & \ensuremath{-}0.64\,/\,\ensuremath{-}0.61 & \ensuremath{-}0.57\,/\,\ensuremath{-}0.51 \\
Without recognizer D & \ensuremath{-}0.69\,/\,\ensuremath{-}0.70 & \ensuremath{-}0.70\,/\,\ensuremath{-}0.69 & \ensuremath{-}0.63\,/\,\ensuremath{-}0.62 \\
\emph{Dodging drop} & & & \\
Benchmark attack, \(\epsilon = 0.5\) (Table 2) & \ensuremath{-}0.69\,/\,\ensuremath{-}0.69 & \ensuremath{-}0.68\,/\,\ensuremath{-}0.65 & \ensuremath{-}0.57\,/\,\ensuremath{-}0.55 \\
Budget \(\epsilon = 1\) & \ensuremath{-}0.70\,/\,\ensuremath{-}0.70 & \ensuremath{-}0.69\,/\,\ensuremath{-}0.66 & \ensuremath{-}0.58\,/\,\ensuremath{-}0.56 \\
Budget \(\epsilon = 2\) & \ensuremath{-}0.71\,/\,\ensuremath{-}0.71 & \ensuremath{-}0.69\,/\,\ensuremath{-}0.67 & \ensuremath{-}0.59\,/\,\ensuremath{-}0.57 \\
Budget \(\epsilon = 4\) & \ensuremath{-}0.70\,/\,\ensuremath{-}0.70 & \ensuremath{-}0.68\,/\,\ensuremath{-}0.66 & \ensuremath{-}0.57\,/\,\ensuremath{-}0.55 \\
Auto-PGD, \(\epsilon = 0.5\) & \ensuremath{-}0.69\,/\,\ensuremath{-}0.69 & \ensuremath{-}0.68\,/\,\ensuremath{-}0.65 & \ensuremath{-}0.58\,/\,\ensuremath{-}0.54 \\
\(L_2\) attack, budget 30 & \ensuremath{-}0.69\,/\,\ensuremath{-}0.72 & \ensuremath{-}0.69\,/\,\ensuremath{-}0.71 & \ensuremath{-}0.58\,/\,\ensuremath{-}0.57 \\
Budget to success & \ensuremath{-}0.70\,/\,\ensuremath{-}0.70 & \ensuremath{-}0.68\,/\,\ensuremath{-}0.67 & \ensuremath{-}0.58\,/\,\ensuremath{-}0.58 \\
\emph{Black-box transfer} & & & \\
MI-FGSM, impersonation \(\epsilon = 2\) (Table B1) & \ensuremath{-}0.56\,/\,\ensuremath{-}0.56 & \ensuremath{-}0.55\,/\,\ensuremath{-}0.57 & \ensuremath{-}0.39\,/\,\ensuremath{-}0.40 \\
DI-MI-FGSM, impersonation \(\epsilon = 2\) & \ensuremath{-}0.56\,/\,\ensuremath{-}0.56 & \ensuremath{-}0.56\,/\,\ensuremath{-}0.57 & \ensuremath{-}0.40\,/\,\ensuremath{-}0.40 \\
MI-FGSM, impersonation \(\epsilon = 4\), A to D & \ensuremath{-}0.47\,/\,\ensuremath{-}0.49 & \ensuremath{-}0.43\,/\,\ensuremath{-}0.48 & \ensuremath{-}0.25\,/\,\ensuremath{-}0.30 \\
MI-FGSM, impersonation \(\epsilon = 8\) & \ensuremath{-}0.34\,/\,\ensuremath{-}0.34 & \ensuremath{-}0.33\,/\,\ensuremath{-}0.34 & \ensuremath{-}0.20\,/\,\ensuremath{-}0.22 \\
MI-FGSM, dodging \(\epsilon = 2\) & \ensuremath{-}0.73\,/\,\ensuremath{-}0.76 & \ensuremath{-}0.73\,/\,\ensuremath{-}0.76 & \ensuremath{-}0.52\,/\,\ensuremath{-}0.56 \\
MI-FGSM, dodging \(\epsilon = 4\), A to D & \ensuremath{-}0.72\,/\,\ensuremath{-}0.75 & \ensuremath{-}0.69\,/\,\ensuremath{-}0.72 & \ensuremath{-}0.44\,/\,\ensuremath{-}0.47 \\
MI-FGSM, dodging \(\epsilon = 8\) (Table B1) & \ensuremath{-}0.71\,/\,\ensuremath{-}0.72 & \ensuremath{-}0.70\,/\,\ensuremath{-}0.72 & \ensuremath{-}0.51\,/\,\ensuremath{-}0.53 \\
DI-MI-FGSM, dodging \(\epsilon = 8\) & \ensuremath{-}0.71\,/\,\ensuremath{-}0.73 & \ensuremath{-}0.70\,/\,\ensuremath{-}0.72 & \ensuremath{-}0.52\,/\,\ensuremath{-}0.55 \\
\bottomrule
\end{tabularx}
\end{table*}

\textbf{Saturation.} Impersonation saturates as the budget grows. At \(\epsilon = 0.5\) the realized gain is 13\% to 26\% of the remaining headroom. Toward the nearest identity, the attack succeeds on at least 99.8\% of the probes of recognizers A to D from \(\epsilon = 2\). At larger budgets, more probes end near the highest similarity reached on that recognizer (within 0.02 of its 99th percentile): 4\% to 37\% at \(\epsilon = 4\) and 15\% to 59\% at \(\epsilon = 8\). The gain then mainly measures the distance to that ceiling. Noise stability and the Jacobian fall to \ensuremath{-}0.36 at \(\epsilon = 4\), still ahead of the other estimators tested. At \(\epsilon = 8\) every estimator lies between \ensuremath{-}0.09 and +0.14. The coarse steps of the attack also contribute: at \(\epsilon = 8\) up to 33\% of the photographs (recognizer D on LFW) end less similar to the target than at \(\epsilon = 4\).

The budget to success (Table B3) measures fragility across budgets without this ceiling; without the probes that succeed at the smallest budget, noise stability still reaches \ensuremath{-}0.60 and \ensuremath{-}0.57. The forecast of the dodging drop holds up better at large budgets: noise stability stays at \ensuremath{-}0.70 at \(\epsilon = 4\), where the attack already dodges 93\% to 100\% of clean-accepted probes, and is still \ensuremath{-}0.57 at \(\epsilon = 8\).

\textbf{Stronger transfer attack.} DI-MI-FGSM takes every gradient on a randomly resized and padded copy of the probe \cite{ref102}. It moves the victims' similarities about 10\% further than MI-FGSM and leaves the forecast unchanged (Table B3).

\textbf{Rounding to 8 bits.} Rounding the attacked crop to integers, as saving it as an 8-bit image does, keeps the mean gain and drop within 1.5\% at budgets 1, 2 and 4. Table 4 gives the impersonation forecast at \(\epsilon = 1\); for dodging the forecast is \ensuremath{-}0.69 to \ensuremath{-}0.71 at \(\epsilon = 1\) to 4. At \(\epsilon = 0.5\), rounding keeps 97\% to 98\% of the effect, and the forecast is \ensuremath{-}0.68 on both datasets.

\textbf{Attack on the photograph.} The attacker perturbs the 250 \ensuremath{\times} 250 photograph (LFW: the original image; VGGFace2: the square of side 2.2 times the face box, resized to 250 \ensuremath{\times} 250) under an \(L_\infty\) budget of 1, 2, 4 or 8 gray levels with ten BIM steps of \(\epsilon/5\), through a bilinear warp that reproduces the five-point alignment of the clean photograph (mean absolute difference 0.26 gray levels from the standard alignment). The attacked photograph is rounded to 8 bits, saved as JPEG at quality 90 or 75, decoded, re-detected with the benchmark's detector, re-aligned and embedded; the target is the benchmark target. A probe is eligible when its clean photograph, through the same pipeline, is below the victim's threshold (85\% to 89\% of probes), and the starting similarity in the partial correlation is that of the clean photograph through the pipeline. The pipeline reproduces the benchmark crops (median absolute pixel difference 0.00 on LFW; median cosine 0.99 for recognizer A on VGGFace2).

The attack is weaker on the photograph than on the crop (mean gain at \(\epsilon = 1\) of 0.13 to 0.23 against 0.20 to 0.32). At JPEG quality 90 most eligible probes are first accepted at 1 gray level, so the outcome is the gain at a fixed budget. Noise stability forecasts it at \ensuremath{-}0.69 on both datasets at \(\epsilon = 1\) and at \ensuremath{-}0.65 and \ensuremath{-}0.66 at \(\epsilon = 2\). The strongest of the four FIQA scores tested (eDifFIQA, CLIB-FIQA, MagFace and CR-FIQA), computed on the clean images, reaches \ensuremath{-}0.35 and \ensuremath{-}0.39 at \(\epsilon = 1\) and \ensuremath{-}0.31 and \ensuremath{-}0.36 at \(\epsilon = 2\). At \(\epsilon = 8\) the gain nears its ceiling, as on the crop. At JPEG quality 75 the forecast is \ensuremath{-}0.65 and \ensuremath{-}0.67, and no attacked face was lost to re-detection.

\subsection{Controls, pose, enrollment and synthetic people}\label{b3-controls-pose-enrollment-and-synthetic-people}

\textbf{Position control and image statistics.} The position adjustment is linear in ranks. Without that assumption, within deciles of the starting similarity, the mean within-stratum Spearman is \ensuremath{-}0.683 and \ensuremath{-}0.685 for noise stability, against pooled values of \ensuremath{-}0.681 and \ensuremath{-}0.685. Three image statistics could make a probe look both stable and hard to move: the share of clipped pixels (at 0 or 255), the RMS contrast and the share of spectral energy at high spatial frequencies. Adding them to the quality controls changes the forecast by at most 0.01. On DigiFace-1M, where lighting varies more, contrast alone reaches \ensuremath{-}0.20 to \ensuremath{-}0.39 and brightness \ensuremath{-}0.50. There noise stability has \ensuremath{-}0.64 with the quality controls, which include brightness, and \ensuremath{-}0.62 to \ensuremath{-}0.64 when contrast is added (ranges over five crops of the same images, 3,870 probes).

\textbf{Pose.} The 4,000 CPLFW probes were split into thirds of absolute yaw (means of 10, 39 and 64 degrees). Within the thirds, noise stability on another recognizer forecasts the impersonation gain at \ensuremath{-}0.66, \ensuremath{-}0.66 and \ensuremath{-}0.61 (identity-bootstrap intervals {[}\ensuremath{-}0.68, \ensuremath{-}0.63{]}, {[}\ensuremath{-}0.68, \ensuremath{-}0.63{]} and {[}\ensuremath{-}0.63, \ensuremath{-}0.57{]}); the difference between the outer thirds is 0.05 ({[}0.02, 0.09{]}). eDifFIQA gives \ensuremath{-}0.32, \ensuremath{-}0.41 and \ensuremath{-}0.39.

\textbf{Preprocessing of the scorer.} The LFW photographs were cut again for the scorer with another detector, MTCNN \cite{ref110}, as a square around the face box and without landmark alignment; the victims keep the benchmark crops. Over the thirty ordered pairs the forecast is then \ensuremath{-}0.62 in the median ({[}\ensuremath{-}0.65, \ensuremath{-}0.59{]}), against \ensuremath{-}0.68 with the benchmark crops.

\textbf{Single-photograph enrollment.} Each identity is enrolled with its first photograph and every other photograph is a probe (2,379 probes of 158 identities on LFW, 2,830 of 150 on VGGFace2); the FMR \(10^{-3}\) threshold is set on all probe versus other-identity photograph scores, and the impersonation target is the nearest other enrolled photograph. With the budgets of Section 3.4 on recognizers A to F, noise stability on another recognizer forecasts the gain at \(\epsilon = 0.5\) at \ensuremath{-}0.682 and \ensuremath{-}0.695 (center enrollment: \ensuremath{-}0.681 and \ensuremath{-}0.685) and the budget to success at \ensuremath{-}0.640 and \ensuremath{-}0.642 over the probes the victim rejects when clean. Impersonation of a single photograph is slightly easier than of an identity center. At \(\epsilon = 0.5\), counting all probes including those accepted when clean, 95\% to 99\% end past the threshold on recognizers A, B, C, E and F, against 90\% to 98\% with centers. On D the shares are 56\% and 67\%, against 50\% and 64\% with centers.

\textbf{Individual synthetic identities.} Among the synthetic people, every one of the 420 with six or more probes has a larger gain on the least stable photograph than on the most stable one, 1.63 times as large in the median (scorer A, mean gain over victims B to F). Lighting is part of the reason, since darker images are easier to attack; noise stability keeps its forecast with brightness and contrast controlled (position control above).

\subsection{Choice of recognizers}\label{b4-choice-of-recognizers}

The identity bootstrap keeps the set of recognizers fixed; leaving out any one of the six main recognizers keeps the cross median of noise stability between \ensuremath{-}0.65 and \ensuremath{-}0.69 on LFW and between \ensuremath{-}0.64 and \ensuremath{-}0.70 on VGGFace2. Coding yaw and pitch as absolute rather than signed angles changes every controlled value by at most 0.03.

\textbf{Recent recognizers.} Beyond the impersonation forecast of Section 4.3, noise stability on recognizers A to F forecasts the budget to success on the three recent recognizers at \ensuremath{-}0.58 and \ensuremath{-}0.57 (medians over eighteen pairs). In the other direction, noise stability on the two recent ResNets forecasts recognizers A to F at \ensuremath{-}0.53 to \ensuremath{-}0.77 over their twelve pairs.

\textbf{TransFace.} Attacks on TransFace are forecast like attacks on the others: every other recognizer forecasts them at \ensuremath{-}0.52 to \ensuremath{-}0.67. As a scorer for A to F, TransFace depends on the noise level: it reaches \ensuremath{-}0.18 and \ensuremath{-}0.29 at the level of 4, \ensuremath{-}0.52 and \ensuremath{-}0.29 at 0.5, and \ensuremath{-}0.45 and \ensuremath{-}0.54 at 16. The best single level thus differs between datasets. Its input-Jacobian norm, which uses no noise, reaches \ensuremath{-}0.52 and \ensuremath{-}0.29, so the noise level explains only part of the weakness. The scores of TransFace also agree little with those of recognizer A (Spearman 0.22 on LFW and 0.35 on VGGFace2, against 0.67 to 0.90 among A to F). Summing the image ranks at levels 0.5 and 16, a pair chosen on LFW and VGGFace2, strengthens the forecast on CPLFW from \ensuremath{-}0.30 to \ensuremath{-}0.54 (difference \ensuremath{-}0.24 {[}\ensuremath{-}0.26, \ensuremath{-}0.22{]}) and, also on CPLFW, the forecast of attacks on TransFace itself from \ensuremath{-}0.35 to \ensuremath{-}0.61. For A to F, two levels give the same CPLFW median as one (\ensuremath{-}0.64). In verification, the input format used here is within 0.5 percentage points of the best of eleven variants on every dataset.

\textbf{Adversarially trained recognizers.} The robust recognizers J and K, run with recognizers A to I on the LFW and VGGFace2 probes, mark the boundary of the shared ranking (Table B4). Noise stability forecasts their attack gain on the same recognizer and between the two; from a standard recognizer to a robust one the forecast is weak, also for the budget to success. On robust victims the learned FIQA scores lie between \ensuremath{-}0.13 and +0.19. The input-Jacobian norm of a standard recognizer forecasts the gain on robust victims at \ensuremath{-}0.22 and \ensuremath{-}0.08 (\ensuremath{\epsilon} = 0.5). In the budget to success, a probe not impersonated by \ensuremath{\epsilon} = 8 takes the censoring value 16; any value above 8 gives the same ranks. The censoring value applies to 3.3\% and 6.8\% of the eligible probes on J, 42.6\% and 61.5\% on K, and none on A to I. Attacks move the two robust recognizers little: the mean gain at \(\epsilon = 0.5\) is 0.006 to 0.008, against 0.10 to 0.18 for recognizers A to I.

\begin{table}[tbp]
\centering
\caption{\textbf{Table B4.} Adversarially trained recognizers J (RobFR IR-50, TRADES) and K (PGD), LFW / VGGFace2. Median over ordered recognizer pairs of the partial Spearman correlation of noise stability on the scorer with the impersonation gain on the victim given starting similarity; Std: the nine standard recognizers A to I (the three recent ones are not included); J \ensuremath{\leftrightarrow} K: between the two robust recognizers; budget: the negated budget at which impersonation succeeds, interpolated on budgets of 0, 0.5, 1, 2, 4 and 8 (censoring value: see the text). Pairs: 72 among A to I and 18 in each direction between them and J or K. At \ensuremath{\epsilon} = 8 the gain among standard recognizers saturates; the value differs slightly from Table 4, which covers A to F.}
\small\setlength{\tabcolsep}{4pt}%
\footnotesize
\setlength{\tabcolsep}{3pt}
\begin{tabularx}{\linewidth}{>{\hsize=1.035\hsize\raggedright\arraybackslash}X >{\hsize=0.988\hsize\raggedright\arraybackslash}X >{\hsize=0.988\hsize\raggedright\arraybackslash}X >{\hsize=0.988\hsize\raggedright\arraybackslash}X}
\toprule
Scorer \ensuremath{\rightarrow} victim & \ensuremath{\epsilon} = 0.5 & \ensuremath{\epsilon} = 8 & Budget \\
\midrule
Std \ensuremath{\rightarrow} std & \ensuremath{-}0.68\,/\,\ensuremath{-}0.68 & \ensuremath{-}0.02\,/\,\ensuremath{-}0.07 & \ensuremath{-}0.63\,/\,\ensuremath{-}0.63 \\
Std \ensuremath{\rightarrow} robust & \ensuremath{-}0.20\,/\,\ensuremath{-}0.10 & \ensuremath{-}0.18\,/\,\ensuremath{-}0.07 & \ensuremath{-}0.19\,/\,\ensuremath{-}0.14 \\
Robust \ensuremath{\rightarrow} std & \ensuremath{-}0.35\,/\,\ensuremath{-}0.24 & \ensuremath{-}0.11\,/\,\ensuremath{-}0.14 & \ensuremath{-}0.31\,/\,\ensuremath{-}0.23 \\
J \ensuremath{\leftrightarrow} K & \ensuremath{-}0.45\,/\,\ensuremath{-}0.46 & \ensuremath{-}0.45\,/\,\ensuremath{-}0.48 & \ensuremath{-}0.37\,/\,\ensuremath{-}0.32 \\
Same robust & \ensuremath{-}0.66\,/\,\ensuremath{-}0.70 & \ensuremath{-}0.61\,/\,\ensuremath{-}0.65 & \ensuremath{-}0.49\,/\,\ensuremath{-}0.40 \\
\bottomrule
\end{tabularx}
\end{table}

At the operating threshold the robust recognizers accept fewer genuine pairs: J 87.5\% and 92.4\%, K 60.5\% and 71.3\%, against 96.9\% to 99.9\% for A to I.

\textbf{Adversarially trained recognizers on CPLFW.} On CPLFW, noise stability forecasts the gain between J and K at \ensuremath{-}0.340 {[}\ensuremath{-}0.364, \ensuremath{-}0.312{]}, and from standard recognizers at \ensuremath{-}0.04. Pose and black areas in the crops weaken it. The forecast is \ensuremath{-}0.419 for yaw below 30 degrees and \ensuremath{-}0.065 for 60 degrees or more. Many CPLFW photographs are distributed rotated in a black square, the aligned crop keeps part of the black, and noise on a black pixel can only brighten it. When noise and attack both leave the black areas unchanged, the forecast is \ensuremath{-}0.501 on all CPLFW probes.

\section{Quality controls and additional predictors}\label{appendix-c-quality-controls-and-additional-predictors}

\textbf{Quality set for dodging.} Fitted to the dodging drop, the quality set of Section 4.2 reaches \ensuremath{-}0.45 on both datasets, and noise stability on another recognizer keeps \ensuremath{-}0.59 and \ensuremath{-}0.62 beyond it.

\textbf{Nonlinear quality model.} This analysis tests whether noise stability adds to a nonlinear combination of quality scores. It uses a gradient-boosted model on the starting position, the quality set of Section 4.2, detector confidence, yaw, pitch and brightness. Its settings are fixed: histogram gradient boosting, 300 iterations, learning rate 0.05, 15 leaves, at least 20 samples per leaf, L2 penalty 1. It is fitted to the victim over five identity-grouped folds and scored out of fold with the starting position partialled out. It reaches \ensuremath{-}0.50 and \ensuremath{-}0.51. Adding noise stability on another recognizer strengthens it by 0.20 and 0.22 (identity-bootstrap intervals {[}0.177, 0.228{]} and {[}0.190, 0.247{]}) on every one of the thirty recognizer pairs, and by 0.22 and 0.24 for dodging. With PFE, which has its own network, and FaceQAN computed on the scoring recognizer added, the model reaches \ensuremath{-}0.63 and \ensuremath{-}0.66. Noise stability still strengthens it by 0.055 and 0.052 ({[}0.044, 0.067{]} and {[}0.042, 0.062{]}) on every one of the thirty pairs, and by 0.056 and 0.049 for dodging, on 29 of the thirty pairs on LFW and on all thirty on VGGFace2.

\textbf{Median ranks over scorers.} With the median image rank over the five recognizers other than the victim, noise stability reaches \ensuremath{-}0.73 on both datasets, against \ensuremath{-}0.68 and \ensuremath{-}0.63 for FaceQAN. The quality set of Section 4.2 and the median FaceQAN rank, fitted together to the victim, reach \ensuremath{-}0.72 and \ensuremath{-}0.71. Given the starting position and this combination, noise stability keeps \ensuremath{-}0.36 and \ensuremath{-}0.40.

\textbf{A variant of FaceQAN.} The published score averages the similarities recorded along all five attack steps. The variant uses only the similarities after the last step and replaces the flip factor \(\cos(f(x), f(\bar x))\) by \((1 + \cos(f(x), f(\bar x)))/2\); the starts, steps and gradients are of the same kind and number. On the twelve ordered pairs of recognizers A to D, the published score reaches \ensuremath{-}0.591 on LFW and \ensuremath{-}0.566 on VGGFace2 for impersonation at \(\epsilon = 0.5\), the variant \ensuremath{-}0.636 and \ensuremath{-}0.661, and noise stability \ensuremath{-}0.673 and \ensuremath{-}0.676. Noise stability minus the variant is \ensuremath{-}0.037 {[}\ensuremath{-}0.065, \ensuremath{-}0.018{]} and \ensuremath{-}0.015 {[}\ensuremath{-}0.044, +0.001{]}. For dodging the difference is \ensuremath{-}0.055 {[}\ensuremath{-}0.080, \ensuremath{-}0.036{]} and \ensuremath{-}0.075 {[}\ensuremath{-}0.101, \ensuremath{-}0.041{]}.

\textbf{Quality controls.} Table C1 gives the cross-recognizer forecast with the quality controls of Section 3.6.

\begin{table*}[!htbp]
\centering
\caption{\textbf{Table C1.} Cross-recognizer forecast without and with the quality controls of Section 3.6, LFW / VGGFace2, partial Spearman as in Table 2. Share kept: the quality-controlled value as a share of the cross value, from unrounded correlations; n/a for MagFace, itself a control, and for CR-FIQA and SER-FIQ, whose controlled values are near zero.}
\small\setlength{\tabcolsep}{4pt}%
\footnotesize
\setlength{\tabcolsep}{3pt}
\begin{tabularx}{\textwidth}{>{\hsize=1.049\hsize\raggedright\arraybackslash}X >{\hsize=0.960\hsize\raggedright\arraybackslash}X >{\hsize=1.175\hsize\raggedright\arraybackslash}X >{\hsize=0.816\hsize\raggedright\arraybackslash}X}
\toprule
Estimator & Cross & + quality controls & Share kept \\
\midrule
Noise stability & \ensuremath{-}0.68\,/\,\ensuremath{-}0.68 & \ensuremath{-}0.58\,/\,\ensuremath{-}0.61 & 86\% / 89\% \\
Input Jacobian & \ensuremath{-}0.68\,/\,\ensuremath{-}0.65 & \ensuremath{-}0.60\,/\,\ensuremath{-}0.60 & 89\% / 91\% \\
PGD on M & \ensuremath{-}0.65\,/\,\ensuremath{-}0.61 & \ensuremath{-}0.56\,/\,\ensuremath{-}0.55 & 87\% / 90\% \\
FGSM stability & \ensuremath{-}0.62\,/\,\ensuremath{-}0.62 & \ensuremath{-}0.53\,/\,\ensuremath{-}0.53 & 85\% / 86\% \\
FaceQAN & \ensuremath{-}0.60\,/\,\ensuremath{-}0.56 & \ensuremath{-}0.49\,/\,\ensuremath{-}0.50 & 83\% / 89\% \\
OFIQ & \ensuremath{-}0.40\,/\,\ensuremath{-}0.43 & \ensuremath{-}0.20\,/\,\ensuremath{-}0.18 & 51\% / 40\% \\
PFE & \ensuremath{-}0.38\,/\,\ensuremath{-}0.38 & \ensuremath{-}0.19\,/\,\ensuremath{-}0.14 & 48\% / 35\% \\
eDifFIQA & \ensuremath{-}0.38\,/\,\ensuremath{-}0.44 & \ensuremath{-}0.18\,/\,\ensuremath{-}0.15 & 49\% / 34\% \\
CLIB-FIQA & \ensuremath{-}0.35\,/\,\ensuremath{-}0.43 & \ensuremath{-}0.15\,/\,\ensuremath{-}0.13 & 43\% / 30\% \\
MagFace & \ensuremath{-}0.35\,/\,\ensuremath{-}0.35 & n/a & n/a \\
FROQ & \ensuremath{-}0.31\,/\,\ensuremath{-}0.32 & \ensuremath{-}0.12\,/\,\ensuremath{-}0.11 & 39\% / 35\% \\
CR-FIQA & \ensuremath{-}0.11\,/\,\ensuremath{-}0.16 & +0.02\,/\,+0.04 & n/a \\
SER-FIQ & \ensuremath{-}0.05\,/\,\ensuremath{-}0.03 & 0.00\,/\,\ensuremath{-}0.05 & n/a \\
\bottomrule
\end{tabularx}
\end{table*}

\textbf{Matched pairs.} The pairs of Section 4.2 are at most 5 percentile points apart in eDifFIQA quality and 10 in starting similarity. Percentiles are taken over all photographs of the dataset. Starting similarity and impersonation gain (\(\epsilon = 0.5\)) are averaged over the five recognizers other than the scorer, and intervals resample people. Such a pair exists for 153 to 155 of the 158 people on LFW and for all 150 on VGGFace2. With recognizer A as the scorer, the less stable photograph moves further for 94.8\% of the people on LFW (95\% interval 91.0 to 98.1) and 98.0\% on VGGFace2 (95.3 to 100). On single attacked recognizers, over all scorers, the share is 69\% to 92\% on LFW and 68\% to 94\% on VGGFace2. The remaining tests in this paragraph, except the sharpness test, use recognizer A as the scorer. With tighter limits of 2 and 5 points it is 86\% and 92\%, and with limits of 10 and 10 points 99\% and 97\%. In the reverse test, with noise stability matched and the largest gap in quality, the photograph of lower quality moves further for 69\% and 63\% of the people, and its gain is 5\% and 2\% larger in the median. The more stable photograph of a pair is on average 17 to 25 percentile points sharper on LFW and 5 to 16 on VGGFace2. When sharpness is also matched within 10 points, a pair remains for 118 to 128 people on LFW and 134 to 145 on VGGFace2, and the gap in stability is smaller. The less stable photograph then moves further for 71\% to 88\% and 76\% to 90\% of the people, depending on the scorer (recognizer A: 88.3\% {[}82.8, 93.0{]} and 90.3\% {[}85.5, 94.5{]}; a shuffled score gives 48\% and 50\%), and its gain is 8\% to 13\% larger in the median.

\textbf{Texture.} Texture can be measured without any recognizer, and image texture predicts attackability in general image classification \cite{ref58}. A simple texture score of this study, the variance of a difference of Gaussians (standard deviations 1.5 and 3 pixels) over the inner face, forecasts the gain at \ensuremath{-}0.43 on CALFW and \ensuremath{-}0.41 on CPLFW, stronger than eDifFIQA (\ensuremath{-}0.35 and \ensuremath{-}0.37) and weaker than noise stability on another recognizer (\ensuremath{-}0.68 and \ensuremath{-}0.63).

\textbf{Generic image properties.} Noise stability can also be computed on a network trained for ImageNet classification (ResNet-50) instead of a face recognizer. With the quality controls its forecast falls from \ensuremath{-}0.37 on both datasets to \ensuremath{-}0.19 and \ensuremath{-}0.15, the level of the FIQA methods.

\textbf{Learned predictors.} Predictors were also trained directly on the position-controlled fragility of recognizer A \cite{ref55} and tested on victims B to F. A multilayer perceptron on the embedding reaches \ensuremath{-}0.32 and \ensuremath{-}0.33, and an ImageNet ResNet-18 fine-tuned on about 2,000 to 2,400 face crops per fold \ensuremath{-}0.60 and \ensuremath{-}0.63, against \ensuremath{-}0.70 and \ensuremath{-}0.69 for noise stability (paired intervals of the difference exclude zero). The result applies to training sets of this size.

\textbf{GraFIQs.} GraFIQs \cite{ref26} scores a photograph by the size of the gradients that arise when its activation statistics differ from those stored in a recognizer. It was computed with the authors' released networks (iResNet-50 and iResNet-100), at the image and after each of the four network blocks, in both color channel orders. Its forecast of fragility is weak: over all twenty versions and both datasets the correlation is at most 0.26 in magnitude for impersonation and 0.24 for dodging, against 0.68 and 0.69 for noise stability.

\textbf{Replication sets.} Table C2 gives the forecast with quality controls on the sets of Table 3. On CALFW, noise stability leads eDifFIQA by 0.42 (paired identity-bootstrap interval {[}0.39, 0.45{]}).

\begin{table}[tbp]
\centering
\caption{\textbf{Table C2.} Forecast with quality controls on the sets of Table 3. Median over ordered recognizer pairs of the partial Spearman correlation with the impersonation gain at \ensuremath{\epsilon} = 0.5 given starting similarity and the quality controls of Section 3.6, with yaw and pitch as absolute angles.}
\small\setlength{\tabcolsep}{4pt}%
\footnotesize
\setlength{\tabcolsep}{3pt}
\begin{tabularx}{\linewidth}{>{\hsize=1.375\hsize\raggedright\arraybackslash}X >{\hsize=0.889\hsize\raggedright\arraybackslash}X >{\hsize=0.736\hsize\raggedright\arraybackslash}X}
\toprule
Set & Noise stability & eDifFIQA \\
\midrule
LFW held-out & \ensuremath{-}0.57 & \ensuremath{-}0.13 \\
CPLFW, A to F & \ensuremath{-}0.49 & \ensuremath{-}0.12 \\
CPLFW, A to I & \ensuremath{-}0.54 & \ensuremath{-}0.12 \\
CALFW, A to F & \ensuremath{-}0.61 & \ensuremath{-}0.19 \\
DigiFace-1M (synthetic), A to F & \ensuremath{-}0.64 & \ensuremath{-}0.26 \\
\bottomrule
\end{tabularx}
\end{table}

\section{Shared sensitivity across recognizers}\label{appendix-d-shared-sensitivity-across-recognizers}

Photographs differ in fragility, and the tested conventional recognizers share these differences (Table D1). Noise-stability scores from different recognizers agree at Spearman 0.67 to 0.90, and pairs that agree more forecast each other better (0.75 and 0.83 over the thirty ordered pairs on LFW and VGGFace2).

\textbf{A leading shared component.} The first principal component of the six fragility rankings carries 71\% and 69\% of their variance for impersonation on LFW and VGGFace2, and 73\% and 74\% for dodging. If the recognizers shared nothing it would carry 16.7\%. Noise stability on one recognizer tracks the shared factor of the other five at \ensuremath{-}0.77 and \ensuremath{-}0.78 (impersonation, median over the scoring recognizer); the best of the seven FIQA scores reaches \ensuremath{-}0.49 and \ensuremath{-}0.47.

\textbf{Beyond measured quality and the person.} With the image statistics of Section 3.6, detector confidence, seven FIQA scores, PFE and the person removed from each recognizer's ranking, the six rankings still share a common part. One component holds 28\% of the original variance for impersonation on both datasets and 35\% and 34\% for dodging, against about 11\% if the recognizers were unrelated (Table D1).

Recognizers whose leading input directions align more also agree more. The relation over the 55 pairs of eleven recognizers has permutation p \ensuremath{\leq} \(10^{-5}\), and it remains when only the image-specific part of the alignment is used (0.92 and 0.91; Table D2).

\begin{table}[tbp]
\centering
\caption{\textbf{Table D1.} Shared fragility across the six main recognizers. Brackets: 95\% identity-bootstrap intervals. Principal component: share of the variance of the six position-controlled fragility rankings (16.7\% if the recognizers shared nothing). Residual: the first component after the image statistics of Section 3.6, detector confidence, seven FIQA scores, PFE and everything constant per person are regressed out, as a share of the original variance (about 11\% with independent columns).}
\small\setlength{\tabcolsep}{4pt}%
\footnotesize
\setlength{\tabcolsep}{3pt}
\begin{tabularx}{\linewidth}{>{\hsize=1.406\hsize\raggedright\arraybackslash}X >{\hsize=0.797\hsize\raggedright\arraybackslash}X >{\hsize=0.797\hsize\raggedright\arraybackslash}X}
\toprule
Share of variance & LFW & VGGFace2 \\
\midrule
First principal component, impersonation & 71\%\newline{\scriptsize {[}68.6, 72.5{]}} & 69\%\newline{\scriptsize {[}66.1, 70.9{]}} \\
First principal component, dodging & 73\%\newline{\scriptsize {[}70.9, 74.3{]}} & 74\%\newline{\scriptsize {[}72.1, 75.1{]}} \\
Residual first component, impersonation & 28\%\newline{\scriptsize {[}26.4, 30.4{]}} & 28\%\newline{\scriptsize {[}25.9, 30.2{]}} \\
Residual first component, dodging & 35\%\newline{\scriptsize {[}33.4, 37.4{]}} & 34\%\newline{\scriptsize {[}31.8, 36.7{]}} \\
\bottomrule
\end{tabularx}
\end{table}

\textbf{Residual share.} For each victim, the rank of the gain or drop is regressed on the ranks of the starting position and the controls: the image statistics, detector confidence, seven FIQA scores and PFE. Each identity's mean is then subtracted. Each residual is divided by the standard deviation left by the starting position alone, so the share also counts what the controls remove. The share is the largest eigenvalue of the covariance matrix of the six residuals, divided by 6. Regressions are refitted in each of 1,000 identity resamples. Independently permuted columns give 10\% to 11\% (95th percentile of 200 permutations). Without PFE and before the person is removed, a gradient-boosted model in place of the linear one gives a similar first component (60\% and 59\% of the residual variance, against 62\%).

\textbf{Input-direction alignment.} For each probe the input direction that moves a recognizer's embedding most is the leading right singular vector of its input Jacobian, and the alignment of two recognizers is the mean absolute cosine between their directions over the probes. On the same probe the directions of two recognizers align at 0.11 to 0.29, against 0.004 for random directions, and 68\% to 75\% of that alignment is specific to the image. With the robust recognizers J and K added, the alignment ranges from 0.01, between a standard and a robust recognizer, to 0.34. When a probe's direction is paired with the direction of a different photograph (of the same person in 89\% and 91\% of cases), the alignment falls to 0.038 and 0.051, against 0.16 and 0.17 on the same 1,024 probes. The direction is computed with eight power iterations; two random starts agree at a median absolute cosine of 0.79 and 0.78 on recognizer A. Alignment also relates to forecast strength directly, but less strongly (0.65 and 0.73 over the thirty ordered pairs, p = 0.019 and 0.008; with scorer and victim effects removed 0.74 and 0.63, p = 0.013 and 0.053). With alignment held fixed, the relation of agreement to forecast strength falls to 0.49 (p = 0.111) and 0.57 (p = 0.019).

\begin{table*}[!htbp]
\centering
\caption{\textbf{Table D2.} Agreement between recognizers and forecast strength, LFW / VGGFace2. Forecast strength: the negated partial Spearman correlation of noise stability on the scorer with the impersonation gain on the victim (Figure 2). Score agreement: Spearman correlation of noise stability on the two recognizers. Alignment: mean absolute cosine between the two recognizers' leading input-sensitivity directions on the same probe; image-specific alignment subtracts the value for directions of different photographs. Impersonation transfer: mean MI-FGSM gain on the victim at \ensuremath{\epsilon} = 2 crafted on the scorer, relative to the white-box gain. Eleven recognizers: A to K, alignment over all probes, image-specific part on the first 1,024; p from 100,000 (20,000) random relabelings of the eleven (nine) recognizers; the values shown are the smallest attainable, so p \ensuremath{\leq} \(10^{-5}\) (\(5 \cdot 10^{-5}\)). Six recognizers: p is the exact two-sided permutation p-value over the 720 relabelings (smallest attainable value 0.0014).}
\small\setlength{\tabcolsep}{4pt}%
\footnotesize
\setlength{\tabcolsep}{3pt}
\begin{tabularx}{\textwidth}{>{\hsize=1.547\hsize\raggedright\arraybackslash}X >{\hsize=0.544\hsize\raggedright\arraybackslash}X >{\hsize=0.909\hsize\raggedright\arraybackslash}X}
\toprule
Relation across recognizer pairs & Spearman & p \\
\midrule
\emph{Eleven recognizers, 55 unordered pairs} & & \\
Score agreement vs alignment & 0.92\,/\,0.91 & \ensuremath{\leq} \(10^{-5}\) / \ensuremath{\leq} \(10^{-5}\) \\
Score agreement vs image-specific alignment & 0.92\,/\,0.91 & \ensuremath{\leq} \(10^{-5}\) / \ensuremath{\leq} \(10^{-5}\) \\
Score agreement vs alignment, nine standard recognizers (36 pairs) & 0.88\,/\,0.88 & \ensuremath{\leq} \(5 \cdot 10^{-5}\) / \ensuremath{\leq} \(5 \cdot 10^{-5}\) \\
\emph{Six recognizers A to F, thirty ordered pairs} & & \\
Forecast strength vs score agreement & 0.75\,/\,0.83 & 0.003\,/\,0.004 \\
Impersonation transfer vs alignment & 0.76\,/\,0.75 & 0.003\,/\,0.006 \\
\bottomrule
\end{tabularx}
\end{table*}

\section{Image degradation and demographic analyses}\label{appendix-e-image-degradation-and-demographic-analyses}

\textbf{Persons and capture factors.} Fragility varies more between photographs of one person than between persons: persons account for 26\% to 41\% of the variance of the position-controlled gain and for 39\% and 43\% of that of noise stability. Within a person, sharpness explains the most (22\% and 19\%).

Three experiments change the image while the person, the photograph and the attack target stay fixed. Figure E1 shows the second and the third.

\textbf{Paired quality contrast.} The 1,298 degraded photographs of XQLFW and their LFW originals form a paired quality contrast. Degraded means a mean absolute pixel difference from the LFW crop above 1.5 gray levels (the smallest is 3.97); the other 1,239 differ by 1.1 or less, and their mean gain differs from that on LFW by less than 0.3\%. Here both copies of a photograph are attacked toward the same identity center, chosen and computed on the clean LFW images. Degradation raises the mean gain at \(\epsilon = 0.5\) on every recognizer, by 53\% to 147\%. Per image, the change in noise stability on one recognizer tracks the change in gain on another at Spearman \ensuremath{-}0.42 (median over the thirty ordered pairs, {[}\ensuremath{-}0.46, \ensuremath{-}0.37{]}; +0.01 to \ensuremath{-}0.65 over the pairs). With both starting similarities held fixed, the median is \ensuremath{-}0.28 ({[}\ensuremath{-}0.31, \ensuremath{-}0.25{]}), and all thirty pairs stay negative (\ensuremath{-}0.04 to \ensuremath{-}0.60). Over all 2,537 photographs the median is \ensuremath{-}0.79, because the contrast between changed and unchanged photographs adds to it.

\textbf{Forecast on degraded photographs.} Here, as in the main benchmark, each image is attacked toward its own nearest other identity. On the 1,298 degraded photographs the perturbation estimators reach \ensuremath{-}0.38 to \ensuremath{-}0.45 (Jacobian \ensuremath{-}0.45, PGD \ensuremath{-}0.44, FaceQAN \ensuremath{-}0.43, noise stability \ensuremath{-}0.40, FGSM stability \ensuremath{-}0.38), sharpness \ensuremath{-}0.39 and the FIQA methods \ensuremath{-}0.23 to \ensuremath{-}0.39. Noise stability is level with OFIQ (difference \ensuremath{-}0.014 {[}\ensuremath{-}0.055, +0.022{]}) and ahead of every other FIQA method. On the LFW originals of the same photographs it reaches \ensuremath{-}0.66. The forecast weakens with the strength of the degradation: \ensuremath{-}0.51, \ensuremath{-}0.46 and \ensuremath{-}0.19 in the thirds from least to most degraded, against \ensuremath{-}0.64, \ensuremath{-}0.66 and \ensuremath{-}0.64 on their originals. The recognizers then also agree less: their noise stability scores correlate at 0.64 on the degraded photographs and at 0.49 in the most degraded third, against 0.80 on the originals (medians over the pairs). Computed on the attacked recognizer itself, noise stability keeps \ensuremath{-}0.61 on the degraded photographs. With quality controls the perturbation estimators keep \ensuremath{-}0.16 to \ensuremath{-}0.28 (Jacobian \ensuremath{-}0.28, PGD \ensuremath{-}0.21, noise stability \ensuremath{-}0.17, FGSM stability and FaceQAN \ensuremath{-}0.16), and the FIQA methods fall to between \ensuremath{-}0.06 and +0.07. Detector confidence and pose are those of the LFW original.

\textbf{Blur.} Gaussian blur makes a photograph more fragile. The sharper half of the faces (1,268 on LFW, 1,490 on VGGFace2) is blurred with a Gaussian of standard deviation 0.5 to 2 pixels, with each face's attack target held fixed. Every step lowers noise stability and raises the impersonation gain at \(\epsilon = 0.5\) (from 0.121 to 0.197 and from 0.114 to 0.205; Figure E1A and B). At matched starting position, blurred faces still gain 0.03 to 0.16 more on every recognizer. All these changes have 95\% identity-bootstrap intervals that exclude zero.

\textbf{Other degradations.} Eight further degradations were applied to 1,000 seeded faces per dataset: JPEG quality 50 and 20, down-sampling by 2 and 3, contrast scaled by 0.7 and 0.4, and additive sensor noise of 6 and 12 gray levels. Each face was attacked on recognizers A, D and F with its target held fixed. Fragility at matched starting position is the gain minus the gain predicted from the starting similarity. The prediction is a linear fit on the clean images of each victim, so the clean faces have mean zero and every face is kept under every condition (Figure E1C, Table E1). Fragility and noise stability move in opposite directions in 36 of the 48 cells of condition, dataset and attacked recognizer. These include all 24 cells of down-sampling and contrast. The twelve cells in which they move in the same direction are JPEG compression on A and F and sensor noise on D. Changes are given in standard deviations of the clean images. Under sensor noise of 12 gray levels CR-FIQA and MagFace fall by 0.61 to 1.09, while noise stability rises on every recognizer and fragility falls on A and F. JPEG quality 20 lowers eDifFIQA by 1.18 and 0.80, while fragility rises on A and D and falls on F. Across individual photographs on VGGFace2, the change in eDifFIQA follows the change in fragility better than the change in noise stability does (by 0.09 and 0.10 in Spearman correlation at quality 50 and 20).

Scaling contrast by 0.4 has the largest effect (Table E1). Part of this is scale, because a fixed pixel budget is larger relative to a low-contrast image. Among unaltered photographs, contrast does not explain the forecast (Appendix B).

\begin{figure*}[t]
\centering
\includegraphics[width=\textwidth]{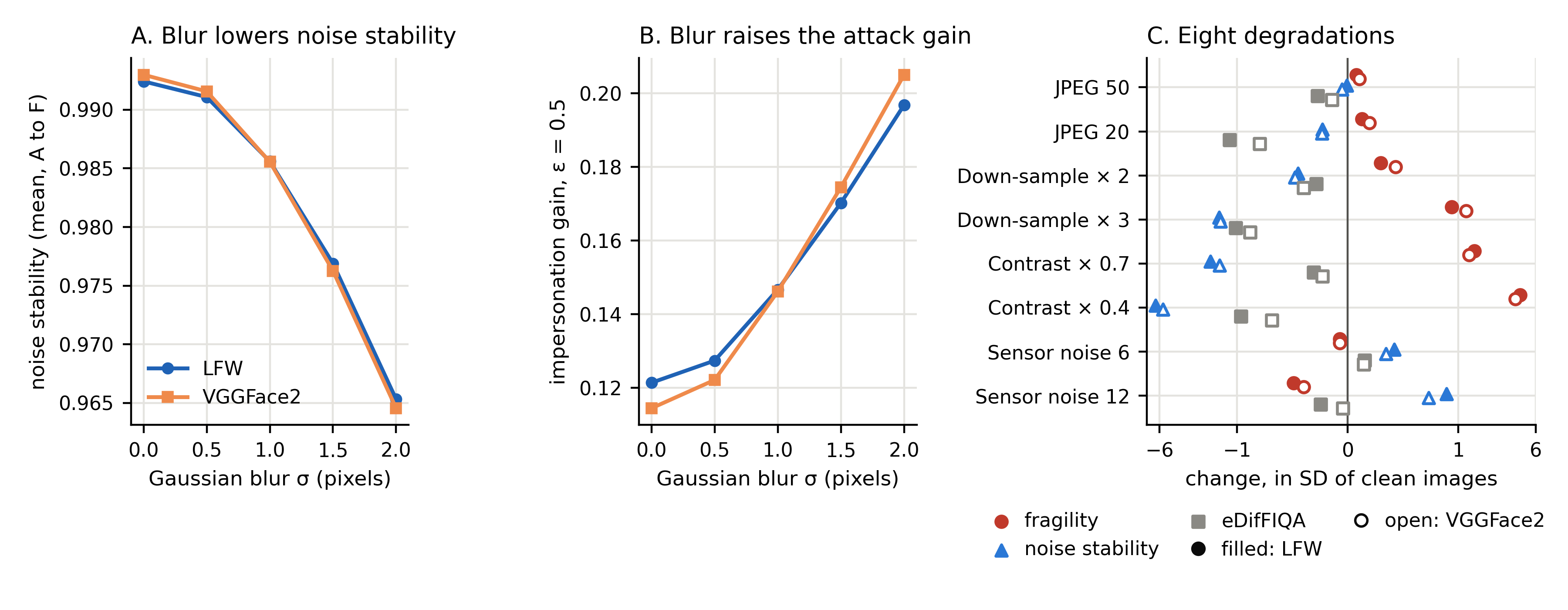}
\Description{Image degradation and fragility}
\caption{\textbf{Figure E1.} Image degradation and fragility. (A, B) Blur of the sharper half of the faces: noise stability and the impersonation gain at \ensuremath{\epsilon} = 0.5, means over recognizers A to F, measured at every level. (C) Change under eight degradations in standard deviations of the clean images (1,000 seeded faces per dataset; victims A, D and F; Table E1): fragility at matched starting position and noise stability, medians over the three victims, and eDifFIQA. Filled markers: LFW; open markers: VGGFace2. Symmetric logarithmic axis, linear between \ensuremath{-}1 and 1.}
\end{figure*}

\begin{table*}[!htbp]
\centering
\caption{\textbf{Table E1.} Median change over victims A, D and F, LFW / VGGFace2, in standard deviations of the clean images (1,000 faces per dataset, BIM \ensuremath{\epsilon} = 0.5, target held fixed). Fragility: the gain minus the gain predicted from the starting similarity by a linear fit on the clean images; every median change has a 95\% interval excluding zero. Noise stability: on the victim. The two medians can come from different victims. Quality scores: mean change.}
\small\setlength{\tabcolsep}{4pt}%
\footnotesize
\setlength{\tabcolsep}{3pt}
\begin{tabularx}{\textwidth}{>{\hsize=1.580\hsize\raggedright\arraybackslash}X >{\hsize=0.884\hsize\raggedright\arraybackslash}X >{\hsize=0.884\hsize\raggedright\arraybackslash}X >{\hsize=0.884\hsize\raggedright\arraybackslash}X >{\hsize=0.884\hsize\raggedright\arraybackslash}X >{\hsize=0.884\hsize\raggedright\arraybackslash}X}
\toprule
Condition & Fragility & Noise stability & eDifFIQA & CR-FIQA & MagFace \\
\midrule
JPEG quality 50 & +0.08\,/\,+0.11 & \ensuremath{-}0.01\,/\,\ensuremath{-}0.05 & \ensuremath{-}0.27\,/\,\ensuremath{-}0.14 & \ensuremath{-}0.26\,/\,\ensuremath{-}0.22 & \ensuremath{-}0.31\,/\,\ensuremath{-}0.27 \\
JPEG quality 20 & +0.13\,/\,+0.20 & \ensuremath{-}0.23\,/\,\ensuremath{-}0.23 & \ensuremath{-}1.18\,/\,\ensuremath{-}0.80 & \ensuremath{-}0.98\,/\,\ensuremath{-}0.76 & \ensuremath{-}1.16\,/\,\ensuremath{-}1.00 \\
Down-sampling by 2 & +0.30\,/\,+0.43 & \ensuremath{-}0.45\,/\,\ensuremath{-}0.47 & \ensuremath{-}0.28\,/\,\ensuremath{-}0.40 & \ensuremath{-}0.22\,/\,\ensuremath{-}0.13 & \ensuremath{-}0.33\,/\,\ensuremath{-}0.28 \\
Down-sampling by 3 & +0.94\,/\,+1.20 & \ensuremath{-}1.50\,/\,\ensuremath{-}1.46 & \ensuremath{-}1.02\,/\,\ensuremath{-}0.88 & \ensuremath{-}0.97\,/\,\ensuremath{-}0.64 & \ensuremath{-}1.48\,/\,\ensuremath{-}1.33 \\
Contrast \ensuremath{\times} 0.7 & +1.46\,/\,+1.29 & \ensuremath{-}1.84\,/\,\ensuremath{-}1.49 & \ensuremath{-}0.31\,/\,\ensuremath{-}0.23 & \ensuremath{-}0.10\,/\,\ensuremath{-}0.08 & \ensuremath{-}0.15\,/\,\ensuremath{-}0.10 \\
Contrast \ensuremath{\times} 0.4 & +4.17\,/\,+3.73 & \ensuremath{-}6.56\,/\,\ensuremath{-}5.49 & \ensuremath{-}0.96\,/\,\ensuremath{-}0.68 & \ensuremath{-}0.53\,/\,\ensuremath{-}0.40 & \ensuremath{-}0.65\,/\,\ensuremath{-}0.48 \\
Sensor noise, 6 gray levels & \ensuremath{-}0.07\,/\,\ensuremath{-}0.07 & +0.42\,/\,+0.35 & +0.15\,/\,+0.15 & \ensuremath{-}0.43\,/\,\ensuremath{-}0.24 & \ensuremath{-}0.23\,/\,\ensuremath{-}0.18 \\
Sensor noise, 12 gray levels & \ensuremath{-}0.49\,/\,\ensuremath{-}0.40 & +0.89\,/\,+0.73 & \ensuremath{-}0.24\,/\,\ensuremath{-}0.04 & \ensuremath{-}1.09\,/\,\ensuremath{-}0.62 & \ensuremath{-}0.76\,/\,\ensuremath{-}0.61 \\
\bottomrule
\end{tabularx}
\end{table*}

\textbf{Image and target.} Fragility belongs to the image more than to the pair of image and target. Each face is attacked at \(\epsilon = 0.5\) toward each of its five nearest other identities. Then 74\% and 75\% of the variance of a face's position-controlled gain lies between faces (median intraclass correlation over the six victims, 0.61 to 0.82). Noise stability on another recognizer forecasts the gain toward each of the five targets at \ensuremath{-}0.66 to \ensuremath{-}0.68.

\textbf{Demographic groups.} The forecast holds within demographic groups, defined by the gender and age that the InsightFace buffalo\_l attribute model predicts. Gender is the identity majority of the per-image prediction and age bands are terciles of the identity's mean predicted age: 30 female and 128 male identities on LFW and 60 and 90 on VGGFace2, and 52 to 53 and 50 identities per age band. Within faces predicted female and male and within three age bands, noise stability forecasts at \ensuremath{-}0.62 to \ensuremath{-}0.71, against \ensuremath{-}0.23 to \ensuremath{-}0.46 for eDifFIQA. Fragility itself differs between groups. Faces predicted female, and faces of the youngest third, are less stable and gain more under attack at the same starting position. Female identities gain 10.4 and 14.7 percentile points more than male identities, on the rank of the attack gain after the starting position is regressed out (95\% identity-bootstrap intervals {[}4.2, 16.4{]} and {[}10.3, 19.3{]}). The youngest age band gains 8.9 and 13.1 points more than the oldest ({[}3.6, 14.4{]} and {[}7.4, 19.1{]}).

\section{Attack success and query-based attacks}\label{appendix-f-attack-success-and-query-based-attacks}

Attack success is modeled by logistic regression on ranks, with five-fold cross-validation grouped by identity (Table F1). The probes not eligible for impersonation (11\% to 14\%) are already accepted as the nearest other identity. The starting position predicts success well. Noise stability on the other recognizers adds about as much to the AUROC as FaceQAN does on recognizers A to D, and more on E and F. Every increment has a 95\% interval above zero.

\begin{table*}[!htbp]
\centering
\caption{\textbf{Table F1.} Predictors of white-box attack success at a false match rate of 10\textsuperscript{\ensuremath{-}3}, LFW / VGGFace2. Impersonation is counted on probes rejected when clean and dodging on probes accepted when clean. Impersonation at \ensuremath{\epsilon} = 0.25, a measure of the floating-point input (Section 3.4); dodging at the budget of the ladder 0.25 to 2 whose success rate is closest to 40\% (Dodge \ensuremath{\epsilon}, the same on both datasets). AUROC under identity-grouped cross-validation; ``+ FaceQAN'' and ``+ noise stability'' are the increments from FaceQAN or noise stability computed on the other recognizers.}
\small\setlength{\tabcolsep}{4pt}%
\scriptsize
\setlength{\tabcolsep}{2.5pt}
\begin{tabularx}{\textwidth}{>{\hsize=0.636\hsize\raggedright\arraybackslash}X >{\hsize=0.890\hsize\raggedright\arraybackslash}X >{\hsize=1.059\hsize\raggedright\arraybackslash}X >{\hsize=1.229\hsize\raggedright\arraybackslash}X >{\hsize=1.229\hsize\raggedright\arraybackslash}X >{\hsize=0.551\hsize\raggedright\arraybackslash}X >{\hsize=0.890\hsize\raggedright\arraybackslash}X >{\hsize=1.059\hsize\raggedright\arraybackslash}X >{\hsize=1.229\hsize\raggedright\arraybackslash}X >{\hsize=1.229\hsize\raggedright\arraybackslash}X}
\toprule
Victim & Imp. success & Starting similarity AUROC & + FaceQAN & + noise stability & Dodge \ensuremath{\epsilon} & Dodge success & Genuine similarity AUROC & + FaceQAN & + noise stability \\
\midrule
A & 0.41/0.52 & 0.980/0.970 & +0.010/+0.015 & +0.013/+0.019 & 2 & 0.45/0.29 & 0.894/0.920 & +0.059/+0.050 & +0.067/+0.050 \\
B & 0.49/0.53 & 0.980/0.949 & +0.012/+0.029 & +0.010/+0.022 & 1 & 0.32/0.15 & 0.949/0.955 & +0.022/+0.020 & +0.017/+0.015 \\
C & 0.46/0.53 & 0.973/0.957 & +0.014/+0.020 & +0.016/+0.026 & 2 & 0.32/0.21 & 0.871/0.919 & +0.082/+0.044 & +0.090/+0.050 \\
D & 0.15/0.21 & 0.992/0.984 & +0.003/+0.006 & +0.003/+0.008 & 1 & 0.34/0.13 & 0.929/0.952 & +0.025/+0.013 & +0.024/+0.013 \\
E & 0.56/0.62 & 0.950/0.949 & +0.016/+0.014 & +0.023/+0.026 & 2 & 0.33/0.22 & 0.872/0.900 & +0.066/+0.050 & +0.086/+0.063 \\
F & 0.55/0.56 & 0.967/0.953 & +0.016/+0.016 & +0.021/+0.029 & 2 & 0.36/0.25 & 0.872/0.898 & +0.074/+0.049 & +0.093/+0.066 \\
\bottomrule
\end{tabularx}
\end{table*}

\textbf{Within the same starting position.} Probes are grouped into fifths of starting similarity. Within a fifth, noise stability on another recognizer separates the images the attack defeats (medians over the thirty pairs; every identity-bootstrap interval of the difference from the better of eDifFIQA and OFIQ excludes zero). For impersonation its within-fifth AUROC is 0.82 and 0.84 at \(\epsilon = 0.25\) and 0.77 and 0.83 at \(\epsilon = 0.5\), against 0.65 to 0.74 for the better of eDifFIQA and OFIQ. For dodging at \(\epsilon = 2\), within fifths of genuine similarity, it is 0.87 on both datasets, against 0.70 and 0.75. The starting position decides which probes an attack can reach, and fragility decides which of the probes at a given position it defeats.

\textbf{Noise stability alone.} Without any position control (Figure 5, Section 4.4), noise stability on one recognizer also separates the images an attack defeats on another. Among probes accepted when clean, dodging success at \(\epsilon = 1\) falls from 26\% in the least stable fifth to 4\% in the most stable fifth on LFW (AUROC 0.81 and 0.77 on the two datasets). Impersonation success toward a random target at \(\epsilon = 2\) falls from 90\% to 76\% and from 91\% to 75\% (AUROC 0.77, mean over the thirty pairs). On LFW the impersonation success rate over all fifths is 88\% to 99\% on recognizers A, B, C, E and F and 32\% on D.

\textbf{Query-based black-box attack.} Square Attack \cite{ref98} sees only the victim's similarity to the target and searches at random over square patches. It uses \(\epsilon = 8\), at most 1,000 queries, a start from vertical stripes, an initial patch area of 5\% of the image and the authors' schedule rescaled to 1,000 queries. It runs on a seeded random subset of 1,000 probes per dataset. The outcome is the negated logarithm of the number of queries to success; a probe not impersonated within 1,000 queries counts as the slowest. It succeeds in impersonation on 88\% to 100\% of the clean-rejected probes within 1,000 queries (median 59 to 171 queries), so the query count separates probes. Noise stability on a recognizer other than the victim forecasts the query count given starting similarity at \ensuremath{-}0.15 {[}\ensuremath{-}0.20, \ensuremath{-}0.11{]} on LFW and \ensuremath{-}0.19 {[}\ensuremath{-}0.23, \ensuremath{-}0.15{]} on VGGFace2, level with FaceQAN (\ensuremath{-}0.14 on both datasets) and ahead of the best FIQA method, MagFace on LFW (\ensuremath{-}0.08) and eDifFIQA on VGGFace2 (\ensuremath{-}0.12), by 0.061 and 0.071 (paired intervals {[}0.012, 0.101{]} and {[}0.023, 0.111{]}). The white-box budget to success on the victim itself forecasts the query count at 0.32 and 0.35 in magnitude; noise stability, computed without querying the victim, reaches 46\% and 55\% of that reference.

In dodging, the attack succeeds often enough to rank the probes on two of the six victims, B and D (38\% and 50\% of the probes on LFW, 17\% and 21\% on VGGFace2). There noise stability forecasts the query count at \ensuremath{-}0.38 and \ensuremath{-}0.43 on LFW and at \ensuremath{-}0.24 and \ensuremath{-}0.24 on VGGFace2 (medians over the five scorers). On LFW this is ahead of eDifFIQA on both victims (\ensuremath{-}0.23 and \ensuremath{-}0.28; paired 95\% intervals of the difference {[}\ensuremath{-}0.23, \ensuremath{-}0.09{]} and {[}\ensuremath{-}0.23, \ensuremath{-}0.08{]}). On VGGFace2 the two are level (eDifFIQA \ensuremath{-}0.25 and \ensuremath{-}0.24). FaceQAN is level with noise stability on both datasets. On the other four victims fewer than 7\% of the probes are dodged and most counts sit at the query limit, so the median over all victims is \ensuremath{-}0.03 and \ensuremath{-}0.04, and no estimator goes beyond \ensuremath{-}0.05. The split by victim is post hoc.

\section{Photograph selection}\label{appendix-g-photograph-selection}

Success rates differ slightly between Table 5 (common targets), the primary test (random targets, thresholds on all identities) and Table G1 (random targets, thresholds on the disjoint half).

\textbf{Random targets.} Here one photograph is kept per identity, chosen from its up to twenty images by noise stability on a single recognizer other than the attacked one. Each photograph has one random target identity of its own, drawn once and used for every victim. Rates are averaged over the thirty scorer and victim pairs, with thresholds set on all identities. Impersonation toward a random identity at \(\epsilon = 2\) then succeeds on 75.1\% and 72.9\% of the kept photographs, against 84.5\% and 84.7\% for a randomly chosen image. That is a reduction of 9.3 points on LFW (95\% identity-bootstrap interval {[}7.2, 11.6{]}; differences use unrounded rates) and 11.8 points on VGGFace2 ({[}9.3, 14.6{]}). The strongest quality rule that runs no attack, eDifFIQA, reduces it by 5.8 and 7.2 points. The most stable photograph is ahead of every such rule and of the image with the highest genuine similarity by 3.5 to 10.9 points, with every interval excluding zero. With thresholds from the disjoint identity half it is ahead of the FaceQAN choice by 2.7 and 2.4 points ({[}1.0, 4.3{]} and {[}0.6, 4.3{]}).

\textbf{Common targets: attack effect.} In the protocol of Table 5, the similarity of the most stable photograph to the target before the attack differs from that of a random photograph by \ensuremath{-}0.0004 {[}\ensuremath{-}0.0023, +0.0017{]} and +0.0017 {[}\ensuremath{-}0.0002, +0.0035{]}, and the gain under the attack is lower by 0.065 {[}0.061, 0.068{]} and 0.068 {[}0.064, 0.073{]} than the 0.460 and 0.434 of a random photograph. The differences between the most stable photograph and the input-Jacobian choice are \ensuremath{-}0.2 {[}\ensuremath{-}0.7, +0.3{]} and \ensuremath{-}1.1 {[}\ensuremath{-}1.7, \ensuremath{-}0.5{]} points in impersonation success and +0.2 {[}\ensuremath{-}0.2, +0.8{]} and +1.0 {[}+0.1, +2.0{]} points in clean false rejection. Its clean false rejection is higher than that of the eDifFIQA choice by 0.59 {[}0.04, 1.71{]} and 2.5 {[}0.1, 5.2{]} points and differs from that of a random photograph by +0.4 {[}\ensuremath{-}0.1, +1.4{]} and +1.1 {[}\ensuremath{-}0.6, +3.0{]}.

\textbf{Robustness of the selection benefit.} The benefit holds at other false match rates and with a fixed scorer. Each uses thresholds calibrated on identities disjoint from the evaluated ones.

\begin{itemize}
\tightlist
\item
  \emph{False match rate.} Against a random photograph, the reduction is 4.2 and 4.8 points at FMR \(10^{-2}\), 9.3 and 11.6 points at \(10^{-3}\) and 18.3 and 19.8 points at \(10^{-4}\). At the two stricter rates the lead over eDifFIQA is 4.0 to 9.3 points, with every interval excluding zero. At \(10^{-2}\) the two rules are level (\ensuremath{-}0.7 {[}\ensuremath{-}2.4, +0.9{]} and \ensuremath{-}1.0 {[}\ensuremath{-}2.7, +1.0{]} points).
\item
  \emph{A fixed scorer.} With the scorer fixed to recognizer A, each of B to F attacked (FMR \(10^{-3}\)) and the common targets of Table 5, the most stable photograph lowers success against a random photograph by 8.9 and 11.0 points on average ({[}7.4, 10.5{]} and {[}9.6, 12.5{]}). It lowers success on every one of the five victims on both datasets (3.5 to 18.0 points, every interval excluding zero). It is 3.5 and 4.2 points below the eDifFIQA choice on average ({[}2.1, 5.0{]} and {[}2.7, 5.7{]}); on single victims this lead is 1.5 to 7.6 points, and four of the ten intervals include zero.
\end{itemize}

\textbf{Combining with a quality rule.} The two rules also combine. Each person's images are ranked by a weighted sum of their within-person ranks under noise stability and under eDifFIQA. Varying the weight traces a curve between the two rules (Table G1; thresholds at FMR \(10^{-3}\) calibrated on the disjoint half). The rule for the weight, lowest impersonation success among the weights (steps of 0.1) whose clean false rejection does not exceed eDifFIQA's, selects 0.6 on LFW alone and on VGGFace2 alone. Selected on one dataset and tested on the other, the 0.6 blend lowers impersonation success against the eDifFIQA choice by 3.5 points on VGGFace2 ({[}1.6, 5.6{]}) and 3.1 points on LFW ({[}0.9, 5.3{]}); clean false rejection differs by \ensuremath{-}0.27 points ({[}\ensuremath{-}1.89, +0.91{]}) and 0.00. For eDifFIQA weights of 0.6 to 0.8, a range chosen from the curve, impersonation success stays 2.3 to 3.1 points below the eDifFIQA choice on LFW and 2.5 to 3.5 points on VGGFace2, every interval excluding zero. The kept photograph differs from the eDifFIQA choice for 23\% to 46\% of identities. Clean false rejection is similar: identical on LFW (0.11\%), and 0.84\% to 1.07\% against 1.33\% on VGGFace2. On VGGFace2 the difference for a weight of 0.8 is \ensuremath{-}0.49 points, with an upper 95\% bound of +0.40. Counted over all scorers and victims, the false rejections of the most stable photograph come from 5 people on LFW and 15 on VGGFace2, and those of the eDifFIQA choice and the 0.6 blend from one to three. Against the FaceQAN choice the 0.6 blend is level on LFW (\ensuremath{-}0.5 points {[}\ensuremath{-}1.5, +0.5{]}) and 2.0 points lower on VGGFace2 ({[}1.1, 2.8{]}).

\begin{table*}[!htbp]
\centering
\caption{\textbf{Table G1.} Choosing which photograph to keep by a blend of noise stability and eDifFIQA, LFW / VGGFace2. w: weight of the eDifFIQA rank. Impersonation (random-target protocol), dodging (benchmark attack) and clean false rejection are counted on the kept photograph, at FMR 10\textsuperscript{\ensuremath{-}3} with thresholds from the disjoint identity half. Mean over the thirty scorer and victim pairs (six victims for the random and eDifFIQA rules); 158 and 150 identities. Every kept photograph is counted, including those the victim accepts as the target (impersonation) or rejects (dodging) before the attack.}
\small\setlength{\tabcolsep}{4pt}%
\footnotesize
\setlength{\tabcolsep}{3pt}
\begin{tabularx}{\textwidth}{>{\hsize=1.144\hsize\raggedright\arraybackslash}X >{\hsize=0.991\hsize\raggedright\arraybackslash}X >{\hsize=0.822\hsize\raggedright\arraybackslash}X >{\hsize=1.043\hsize\raggedright\arraybackslash}X}
\toprule
Rule & Impersonation, \ensuremath{\epsilon} = 2 (\%) & Dodging, \ensuremath{\epsilon} = 1 (\%) & Clean false rejection (\%) \\
\midrule
Random photograph & 85.1\,/\,83.6 & 11.2\,/\,9.7 & 0.27\,/\,2.81 \\
Noise stability alone (w = 0) & 75.9\,/\,72.0 & 6.5\,/\,6.6 & 0.70\,/\,3.87 \\
Blend, w = 0.2 & 75.7\,/\,71.7 & 4.3\,/\,4.3 & 0.21\,/\,2.24 \\
Blend, w = 0.4 & 75.9\,/\,72.9 & 4.1\,/\,3.2 & 0.21\,/\,1.71 \\
Blend, w = 0.6 & 76.8\,/\,73.3 & 4.1\,/\,2.3 & 0.11\,/\,1.07 \\
Blend, w = 0.8 & 77.5\,/\,74.2 & 4.2\,/\,1.9 & 0.11\,/\,0.84 \\
eDifFIQA alone (w = 1) & 79.9\,/\,76.8 & 4.5\,/\,2.2 & 0.11\,/\,1.33 \\
\bottomrule
\end{tabularx}
\end{table*}

\textbf{The 0.6 blend on other people.} The weight of 0.6 was applied unchanged to people who played no part in choosing it, those with at least three images: 740 held-out LFW identities and 692 synthetic identities of DigiFace-1M (those of the 700 with at least three images among the 4,000 probes). The outcome is the attack gain toward the nearest identity at \(\epsilon = 0.5\). The 0.6 blend lowers the gain below that of the eDifFIQA choice by 1.5\% and 3.9\% (differences \ensuremath{-}0.0018 {[}\ensuremath{-}0.0022, \ensuremath{-}0.0014{]} and \ensuremath{-}0.0055 {[}\ensuremath{-}0.0067, \ensuremath{-}0.0045{]}). Clean false rejection differs by +0.01 {[}0.00, +0.04{]} and +0.06 {[}\ensuremath{-}0.21, +0.33{]} points. Against a random photograph the blend lowers the gain by 7.4\% and 15.6\%. Clean false rejection falls by 0.23 points on LFW ({[}0.05, 0.43{]}) and by 5.44 points on DigiFace-1M ({[}4.79, 6.10{]}), where it is 3.8\% for the blend and 9.3\% for a random photograph. These attacks succeed on 94\% to 98\% of the eligible photographs, so success differs little between the rules.

Success is counted on eligible photographs only, since among so many identities the victim already accepts 31\% to 45\% of randomly kept photographs as the nearest one. The 0.6 blend is level with the eDifFIQA choice on LFW (\ensuremath{-}0.01 points {[}\ensuremath{-}0.22, +0.19{]}) and 0.69 points lower on DigiFace-1M ({[}0.27, 1.11{]}). Against a random photograph it is 1.04 points lower on LFW ({[}0.61, 1.49{]}) and level on DigiFace-1M (\ensuremath{-}0.32 points {[}\ensuremath{-}1.08, +0.42{]}).

\textbf{Attack budget.} Table G2 repeats the common-target protocol of Table 5 at three budgets, with the same targets, thresholds and kept photographs. On average over the victims, the most stable photograph is below the eDifFIQA and the FaceQAN choice at every budget, with every interval excluding zero. The 0.6 blend is below the eDifFIQA choice at every budget (\ensuremath{-}3.6 {[}\ensuremath{-}5.0, \ensuremath{-}2.2{]} / \ensuremath{-}3.5 {[}\ensuremath{-}5.0, \ensuremath{-}2.2{]} points at \(\epsilon = 1\) and \ensuremath{-}0.6 {[}\ensuremath{-}1.0, \ensuremath{-}0.2{]} / \ensuremath{-}0.4 {[}\ensuremath{-}0.7, \ensuremath{-}0.1{]} at \(\epsilon = 4\)). The reduction differs between the six attacked recognizers. Against a random photograph, the reduction with the most stable photograph runs from 1.9 points (D) to 18.3 (E) on LFW and from 1.2 (D) to 18.1 (E) on VGGFace2 at \(\epsilon = 1\), with every interval excluding zero. At \(\epsilon = 4\) it is 9.9 and 10.9 points on D and at most 0.2 on each of the others, where the attack succeeds on nearly every image.

\begin{table*}[!htbp]
\centering
\caption{\textbf{Table G2.} Impersonation success of the kept photograph by attack budget and under a stronger attack. With Auto-PGD: broken by the ten-step attack or by Auto-PGD (fifty steps, up to three random starts). Blend: eDifFIQA weight 0.6. FaceQAN and noise stability are computed on a recognizer M other than the victim. Protocol of Table 5: three common random targets per identity, BIM, victims A to F, thresholds at FMR 10\textsuperscript{\ensuremath{-}3} from the disjoint identity half, mean over the thirty scorer and victim pairs; 95\% paired identity-bootstrap intervals in brackets.}
\small\setlength{\tabcolsep}{4pt}%
\footnotesize
\setlength{\tabcolsep}{2.5pt}
\begin{tabularx}{\textwidth}{>{\hsize=1.202\hsize\raggedright\arraybackslash}X >{\hsize=0.768\hsize\raggedright\arraybackslash}X >{\hsize=1.078\hsize\raggedright\arraybackslash}X >{\hsize=0.957\hsize\raggedright\arraybackslash}X >{\hsize=0.876\hsize\raggedright\arraybackslash}X >{\hsize=0.681\hsize\raggedright\arraybackslash}X >{\hsize=1.346\hsize\raggedright\arraybackslash}X >{\hsize=1.078\hsize\raggedright\arraybackslash}X >{\hsize=1.014\hsize\raggedright\arraybackslash}X}
\toprule
\ensuremath{\epsilon}, dataset & Random (\%) & eDifFIQA (\%) & FaceQAN (\%) & Most stable (\%) & Blend (\%) & Most stable vs random (points) & vs eDifFIQA (points) & vs FaceQAN (points) \\
\midrule
1, LFW & 28.7 & 21.5 & 18.0 & 16.6 & 17.9 & \ensuremath{-}12.1\newline{\scriptsize {[}\ensuremath{-}13.4, \ensuremath{-}10.9{]}} & \ensuremath{-}4.9\newline{\scriptsize {[}\ensuremath{-}6.8, \ensuremath{-}3.2{]}} & \ensuremath{-}1.4\newline{\scriptsize {[}\ensuremath{-}2.3, \ensuremath{-}0.5{]}} \\
1, VGGFace2 & 25.9 & 18.3 & 16.3 & 13.8 & 14.7 & \ensuremath{-}12.1\newline{\scriptsize {[}\ensuremath{-}13.3, \ensuremath{-}10.7{]}} & \ensuremath{-}4.5\newline{\scriptsize {[}\ensuremath{-}6.2, \ensuremath{-}2.9{]}} & \ensuremath{-}2.5\newline{\scriptsize {[}\ensuremath{-}3.3, \ensuremath{-}1.7{]}} \\
2, LFW & 85.2 & 79.6 & 77.5 & 75.7 & 77.1 & \ensuremath{-}9.5\newline{\scriptsize {[}\ensuremath{-}11.0, \ensuremath{-}8.1{]}} & \ensuremath{-}3.8\newline{\scriptsize {[}\ensuremath{-}5.1, \ensuremath{-}2.5{]}} & \ensuremath{-}1.8\newline{\scriptsize {[}\ensuremath{-}2.7, \ensuremath{-}1.0{]}} \\
2, VGGFace2 & 82.5 & 75.3 & 74.5 & 71.4 & 72.4 & \ensuremath{-}11.1\newline{\scriptsize {[}\ensuremath{-}12.5, \ensuremath{-}9.6{]}} & \ensuremath{-}3.9\newline{\scriptsize {[}\ensuremath{-}5.7, \ensuremath{-}2.4{]}} & \ensuremath{-}3.1\newline{\scriptsize {[}\ensuremath{-}4.1, \ensuremath{-}2.2{]}} \\
2 with Auto-PGD, LFW & 88.5 & 83.2 & 81.7 & 80.1 & 81.3 & \ensuremath{-}8.4\newline{\scriptsize {[}\ensuremath{-}9.6, \ensuremath{-}7.2{]}} & \ensuremath{-}3.1\newline{\scriptsize {[}\ensuremath{-}4.2, \ensuremath{-}1.9{]}} & \ensuremath{-}1.6\newline{\scriptsize {[}\ensuremath{-}2.3, \ensuremath{-}0.9{]}} \\
2 with Auto-PGD, VGGFace2 & 86.1 & 79.3 & 78.2 & 75.8 & 76.7 & \ensuremath{-}10.3\newline{\scriptsize {[}\ensuremath{-}11.8, \ensuremath{-}9.0{]}} & \ensuremath{-}3.5\newline{\scriptsize {[}\ensuremath{-}5.0, \ensuremath{-}2.2{]}} & \ensuremath{-}2.4\newline{\scriptsize {[}\ensuremath{-}3.3, \ensuremath{-}1.6{]}} \\
4, LFW & 98.7 & 98.0 & 97.4 & 97.1 & 97.4 & \ensuremath{-}1.7\newline{\scriptsize {[}\ensuremath{-}2.1, \ensuremath{-}1.2{]}} & \ensuremath{-}0.9\newline{\scriptsize {[}\ensuremath{-}1.3, \ensuremath{-}0.5{]}} & \ensuremath{-}0.3\newline{\scriptsize {[}\ensuremath{-}0.58, \ensuremath{-}0.05{]}} \\
4, VGGFace2 & 98.8 & 97.5 & 97.4 & 96.9 & 97.1 & \ensuremath{-}1.9\newline{\scriptsize {[}\ensuremath{-}2.4, \ensuremath{-}1.4{]}} & \ensuremath{-}0.6\newline{\scriptsize {[}\ensuremath{-}1.1, \ensuremath{-}0.2{]}} & \ensuremath{-}0.5\newline{\scriptsize {[}\ensuremath{-}0.8, \ensuremath{-}0.1{]}} \\
\bottomrule
\end{tabularx}
\end{table*}

\textbf{A stronger attack.} The Auto-PGD rows of Table G2 repeat Table 5 with a stronger attacker, with the same photographs, targets, thresholds and scorers. A pair of photograph and target counts as broken when the ten-step attack or any run of Auto-PGD exceeds the victim's threshold at \(\epsilon = 2\). Auto-PGD takes fifty steps and is run on every pair that resists the ten-step attack, from up to three random starts, stopping at the first success. On these pairs it always reaches a higher similarity than the ten-step attack (0.02 to 0.07 higher on average, by victim). Against a random photograph, the reduction with the most stable photograph runs over the six victims from 1.0 (B) to 17.6 points (D) on LFW and from 2.2 (E) to 19.1 points (D) on VGGFace2, with every interval excluding zero. It is smallest on B and E, where the attack succeeds on more than 98\% of random photographs, and it is larger than with ten steps on D, the recognizer that resists most. The blends hold as well. With an eDifFIQA weight of 0.6, success is 1.9 {[}1.1, 2.8{]} and 2.6 {[}1.6, 3.6{]} points below the eDifFIQA choice. With a weight of 0.2 it is 3.1 {[}2.0, 4.1{]} and 3.4 {[}2.2, 4.8{]} points below that choice and level with noise stability alone (+0.0 {[}\ensuremath{-}0.4, +0.5{]} and +0.1 {[}\ensuremath{-}0.4, +0.7{]}).

\textbf{Transferred attacks.} The MI-FGSM attacks among recognizers A to F give a test in which the attacker has no access to the victim. The attack is crafted on a surrogate toward the identity nearest to the photograph in the surrogate's space, and success is counted on the victim at FMR \(10^{-3}\) with thresholds from the disjoint identity half (Table G3). The scorer, the surrogate and the victim all differ. Before the attack, the photographs kept by the rules of Table G3 are as similar to the target as a random photograph (every interval includes zero). A random score changes success by at most 0.5 points (every interval includes zero), and keeping the least stable photograph raises it by 2.1 to 7.1 points (every interval excludes zero). Counted only on photographs that the victim does not accept as the target before the attack, the most stable photograph lowers success against a random photograph by 9.4 and 9.0 points at \(\epsilon = 2\) and by 5.6 and 4.3 points at \(\epsilon = 8\) (every interval excludes zero). The blend with an eDifFIQA weight of 0.2 stays below the eDifFIQA choice in every row (by 1.9 to 4.2 points, every interval excluding zero). Against noise stability alone it is level in three rows and 1.0 point higher on LFW at \(\epsilon = 8\) ({[}0.2, 1.8{]}). The weight of 0.6 is below the eDifFIQA choice by 1.1 to 2.7 points; its interval includes zero on VGGFace2 at \(\epsilon = 8\).

\begin{table*}[!htbp]
\centering
\caption{\textbf{Table G3.} Success of transferred impersonation (MI-FGSM) on the kept photograph, mean over the 120 combinations of a scorer, a surrogate and a victim that all differ; 158 identities on LFW and 150 on VGGFace2, 95\% paired identity-bootstrap intervals in brackets. Every kept photograph is counted, including those the victim accepts as the target before the attack (6\% to 11\%). Blend: eDifFIQA weights 0.2 and 0.6. Exploratory.}
\small\setlength{\tabcolsep}{4pt}%
\footnotesize
\setlength{\tabcolsep}{2.5pt}
\begin{tabularx}{\textwidth}{>{\hsize=1.023\hsize\raggedright\arraybackslash}X >{\hsize=0.752\hsize\raggedright\arraybackslash}X >{\hsize=1.057\hsize\raggedright\arraybackslash}X >{\hsize=0.938\hsize\raggedright\arraybackslash}X >{\hsize=0.860\hsize\raggedright\arraybackslash}X >{\hsize=0.996\hsize\raggedright\arraybackslash}X >{\hsize=1.322\hsize\raggedright\arraybackslash}X >{\hsize=1.057\hsize\raggedright\arraybackslash}X >{\hsize=0.996\hsize\raggedright\arraybackslash}X}
\toprule
\ensuremath{\epsilon}, dataset & Random (\%) & eDifFIQA (\%) & FaceQAN (\%) & Most stable (\%) & Blend 0.2/0.6 (\%) & Most stable vs random (points) & vs eDifFIQA (points) & vs FaceQAN (points) \\
\midrule
2, LFW & 49.8 & 46.7 & 45.1 & 42.1 & 42.9/44.0 & \ensuremath{-}7.7\newline{\scriptsize {[}\ensuremath{-}9.7, \ensuremath{-}5.6{]}} & \ensuremath{-}4.6\newline{\scriptsize {[}\ensuremath{-}7.8, \ensuremath{-}1.7{]}} & \ensuremath{-}3.0\newline{\scriptsize {[}\ensuremath{-}4.9, \ensuremath{-}1.1{]}} \\
2, VGGFace2 & 45.8 & 41.6 & 39.9 & 37.0 & 37.5/39.5 & \ensuremath{-}8.8\newline{\scriptsize {[}\ensuremath{-}10.7, \ensuremath{-}7.0{]}} & \ensuremath{-}4.6\newline{\scriptsize {[}\ensuremath{-}7.3, \ensuremath{-}2.1{]}} & \ensuremath{-}2.8\newline{\scriptsize {[}\ensuremath{-}4.6, \ensuremath{-}1.1{]}} \\
8, LFW & 84.1 & 83.2 & 81.8 & 79.3 & 80.3/81.3 & \ensuremath{-}4.8\newline{\scriptsize {[}\ensuremath{-}5.9, \ensuremath{-}3.6{]}} & \ensuremath{-}3.9\newline{\scriptsize {[}\ensuremath{-}5.8, \ensuremath{-}2.1{]}} & \ensuremath{-}2.5\newline{\scriptsize {[}\ensuremath{-}3.6, \ensuremath{-}1.5{]}} \\
8, VGGFace2 & 81.6 & 79.5 & 79.5 & 77.4 & 77.6/78.4 & \ensuremath{-}4.2\newline{\scriptsize {[}\ensuremath{-}5.7, \ensuremath{-}2.8{]}} & \ensuremath{-}2.1\newline{\scriptsize {[}\ensuremath{-}4.0, \ensuremath{-}0.4{]}} & \ensuremath{-}2.2\newline{\scriptsize {[}\ensuremath{-}3.5, \ensuremath{-}1.0{]}} \\
\bottomrule
\end{tabularx}
\end{table*}

\textbf{Targets who resemble the person.} Toward the nearest other identity at \(\epsilon = 0.5\), the most stable photograph lowers the share of photographs past the threshold from 85.9\% to 78.3\% and from 90.5\% to 84.4\% (by 7.6 {[}5.4, 9.8{]} and 6.0 {[}4.4, 7.7{]} points; 7.7 and 6.7 with the crop rounded to 8 bits). The interval of its lead over eDifFIQA on LFW and over sharpness on VGGFace2 includes zero. At \(\epsilon = 1\) the share falls by 1.1 {[}0.6, 1.7{]} and 0.6 {[}0.2, 1.1{]} points, from 98.3\% and 99.4\%. At \(\epsilon = 2\) it is at least 99.9\% under every rule. Photographs accepted before the attack are included.

\textbf{Dodging.} At \(\epsilon = 2\) the most stable photograph lowers the share rejected from 56.2\% to 37.0\% and from 43.1\% to 25.2\%, level with the learned quality rules. At \(\epsilon = 0.5\) and 1 those rules leave 1.4 to 4.4 points fewer photographs rejected, and most intervals exclude zero.

\textbf{Single-photograph enrollment.} With each person enrolled by one photograph and three captures to choose from, the most stable capture lowers impersonation success of random other people at \(\epsilon = 2\) by 2.7 {[}1.7, 3.6{]} and 3.3 {[}2.2, 4.4{]} points against a random one.

\textbf{Number of candidate photographs.} The common-target protocol of Table 5 is repeated with fewer photographs to choose from. For each person, 2, 3, 5 or 10 photographs are drawn at random, each rule keeps one of them, and attack success is averaged over 200 draws. Every person in both sets has at least ten photographs, so the same 158 and 150 people enter every row. The benefit of the most stable photograph grows with the number of candidates, and its lead over the eDifFIQA choice does too (Table G4). The 0.6 blend of Section 3.7 needs several candidates to differ from the eDifFIQA choice. With two it always keeps the same photograph. With three it differs in 9\% to 10\% of the draws and lowers success by a further 0.5 {[}0.4, 0.6{]} and 0.5 {[}0.4, 0.5{]} points; with five by 1.3 {[}1.0, 1.6{]} and 1.2 {[}0.9, 1.4{]}, and with ten by 2.4 {[}1.7, 3.1{]} and 2.0 {[}1.6, 2.6{]}. Against a random photograph the blend lowers success by 1.8 and 2.1 points with two candidates and by 7.0 and 7.8 with ten.

\begin{table*}[!htbp]
\centering
\caption{\textbf{Table G4.} Difference in impersonation success (percentage points) by the number of photographs to choose from. Protocol of Table 5 (BIM, \ensuremath{\epsilon} = 2, mean over the thirty scorer and victim pairs). A random photograph is attacked successfully in 85\% (LFW) and 82\% (VGGFace2) of cases in every row. All: 10 to 20 photographs per person on LFW and 17 to 20 on VGGFace2. 95\% paired identity-bootstrap intervals in brackets.}
\small\setlength{\tabcolsep}{4pt}%
\footnotesize
\setlength{\tabcolsep}{2.5pt}
\begin{tabularx}{\textwidth}{>{\hsize=0.974\hsize\raggedright\arraybackslash}X >{\hsize=0.940\hsize\raggedright\arraybackslash}X >{\hsize=1.049\hsize\raggedright\arraybackslash}X >{\hsize=0.944\hsize\raggedright\arraybackslash}X >{\hsize=0.984\hsize\raggedright\arraybackslash}X >{\hsize=1.019\hsize\raggedright\arraybackslash}X >{\hsize=1.090\hsize\raggedright\arraybackslash}X}
\toprule
Candidates & Most stable vs random, LFW & Most stable vs random, VGGFace2 & eDifFIQA vs random, LFW & eDifFIQA vs random, VGGFace2 & Most stable vs eDifFIQA, LFW & Most stable vs eDifFIQA, VGGFace2 \\
\midrule
2 & \ensuremath{-}2.6\newline{\scriptsize {[}\ensuremath{-}2.9, \ensuremath{-}2.2{]}} & \ensuremath{-}2.9\newline{\scriptsize {[}\ensuremath{-}3.2, \ensuremath{-}2.6{]}} & \ensuremath{-}1.8\newline{\scriptsize {[}\ensuremath{-}2.1, \ensuremath{-}1.5{]}} & \ensuremath{-}2.1\newline{\scriptsize {[}\ensuremath{-}2.4, \ensuremath{-}1.8{]}} & \ensuremath{-}0.8\newline{\scriptsize {[}\ensuremath{-}1.0, \ensuremath{-}0.6{]}} & \ensuremath{-}0.8\newline{\scriptsize {[}\ensuremath{-}1.0, \ensuremath{-}0.6{]}} \\
3 & \ensuremath{-}4.1\newline{\scriptsize {[}\ensuremath{-}4.6, \ensuremath{-}3.6{]}} & \ensuremath{-}4.4\newline{\scriptsize {[}\ensuremath{-}4.9, \ensuremath{-}3.9{]}} & \ensuremath{-}2.7\newline{\scriptsize {[}\ensuremath{-}3.2, \ensuremath{-}2.2{]}} & \ensuremath{-}3.1\newline{\scriptsize {[}\ensuremath{-}3.5, \ensuremath{-}2.7{]}} & \ensuremath{-}1.4\newline{\scriptsize {[}\ensuremath{-}1.7, \ensuremath{-}1.1{]}} & \ensuremath{-}1.3\newline{\scriptsize {[}\ensuremath{-}1.6, \ensuremath{-}1.0{]}} \\
5 & \ensuremath{-}5.8\newline{\scriptsize {[}\ensuremath{-}6.6, \ensuremath{-}5.0{]}} & \ensuremath{-}6.3\newline{\scriptsize {[}\ensuremath{-}6.9, \ensuremath{-}5.6{]}} & \ensuremath{-}3.6\newline{\scriptsize {[}\ensuremath{-}4.4, \ensuremath{-}3.0{]}} & \ensuremath{-}4.3\newline{\scriptsize {[}\ensuremath{-}4.9, \ensuremath{-}3.7{]}} & \ensuremath{-}2.2\newline{\scriptsize {[}\ensuremath{-}2.7, \ensuremath{-}1.7{]}} & \ensuremath{-}2.0\newline{\scriptsize {[}\ensuremath{-}2.5, \ensuremath{-}1.5{]}} \\
10 & \ensuremath{-}8.1\newline{\scriptsize {[}\ensuremath{-}9.4, \ensuremath{-}6.9{]}} & \ensuremath{-}8.7\newline{\scriptsize {[}\ensuremath{-}9.7, \ensuremath{-}7.8{]}} & \ensuremath{-}4.6\newline{\scriptsize {[}\ensuremath{-}5.9, \ensuremath{-}3.4{]}} & \ensuremath{-}5.8\newline{\scriptsize {[}\ensuremath{-}6.7, \ensuremath{-}4.8{]}} & \ensuremath{-}3.5\newline{\scriptsize {[}\ensuremath{-}4.5, \ensuremath{-}2.6{]}} & \ensuremath{-}3.0\newline{\scriptsize {[}\ensuremath{-}3.8, \ensuremath{-}2.2{]}} \\
All (Table 5) & \ensuremath{-}9.5\newline{\scriptsize {[}\ensuremath{-}11.0, \ensuremath{-}8.1{]}} & \ensuremath{-}11.1\newline{\scriptsize {[}\ensuremath{-}12.5, \ensuremath{-}9.6{]}} & \ensuremath{-}5.7\newline{\scriptsize {[}\ensuremath{-}7.3, \ensuremath{-}4.2{]}} & \ensuremath{-}7.2\newline{\scriptsize {[}\ensuremath{-}8.6, \ensuremath{-}5.6{]}} & \ensuremath{-}3.8\newline{\scriptsize {[}\ensuremath{-}5.1, \ensuremath{-}2.5{]}} & \ensuremath{-}3.9\newline{\scriptsize {[}\ensuremath{-}5.7, \ensuremath{-}2.4{]}} \\
\bottomrule
\end{tabularx}
\end{table*}

\textbf{Enrolled references.} Photograph selection protects the photograph that is attacked. A separate test asks how to choose an enrolled reference that other people's images are attacked toward. Each identity's images are split into an enrollment half and a probe half, and one reference is chosen from the enrollment half. Every probe is attacked on A to F toward the reference of a random other identity (\(\epsilon = 2\)) and toward the nearest other reference (\(\epsilon = 0.5\)). Each policy has its own FMR \(10^{-3}\) threshold from the disjoint identity half.

Averaging the enrollment embeddings into one template lowers impersonation success against a single random enrollment photograph by 2.9 and 2.2 points toward random targets (95\% identity-bootstrap intervals {[}2.4, 3.5{]} and {[}1.7, 2.7{]}) and by 4.0 and 3.6 points toward the nearest identity ({[}3.0, 5.1{]} and {[}2.8, 4.4{]}), and also lowers clean false rejection (0.42\% against 1.21\% on LFW, 2.61\% against 7.35\% on VGGFace2). Choosing the most stable photograph as a single reference shows no difference in impersonation success against a random photograph (\ensuremath{-}0.5 to +0.5 points, every interval including zero). Choosing the highest-quality photograph (eDifFIQA) lowers it by 0.6 points toward random targets on LFW ({[}0.1, 1.2{]}), with intervals including zero in the other three cells, and lowers clean false rejection by 0.3 and 3.2 points. For an enrolled reference the protective choice is therefore the averaged template; noise stability protects the image an attacker perturbs.

\textbf{Both blends on new VGGFace2 identities.} The weights 0.2 and 0.6 were applied unchanged to the 350 VGGFace2 test identities outside the main set (6,955 faces). The protocol is that of Table 5: three common random targets per identity, BIM at \(\epsilon = 2\), victims A to F, and thresholds from the other identity half. Against noise stability alone, the weight of 0.2 leaves impersonation success unchanged (\ensuremath{-}0.02 points {[}\ensuremath{-}0.49, +0.46{]}) and lowers dodging success by 2.6 points ({[}1.7, 3.4{]}) and clean false rejection by 1.02 points ({[}0.39, 1.68{]}). Against the eDifFIQA choice it lowers impersonation success by 4.3 points ({[}3.4, 5.3{]}), with no difference detected in dodging (+0.03 {[}\ensuremath{-}1.10, +1.19{]}) or clean false rejection (\ensuremath{-}0.02 {[}\ensuremath{-}0.57, +0.67{]}). Against the weight of 0.6 it lowers impersonation success by 1.5 points ({[}0.8, 2.2{]}), and dodging success is 0.8 points higher ({[}0.1, 1.5{]}).

\begin{table*}[!htbp]
\centering
\caption{\textbf{Table G5.} The blend on 350 VGGFace2 identities that played no part in choosing its weight. w: weight of the eDifFIQA rank. Kept photograph per identity (18 to 20 candidates), FMR 10\textsuperscript{\ensuremath{-}3} with thresholds from the disjoint identity half, mean over the thirty scorer and victim pairs (six victims for the random rule).}
\small\setlength{\tabcolsep}{4pt}%
\footnotesize
\setlength{\tabcolsep}{3pt}
\begin{tabularx}{\textwidth}{>{\hsize=1.144\hsize\raggedright\arraybackslash}X >{\hsize=0.991\hsize\raggedright\arraybackslash}X >{\hsize=0.822\hsize\raggedright\arraybackslash}X >{\hsize=1.043\hsize\raggedright\arraybackslash}X}
\toprule
Rule & Impersonation, \ensuremath{\epsilon} = 2 (\%) & Dodging, \ensuremath{\epsilon} = 1 (\%) & Clean false rejection (\%) \\
\midrule
Random photograph & 82.5 & 9.8 & 2.19 \\
Noise stability alone (w = 0) & 72.0 & 5.5 & 1.81 \\
Blend, w = 0.2 & 72.0 & 2.9 & 0.79 \\
Blend, w = 0.4 & 72.6 & 2.2 & 0.43 \\
Blend, w = 0.6 & 73.5 & 2.2 & 0.44 \\
Blend, w = 0.8 & 74.5 & 2.5 & 0.70 \\
eDifFIQA alone (w = 1) & 76.3 & 2.9 & 0.81 \\
\bottomrule
\end{tabularx}
\end{table*}

\textbf{Large galleries.} CALFW and CPLFW hold about 1,060 identities with two or more probe images each and draw targets from galleries of 4,024 and 3,907 identities. There impersonation at \(\epsilon = 0.5\) succeeds on nearly every eligible probe, so the kept photographs are compared by their attack gain. Keeping the most stable photograph on another recognizer lowers the gain by 6.8\% and 6.6\% against a random photograph. It lowers the gain by 6.8\% and 6.2\% against the image farthest from other identities on that recognizer, and by 2.8\% and 2.7\% against the eDifFIQA choice (every identity-bootstrap interval excludes zero). With about two images per identity, the best possible choice lowers the gain by 10.2\% and 11.6\%. Noise stability therefore realizes 67\% and 56\% of the attainable reduction, against 40\% and 34\% for eDifFIQA. It also lowers the dodging drop by 8.8\% and 9.3\% against a random photograph.

\section{Quality gating and the adaptive attack}\label{appendix-h-quality-gating-and-the-adaptive-attack}

Gating is selective prediction: the pipeline abstains on probes it judges unreliable and routes them to recapture, as a reject option does in selective classification \cite{ref104}. An operator sees the attacked probe \(x+\delta\) and decides with a threshold set on clean probes. Gating is evaluated on recognizers A to D. The seven gated scores of Table H1 are computed on the attacked probe. OFIQ is not gated, because it detects and aligns faces in the original photograph, which the attack does not alter. Noise stability and FaceQAN are averaged over the recognizers other than the attack's source and, under transfer, other than the victim. The gate recaptures every probe whose score falls below the 20\% quantile of the clean scores. A recaptured probe is not an attack success, so the effective success is the share of attacked probes that succeed and pass the gate; a random gate with the same recapture rate removes 20\% of it.

Gating is a strong dodging control (Table H1). Against white-box dodging, MagFace removes 64\% and 77\% of effective success on LFW and VGGFace2, FaceQAN 63\% and 79\%, and noise stability 54\% and 68\%. These gates take raw dodging success from 35\% and 20\% to between 4\% and 16\% effective success. They reject 24.4\% to 33.3\% of attacked probes on LFW and 24.2\% to 28.9\% on VGGFace2, against 20\% of clean probes, so they work as quality gates that discard probes with low genuine similarity.

\begin{table*}[!htbp]
\centering
\caption{\textbf{Table H1.} Relative drop (\%) in effective attack success (success and pass) with a gate that recaptures the 20\% lowest clean scores, LFW / VGGFace2, mean over the attack cases on recognizers A to D; a random gate removes 20\%. Scores are computed on the attacked probe; noise stability and FaceQAN on recognizers other than the attack's source and victim. WB: white-box dodging at the budget closest to 40\% success and impersonation at \ensuremath{\epsilon} = 0.25; transfer: dodging at \ensuremath{\epsilon} = 8 and impersonation at \ensuremath{\epsilon} = 2. Attacked rejected: share of attacked probes the gate recaptures under transferred dodging, against 20\% of clean probes by construction. Last row: raw attack success without a gate; effective success with a gate is that rate times one minus the relative drop.}
\small\setlength{\tabcolsep}{4pt}%
\footnotesize
\setlength{\tabcolsep}{3pt}
\begin{tabularx}{\textwidth}{>{\hsize=1.274\hsize\raggedright\arraybackslash}X >{\hsize=0.786\hsize\raggedright\arraybackslash}X >{\hsize=0.912\hsize\raggedright\arraybackslash}X >{\hsize=1.371\hsize\raggedright\arraybackslash}X >{\hsize=0.786\hsize\raggedright\arraybackslash}X >{\hsize=0.871\hsize\raggedright\arraybackslash}X}
\toprule
Score & WB dodge & Transfer dodge & Attacked rejected, transfer & WB imp. & Transfer imp. \\
\midrule
Noise stability & 54.4\,/\,67.7 & 22.2\,/\,25.4 & 15.4\,/\,14.9 & 19.5\,/\,26.0 & 23.6\,/\,27.6 \\
FaceQAN & 62.9\,/\,78.7 & 74.0\,/\,72.0 & 63.8\,/\,55.6 & 21.3\,/\,24.6 & 28.2\,/\,29.2 \\
MagFace & 63.7\,/\,77.1 & 84.2\,/\,83.9 & 80.8\,/\,77.4 & 20.9\,/\,23.9 & 31.9\,/\,31.8 \\
eDifFIQA & 54.1\,/\,72.5 & 68.1\,/\,59.8 & 58.1\,/\,42.6 & 21.6\,/\,23.8 & 27.9\,/\,25.3 \\
CLIB-FIQA & 41.6\,/\,60.9 & 21.9\,/\,25.8 & 16.1\,/\,15.2 & 21.4\,/\,23.2 & 20.9\,/\,20.1 \\
CR-FIQA & 35.6\,/\,52.3 & 70.7\,/\,67.0 & 67.5\,/\,57.3 & 23.4\,/\,20.1 & 28.0\,/\,20.6 \\
Sharpness & 25.5\,/\,40.6 & 0.0\,/\,1.5 & 0.0\,/\,0.5 & 21.6\,/\,24.1 & 16.0\,/\,23.0 \\
Random gate & 20.1\,/\,20.0 & 20.0\,/\,20.0 & 20.0\,/\,20.0 & 19.9\,/\,19.9 & 20.1\,/\,20.0 \\
\emph{Success without gate (\%)} & \emph{35.5\,/\,19.5} & \emph{66.5\,/\,56.3} & n/a & \emph{38.0\,/\,44.6} & \emph{38.4\,/\,40.0} \\
\bottomrule
\end{tabularx}
\end{table*}

Impersonation success falls by 16\% to 32\% for every score, against the 20\% of a random gate, as the dominance of starting similarity predicts.

Under transferred dodging at \(\epsilon = 8\) the perturbation itself lowers most quality scores. The clean threshold then rejects 81\% and 77\% of attacked probes for MagFace and 64\% and 56\% for FaceQAN, against 20\% by design. These gates therefore work by detecting the perturbation, and they are the stronger defense here. Noise stability barely changes: it rejects 15\% and removes 22\% and 25\% of effective success. The sharpness gate rejects almost nothing, because the perturbation raises sharpness.

\textbf{Adaptive attack.} The attacker gets white-box access to the victim and to the gate and adds a penalty that keeps the gate score of the attacked probe above the recapture threshold: the attack minimizes the similarity to the own center plus \(\lambda \cdot \max(0, 0.5 - z)\), where \(z = (q - \tau)/s\) is the gate score \(q\) standardized by the clean recapture threshold \(\tau\) and the standard deviation \(s\) of the clean scores, with \(\lambda = 4\), dodging at \(\epsilon = 2\) and fifty PGD steps of \(\epsilon/10\). The gate is noise stability on recognizer E (AdaFace IR-101, never a victim here), recapturing the 20\% lowest clean scores and evaluated with 32 fresh noise draws. The attack draws sixteen fresh noise samples at every step, an expectation over transformation that removes the protection a randomized gate could otherwise draw from its randomness \cite{ref105, ref106}. The attack runs on a fixed random subset of 1,000 probes per dataset. The standard attacker uses the same fifty steps without the penalty.

Against the standard attacker the noise gate lowers mean effective dodging success over victims A, B, C and D from 73.1\% to 45.4\% on LFW and from 59.4\% to 36.1\% on VGGFace2, against 51.7\% and 43.0\% for a random gate with the same pass rate. The adaptive attacker passes 99.8\% to 100\% of attacked probes through the gate, and its effective success is within 0.1 points of its raw success (70.5\% and 54.5\%). A MagFace gate attacked with the same protocol behaves the same way: the adaptive attacker passes 100\% of attacked probes, with a raw success of 68.3\% and 54.6\%.

\section{Testing recognizers with fewer attacks}\label{appendix-i-testing-recognizers-with-fewer-attacks}

\textbf{Procedure.} Every photograph of a set is scored with one public recognizer, and its starting similarity is read from the tested recognizer, which takes one forward pass. A random sample of 300 photographs is attacked on the tested recognizer. The gain is regressed on the starting similarity and the score (both as ranks, with linear, squared and product terms), and the fitted values are averaged over the whole set. This is the regression estimator of survey sampling \cite{ref103}. The comparison estimator uses the starting similarity alone. The error of each is its root-mean-square deviation from the mean gain of the full set over 1,000 random samples.

\textbf{Results.} The saving factor is the squared ratio of the two errors. It gives the reduction in attacked photographs for a set much larger than the sample. For the sets used here, which hold 2,537 to 4,000 photographs, Table I1 also lists the number of photographs that the comparison estimator needs to match 300 with the score. Drawing samples of that size confirms the match: the ratio of the two errors is 0.98 to 1.02 on average per set (six recognizer pairs each). The score lowers the error for each of the thirty recognizer pairs on every set. A shuffled score gives a factor of 0.98 to 0.99. At two gray levels the factor is 1.52 on LFW and 1.59 on VGGFace2. Under the fifty-step Auto-PGD attack at \(\epsilon = 0.5\) it is 1.83 (1.40 to 2.52) and 1.84 (1.33 to 2.56), against 1.19 and 1.28 for eDifFIQA. For the query counts of Square Attack, which noise stability forecasts weakly (Appendix F), the score gives no saving (0.99 on both datasets, 100 attacked photographs).

\begin{table*}[!htbp]
\centering
\caption{\textbf{Table I1.} Attacked photographs saved by adding noise stability to the starting similarity when estimating the mean white-box impersonation gain (\ensuremath{\epsilon} = 0.5). Median over the thirty ordered pairs of scoring and tested recognizer. Equivalent of 300: photographs needed without the score for the precision of 300 with it. Pairs led: pairs, of thirty, in which noise stability saves more than eDifFIQA. Success-rate factor: the saving for the share of photographs whose attacked similarity exceeds a threshold at the median of the set. CPLFW and CALFW: the probes of Table 3.}
\small\setlength{\tabcolsep}{4pt}%
\footnotesize
\setlength{\tabcolsep}{2.5pt}
\begin{tabularx}{\textwidth}{>{\hsize=1.163\hsize\raggedright\arraybackslash}X >{\hsize=0.597\hsize\raggedright\arraybackslash}X >{\hsize=1.410\hsize\raggedright\arraybackslash}X >{\hsize=1.020\hsize\raggedright\arraybackslash}X >{\hsize=0.989\hsize\raggedright\arraybackslash}X >{\hsize=0.642\hsize\raggedright\arraybackslash}X >{\hsize=1.179\hsize\raggedright\arraybackslash}X}
\toprule
Photographs & Set size & Saving factor (range over pairs) & Equivalent of 300 & eDifFIQA factor & Pairs led & Success-rate factor \\
\midrule
LFW & 2,537 & 1.81 (1.40 to 2.51) & 495 & 1.19 & 30 & 1.13 \\
VGGFace2 & 2,980 & 1.83 (1.29 to 2.53) & 507 & 1.27 & 28 & 1.17 \\
LFW held-out & 3,276 & 1.81 (1.42 to 2.53) & 505 & 1.15 & 30 & 1.15 \\
CPLFW & 4,000 & 1.63 (1.13 to 2.08) & 468 & 1.17 & 25 & 1.15 \\
CALFW & 4,000 & 1.73 (1.28 to 2.55) & 492 & 1.13 & 30 & 1.18 \\
DigiFace-1M & 4,000 & 2.27 (1.55 to 3.53) & 621 & 1.11 & 30 & 1.34 \\
\bottomrule
\end{tabularx}
\end{table*}

\textbf{Cost.} Scoring takes nine forward passes per photograph, once for all tested recognizers. In the setting of Table I1 the saved attacks repay the scoring of a photographic set when the attack, summed over the tested recognizers, takes more than about 120 to 210 forward passes per photograph.

\section*{CRediT authorship contribution statement}\label{credit-authorship-contribution-statement}

\textbf{Alexander Apartsin:} Conceptualization, Methodology, Software, Formal analysis, Investigation, Data curation, Visualization, Writing (original draft). \textbf{Yehudit Aperstein:} Conceptualization, Methodology, Validation, Writing (review and editing).

\section*{Declaration of competing interest}\label{declaration-of-competing-interest}

The authors declare that they have no known competing financial interests or personal relationships that could have appeared to influence the work reported in this paper.

\section*{Funding}\label{funding}

This research did not receive any specific grant from funding agencies in the public, commercial, or not-for-profit sectors.

\section*{Data and code availability}\label{data-and-code-availability}

Code, including the facefrag tool (\texttt{facefrag.py}, built on \texttt{noise\_stability.py}), per-image estimator scores, attack outcomes, face lists and the operating thresholds are deposited on Zenodo \cite{ref17} (concept doi:10.5281/zenodo.23448842; version matching this manuscript doi:10.5281/zenodo.25885545). The deposit also holds facefrag 0.3.0, with face alignment, the blend with a quality score and a test suite; the maintained version is at \href{https://github.com/ApartsinProjects/facefrag}{github.com/ApartsinProjects/facefrag}. LFW, XQLFW, CPLFW, CALFW and DigiFace-1M (non-commercial research license) are public downloads. VGGFace2 is no longer offered for download by its authors; the test split used here comes from a copy on Hugging Face (ProgramComputer/VGGFace2), which asks users to accept its access conditions; apart from the eight LFW photographs of Figure 4, face images and face embeddings are not redistributed, since they are biometric data of the dataset subjects, and the released scripts regenerate them from the datasets. The recognizers and quality models are third-party releases fetched by those scripts. Noise draws, bootstrap resamples and the adaptive-attack subset use fixed seeds, and the regenerated attacks reproduce the deposited outcomes (Spearman at least 0.9999 for white-box and 0.996 for transfer attacks). Several third-party models were trained by their authors on data derived from MS-Celeb-1M, which its distributor withdrew in 2019: recognizers C and H on MS1MV2, the ArcFace iResNet-100 and TransFace-B on Glint360K, which includes MS1MV2 according to its authors \cite{ref109}, and PFE on MS-ArcFace. The training data of recognizer A and of some quality models are not fully documented and may include it as well. This study uses the released weights for measurement only and trains no recognizer. The gender and age used in Appendix E are predictions of the InsightFace buffalo\_l attribute model and are reported only in aggregate.

\FloatBarrier

\end{document}